\pdfoutput=1
\def\preprint{}\def\hidecomments{}
\documentclass[10pt,twocolumn,letterpaper]{article}

\def\preprint{}
\ifdefined\reviewcopy\let\preprint\undefined\fi
\ifdefined\preprint\usepackage[pagenumbers]{cvpr}\else\usepackage[review]{cvpr}\fi

\newif\ifcomments
\commentsfalse
\ifdefined\hidecomments\commentsfalse\fi

\definecolor{xinhaolavender}{HTML}{7287FD}
\makeatletter
\ifcomments
  \newcommand\xinhao[1]{{\color{xinhaolavender}XL: #1}}
\else
  \newcommand\xinhao[1]{\@bsphack\@esphack}
\fi
\makeatother
\DeclareRobustCommand{\qcol}[2]{\textcolor{tk-#1}{#2}}
\AtBeginDocument{\pdfstringdefDisableCommands{\def\qcol#1#2{#2}}}
\newcommand{\ticon}[1]{$\vcenter{\hbox{\includegraphics[height=1.5em]{figures/icons/iso-#1.pdf}}}$\kern0.25em}
\newcommand{\tiso}[2][2em]{$\vcenter{\hbox{\includegraphics[height=#1]{figures/icons/iso-#2.pdf}}}$}
\newlist{tasklist}{itemize}{1}
\setlist[tasklist]{leftmargin=1.9em, labelwidth=1.6em, labelsep=0.3em, align=left, topsep=0.2ex, itemsep=0.1ex, parsep=0pt, partopsep=0pt}
\newcommand{\task}[2]{\item[$\vcenter{\hbox{\includegraphics[height=1.6em]{figures/icons/iso-#1.pdf}}}$]\emph{#2}}
\newlist{stages}{enumerate}{1}
\setlist[stages]{label=\arabic*., leftmargin=1.3em, labelsep=0.4em, align=left, topsep=0.3ex, itemsep=0.2ex, parsep=0pt, partopsep=0pt}
\newcommand{\stage}[1]{\emph{#1}}
\usepackage{tcolorbox}
\usepackage{placeins}
\tcbuselibrary{skins}
\newcommand{\qpara}[1]{\paragraph{\qcol{#1}{\qname{#1}.}}}  %
\makeatletter
\renewcommand\paragraph{\@startsection{paragraph}{4}{\z@}{1ex \@plus.3ex \@minus.2ex}{-0.5em}{\normalfont\normalsize\bfseries}}
\makeatother
\newcommand{\benchname}{NavMoments\xspace}
\newcommand{\papertitle}{Benchmarking Open-World Navigation Reasoning in Vision-Language Models}
\newcommand{\paperauthors}{Zeyu Jiang$^{1,2}$\quad Xinhao Liu$^{1,2}$\quad Yubin Kuang$^{3}$\quad Yunsheng Tian$^{2}$\\ Jiayuan Mao$^{2,4}$\quad Jitendra Malik$^{2,5}$\quad Chen Feng$^{1,2\dagger}$\\[0.5em] {\small $^{1}$New York University\quad $^{2}$Amazon FAR\quad $^{3}$Staer AB\quad $^{4}$University of Pennsylvania\quad $^{5}$UC Berkeley}}
\newcommand{\paperauthornotes}{{\let\thefootnote\relax\footnotetext{\normalfont\footnotesize $^{\dagger}$Corresponding author}}}
\newcommand{\paperauthorsplain}{Zeyu Jiang, Xinhao Liu, Yubin Kuang, Yunsheng Tian, Jiayuan Mao, Jitendra Malik, Chen Feng}

\makeatletter\newcommand{\qname}[1]{\csname tk@qname@#1\endcsname}
\@namedef{tk@qname@now}{Present}
\@namedef{tk@qname@next}{Future}
\@namedef{tk@qname@sofar}{Past}
\makeatother

\newcommand{\nbdef}[2]{\expandafter\def\csname nb@#1\endcsname{#2}}
\newcommand{\nb}[1]{\ifcsname nb@#1\endcsname\csname nb@#1\endcsname\else\PackageWarning{numbers}{Number `#1' undefined}\textbf{??#1}\fi}
\nbdef{central-n}{334}
\nbdef{central-rest-names}{GPT-6 Astra, GPT-6.1 Sol, Claude Opus 5.5, Claude Haiku 5.5, Gemini 4 Argon, and Cosmos3 Super}
\nbdef{central-sure-hi}{23}
\nbdef{central-sure-lo}{10}
\nbdef{central-sure-n}{ten}
\nbdef{central-sure-names}{GPT-6 Luna, Claude Fable 5.2, Claude Sonnet 5.5, Kimi K3, Qwen3.8-27B, Qwen3.8 Flash Next, Qwen3.6-35B-A3B, Qwen3-VL-235B-A22B, DeepSeek V4.1 Flash, and Nemotron 3.5 Super VL}
\nbdef{chk-body-both-hi}{83\%}
\nbdef{chk-body-both-lo}{23\%}
\nbdef{chk-body-rev-max}{3.5\%}
\nbdef{chk-body-sure-n}{thirteen}
\nbdef{chk-body-unsure-names}{Qwen3.8-27B, Qwen3-VL-235B-A22B, and Cosmos3 Super}
\nbdef{chk-left-rest-right-hi}{69\%}
\nbdef{chk-left-rest-right-lo}{13\%}
\nbdef{chk-left-strong-early-max}{7\%}
\nbdef{chk-left-strong-right-hi}{78\%}
\nbdef{chk-left-strong-right-lo}{72\%}
\nbdef{chk-left-strong-says-hi}{85\%}
\nbdef{chk-left-strong-says-lo}{79\%}
\nbdef{chk-step-after-n}{212}
\nbdef{chk-step-earlier-max}{10\%}
\nbdef{chk-step-lastnl-rest-hi}{70\%}
\nbdef{chk-step-lastnl-rest-lo}{18\%}
\nbdef{chk-step-lastnl-strong-hi}{7\%}
\nbdef{chk-step-lastnl-strong-lo}{3\%}
\nbdef{chk-step-phase-exc-names}{Claude Fable 5.2 and Gemini 4 Argon}
\nbdef{chk-step-ref-wrong-after}{one}
\nbdef{chk-step-ref-wrong-before}{30}
\nbdef{chk-step-ref-wrong-mid}{32}
\nbdef{chk-step-rest-before-hi}{65\%}
\nbdef{chk-step-rest-before-lo}{12\%}
\nbdef{chk-step-turn-gap-hi}{49}
\nbdef{chk-step-turn-gap-lo}{7}
\nbdef{ci-level}{95\%}
\nbdef{connected-px}{3}
\nbdef{cost-leading-n}{four}
\nbdef{cost-leading-s-hi}{110}
\nbdef{cost-leading-s-lo}{6}
\nbdef{cost-leading-usd-hi}{\$0.32}
\nbdef{cost-leading-usd-lo}{\$0.02}
\nbdef{cost-med-fast-hi}{8}
\nbdef{cost-med-fast-lo}{4}
\nbdef{cost-med-gap-hi}{8}
\nbdef{cost-med-gap-lo}{2}
\nbdef{cost-open-clear-name}{Qwen3.8 Flash Next}
\nbdef{cost-open-clear-s-hi}{208}
\nbdef{cost-open-clear-s-lo}{63}
\nbdef{cost-ref-s-hi}{104}
\nbdef{cost-ref-s-lo}{15}
\nbdef{cost-ref-usd-hi}{\$0.32}
\nbdef{cost-ref-usd-lo}{\$0.09}
\nbdef{cvat-annotators}{four}
\nbdef{data-real-questions}{6,245}
\nbdef{data-sim-questions}{4,158}
\nbdef{draw-body-floor}{69.3}
\nbdef{draw-floor}{32.2}
\nbdef{draw-hard-n}{679}
\nbdef{draw-n}{808}
\nbdef{effort-ladder-n}{three}
\nbdef{effort-low-gap-hi}{11}
\nbdef{effort-low-gap-lo}{9}
\nbdef{effort-low-less-hi}{93\%}
\nbdef{effort-low-less-lo}{70\%}
\nbdef{endpoint-frac}{5\%}
\nbdef{fc-draw-cross-max}{9\%}
\nbdef{fc-draw-ends-names}{Qwen3.6-35B-A3B and Cosmos3 Super}
\nbdef{fc-draw-hidden-names}{Claude Fable 5.2 and Claude Opus 5.5}
\nbdef{fc-draw-n}{sixteen}
\nbdef{fc-draw-off-n}{twelve}
\nbdef{fc-draw-refuse-max}{23\%}
\nbdef{fc-draw-twin-n}{sixteen}
\nbdef{fc-draw-twin-off-n}{eleven}
\nbdef{fc-draw-unreach-hi}{27\%}
\nbdef{fc-draw-unreach-lo}{18\%}
\nbdef{fc-judge-accept-n}{five}
\nbdef{fc-judge-n}{sixteen}
\nbdef{fc-judge-reject-n}{ten}
\nbdef{fc-judge-twin-lo}{88\%}
\nbdef{fc-judge-twin-rest}{GPT-6 Astra, GPT-6.1 Sol, and Gemini 4 Argon}
\nbdef{fc-left-missed-exc-names}{Nemotron 3.5 Super VL}
\nbdef{fc-left-missed-hi}{92\%}
\nbdef{fc-left-missed-lo}{44\%}
\nbdef{fc-left-real-off-hi}{32\%}
\nbdef{fc-left-real-off-lo}{20\%}
\nbdef{fc-left-twin-off-hi}{65\%}
\nbdef{fc-left-twin-off-lo}{51\%}
\nbdef{fc-seg-and-n}{fifteen}
\nbdef{fc-seg-n}{sixteen}
\nbdef{fc-seg-none-hi}{25\%}
\nbdef{fc-seg-none-lo}{15\%}
\nbdef{fc-seg-none-names}{GPT-6 Luna, Qwen3.8-27B, and Qwen3.8 Flash Next}
\nbdef{fc-seg-none-rest}{6\%}
\nbdef{fc-step-ahead-lo}{84\%}
\nbdef{fc-strong-names}{GPT-6 Astra, GPT-6.1 Sol, Claude Fable 5.2, and Gemini 4 Argon}
\nbdef{floorc-real-draw-b}{32.2}
\nbdef{floorc-real-draw-s}{16.0}
\nbdef{floorc-real-draw-u}{24.4}
\nbdef{floorc-real-goal-g}{51.6}
\nbdef{floorc-real-judge-m}{60.2}
\nbdef{floorc-real-judge-mb}{64.0}
\nbdef{floorc-real-left-f}{50.0}
\nbdef{floorc-real-openings-a}{32.1}
\nbdef{floorc-real-step-c}{58.3}
\nbdef{floorc-real-step-f}{30.6}
\nbdef{floorc-sim-draw-s}{4.8}
\nbdef{floorc-sim-goal-g}{55.0}
\nbdef{floorc-sim-judge-m}{50.0}
\nbdef{floorc-sim-openings-a}{43.3}
\nbdef{floors-clear-n}{six}
\nbdef{floors-clear-names}{GPT-6 Astra, GPT-6.1 Sol, Claude Fable 5.2, Claude Opus 5.5, Gemini 4 Argon, and Qwen3.8 Flash Next}
\nbdef{floors-clear-open-n}{one}
\nbdef{floors-rest-n}{ten}
\nbdef{footprint-px}{6}
\nbdef{frame-leak-rho}{0.87}
\nbdef{gencheck-diff}{7}
\nbdef{gencheck-draw-rho}{0.90}
\nbdef{gencheck-judge-rho}{1.00}
\nbdef{gencheck-n}{five}
\nbdef{geo-draw-hidden}{26\%}
\nbdef{geo-draw-unreach}{96\%}
\nbdef{geo-draw-visible}{43\%}
\nbdef{geo-grid-cm}{10}
\nbdef{geo-image-edge}{960}
\nbdef{geo-judge-hidden}{8\%}
\nbdef{geo-judge-people}{99\%}
\nbdef{geo-judge-visible}{21\%}
\nbdef{geo-quadruped-slope}{35}
\nbdef{geo-quadruped-step}{25}
\nbdef{geo-quadruped-width}{0.5}
\nbdef{geo-real-draw}{47.9}
\nbdef{geo-real-draw-below-n}{ten}
\nbdef{geo-real-goal}{52.2}
\nbdef{geo-real-judge}{47.3}
\nbdef{geo-real-openings}{27.8}
\nbdef{geo-sim-goal}{73.4}
\nbdef{geo-sim-goal-below-n}{five}
\nbdef{geo-sim-openings}{60.7}
\nbdef{geo-sim-openings-above}{GPT-6 Astra}
\nbdef{geo-wheeled-slope}{20}
\nbdef{geo-wheeled-step}{8}
\nbdef{geo-wheeled-width}{0.7}
\nbdef{goal-audit-nmodels}{three}
\nbdef{goal-audit-removed}{25\%}
\nbdef{goal-min-cand}{two}
\nbdef{gold-questions}{759}
\nbdef{human-all}{1,837}
\nbdef{human-ew}{352}
\nbdef{human-gap-hi}{25}
\nbdef{human-gap-lo}{5}
\nbdef{human-gt}{1,221}
\nbdef{human-image-edge}{1,568}
\nbdef{human-inview-drop}{18}
\nbdef{human-inview-n-real}{50}
\nbdef{human-inview-n-twin}{46}
\nbdef{human-inview-real}{76.7}
\nbdef{human-inview-ref-drop}{37}
\nbdef{human-inview-ref-real}{54.0}
\nbdef{human-inview-ref-twin}{91.3}
\nbdef{human-inview-twin}{94.2}
\nbdef{human-occl-n}{30}
\nbdef{human-occl-real}{91.1}
\nbdef{human-occl-ref-real}{60.0}
\nbdef{human-open}{79.5}
\nbdef{human-open-best}{67.9}
\nbdef{human-people-n}{three}
\nbdef{human-practice-n}{five}
\nbdef{human-spec-name}{Claude Opus 5.5}
\nbdef{human-wl}{264}
\nbdef{inview-ci-lo}{9}
\nbdef{inview-drawn-n}{twelve}
\nbdef{inview-drop-hi}{48}
\nbdef{inview-drop-lo}{26}
\nbdef{inview-fail-boundary}{17\%}
\nbdef{inview-fail-off}{56\%}
\nbdef{inview-ref-real}{59.0}
\nbdef{inview-ref-sim}{91.3}
\nbdef{lb-annotators}{31}
\nbdef{left-after-hi}{4.8}
\nbdef{left-after-lo}{2.0}
\nbdef{left-alarm-names}{Qwen3.6-35B-A3B, DeepSeek V4.1 Flash, and Nemotron 3.5 Super VL}
\nbdef{left-ba-n}{132}
\nbdef{left-ba-strong-after-hi}{86\%}
\nbdef{left-ba-strong-after-lo}{78\%}
\nbdef{left-ba-strong-before-hi}{17\%}
\nbdef{left-ba-strong-before-lo}{8\%}
\nbdef{left-future-s}{6}
\nbdef{left-onroute-names}{GPT-6 Luna, Claude Haiku 5.5, and Qwen3-VL-235B-A22B}
\nbdef{left-strong-miss-hi}{77\%}
\nbdef{left-strong-miss-lo}{60\%}
\nbdef{left-strong-names}{GPT-6 Astra, GPT-6.1 Sol, Claude Fable 5.2, and Gemini 4 Argon}
\nbdef{min-in-mask}{98\%}
\nbdef{model-open}{Qwen3-VL-235B-A22B}
\nbdef{model-open-full}{Qwen3-VL-235B-A22B}
\nbdef{model-reference}{GPT-6 Astra}
\nbdef{model-reference-full}{GPT-6 Astra}
\nbdef{model-second}{Claude Opus 5.5}
\nbdef{model-second-full}{Claude Opus 5.5}
\nbdef{model-small}{Claude Haiku 5.5}
\nbdef{model-small-full}{Claude Haiku 5.5}
\nbdef{next-beyond-sim-zero-n}{ten}
\nbdef{next-beyond-strong-hi}{56}
\nbdef{next-beyond-strong-lo}{33}
\nbdef{next-beyond-strong-sim-hi}{30}
\nbdef{next-beyond-strong-sim-lo}{12}
\nbdef{next-frame-ahead-hi}{26}
\nbdef{next-frame-ahead-lo}{9}
\nbdef{next-frame-n}{eleven}
\nbdef{next-frontier-share-real}{19\%}
\nbdef{next-frontier-share-sim}{29\%}
\nbdef{next-precision-best}{70\%}
\nbdef{next-recall-best}{67\%}
\nbdef{next-recall-best-name}{Claude Fable 5.2}
\nbdef{now-accept-clear-hi}{97\%}
\nbdef{now-accept-clear-lo}{82\%}
\nbdef{now-hidden-gap-hi}{65}
\nbdef{now-hidden-gap-lo}{9}
\nbdef{now-kerb-accept-named-max}{36\%}
\nbdef{now-kerb-n}{60}
\nbdef{now-kerb-named-exc-names}{Cosmos3 Super}
\nbdef{now-kerb-named-reject-hi}{100\%}
\nbdef{now-kerb-named-reject-lo}{83\%}
\nbdef{occl-pass-names}{GPT-6 Astra, GPT-6.1 Sol, Claude Fable 5.2, and Gemini 4 Argon}
\nbdef{occl-rest-max}{24.1}
\nbdef{occl-rest-n}{twelve}
\nbdef{open-model-gap-hi}{38}
\nbdef{open-model-gap-lo}{14}
\nbdef{open-n}{eight}
\nbdef{pairs-pos-n}{sixteen}
\nbdef{pareto-fast-s-hi}{22}
\nbdef{pareto-fast-s-lo}{3}
\nbdef{pareto-near-pts}{5}
\nbdef{plan-gap-rest-max}{52}
\nbdef{plan-gap-second}{69}
\nbdef{plan-gap-strong-hi}{75}
\nbdef{plan-gap-strong-lo}{70}
\nbdef{pool-frames-about}{20K}
\nbdef{prompt-frames-real-hi}{52}
\nbdef{prompt-frames-real-lo}{5}
\nbdef{prompt-frames-sim-hi}{40}
\nbdef{prompt-frames-sim-lo}{2}
\nbdef{prompt-grid-names}{Gemini 4 Argon, Qwen3-VL-235B-A22B, Nemotron 3.5 Super VL, and Cosmos3 Super}
\nbdef{prompt-steps-real-hi}{nine}
\nbdef{prompt-steps-real-lo}{two}
\nbdef{prompt-steps-sim-hi}{seventeen}
\nbdef{prompt-steps-sim-lo}{six}
\nbdef{questions-over}{10K}
\nbdef{roster-ran-n}{sixteen}
\nbdef{scene-frames}{five}
\nbdef{scene-labeler}{Qwen3-VL-235B-A22B-Instruct}
\nbdef{served-local-n}{six}
\nbdef{served-local-names}{DeepSeek V4.1 Flash, Qwen3.8 Flash Next, Qwen3.8-27B, Qwen3.6-35B-A3B, Cosmos3 Super, and Nemotron 3.5 Super VL}
\nbdef{served-studio-names}{Gemini 4 Argon}
\nbdef{sim-accept-illegal-sim-n}{eight}
\nbdef{sim-anchor-hi}{80\%}
\nbdef{sim-anchor-lo}{20\%}
\nbdef{sim-anchor-margin}{0.75}
\nbdef{sim-draw-goal-max}{8}
\nbdef{sim-draw-goal-min}{2}
\nbdef{sim-frame-spacing}{1.5}
\nbdef{sim-goal-cand-min}{two}
\nbdef{sim-goal-margin}{2}
\nbdef{sim-goal-max}{9.5}
\nbdef{sim-goal-min}{2}
\nbdef{sim-height}{1.41}
\nbdef{sim-hm3d-scenes}{181}
\nbdef{sim-max-frames}{40}
\nbdef{sim-mp3d-scenes}{57}
\nbdef{sim-photo-advance}{0.5}
\nbdef{sim-probe-far}{5}
\nbdef{sim-probe-near}{2}
\nbdef{sim-radius}{0.17}
\nbdef{sim-route-min}{12}
\nbdef{sim-steps-min}{six}
\nbdef{sim-turn-frame}{60}
\nbdef{sofar-clear}{1}
\nbdef{sofar-frames-hi}{52}
\nbdef{sofar-frames-lo}{5}
\nbdef{sofar-frames-med}{37}
\nbdef{sofar-longer-added-hi}{five}
\nbdef{sofar-longer-added-lo}{one}
\nbdef{sofar-longer-low-hi}{8\%}
\nbdef{sofar-longer-low-lo}{5\%}
\nbdef{sofar-longer-low-names}{GPT-6 Astra, GPT-6.1 Sol, Claude Fable 5.2, and Gemini 4 Argon}
\nbdef{sofar-longer-rest-hi}{83\%}
\nbdef{sofar-longer-rest-lo}{26\%}
\nbdef{sofar-longer-rest-n}{twelve}
\nbdef{sofar-longer-sets}{273}
\nbdef{sofar-longer-walks}{eighteen}
\nbdef{sofar-start}{4}
\nbdef{sofar-steps-hi}{eight}
\nbdef{sofar-steps-lo}{two}
\nbdef{sofar-told-missed-min}{twenty}
\nbdef{sofar-told-missed-models-n}{eleven}
\nbdef{sofar-told-missed-plan-n}{seven}
\nbdef{sofar-told-rest-hi}{57\%}
\nbdef{sofar-told-rest-lo}{1\%}
\nbdef{sofar-told-strong-hi}{79\%}
\nbdef{sofar-told-strong-lo}{62\%}
\nbdef{step-floor-sim}{39.7}
\nbdef{step-last-rest-hi}{74\%}
\nbdef{step-last-rest-lo}{35\%}
\nbdef{step-last-rest-n}{twelve}
\nbdef{step-last-strong-hi}{27\%}
\nbdef{step-last-strong-lo}{24\%}
\nbdef{step-last-strong-names}{GPT-6 Astra, GPT-6.1 Sol, Claude Fable 5.2, and Gemini 4 Argon}
\nbdef{step-last-truth}{21\%}
\nbdef{step-later-chance-hi}{70\%}
\nbdef{step-later-chance-lo}{52\%}
\nbdef{step-later-hi}{100\%}
\nbdef{step-later-lo}{86\%}
\nbdef{step-later-sim-chance-hi}{60\%}
\nbdef{step-later-sim-chance-lo}{52\%}
\nbdef{step-later-sim-hi}{99\%}
\nbdef{step-later-sim-lo}{84\%}
\nbdef{strong-n}{four}
\nbdef{strong-names}{GPT-6 Astra, GPT-6.1 Sol, Claude Fable 5.2, and Gemini 4 Argon}
\nbdef{tasks-n}{six}
\nbdef{tau-roster-hi}{0.93}
\nbdef{tau-roster-lo}{0.71}
\nbdef{tau-roster-n}{sixteen}
\nbdef{tau-roster-open-ew}{0.57}
\nbdef{tau-roster-open-gt}{0.47}
\nbdef{tr-clear-n}{14}
\nbdef{tr-clear-ok}{14}
\nbdef{tr-kerb-n}{21}
\nbdef{tr-kerb-ok}{20}
\nbdef{tr-turn-plan-n}{11}
\nbdef{tr-turn-plan-ok}{10}
\nbdef{tr-turn-walk-n}{12}
\nbdef{tr-turn-walk-ok}{12}
\nbdef{unparsed-rest-max}{1.3\%}
\nbdef{unparsed-rest-points}{0.5}
\nbdef{unparsed-worst-cell}{\emph{Frontier to the goal} on GrandTour}
\nbdef{unparsed-worst-model}{Cosmos3 Super}
\nbdef{unparsed-worst-points}{1.0}
\nbdef{unparsed-worst-share}{2\%}

\usepackage{array}
\newcolumntype{L}[1]{>{\raggedright\arraybackslash}p{#1}}

\usepackage{colortbl}
\usepackage{tikz}
\definecolor{tk-bg}{HTML}{FFFFFF}
\definecolor{tk-panel}{HTML}{F5F6F8}
\definecolor{tk-panel_2}{HTML}{ECEEF2}
\definecolor{tk-line}{HTML}{DDE1E7}
\definecolor{tk-line_2}{HTML}{C9CED6}
\definecolor{tk-ink}{HTML}{161A22}
\definecolor{tk-ink_2}{HTML}{454C59}
\definecolor{tk-muted}{HTML}{858C99}
\definecolor{tk-on_photo}{HTML}{FFFFFF}
\definecolor{tk-now}{HTML}{2F6DE0}
\definecolor{tk-now_soft}{HTML}{E7EEFC}
\definecolor{tk-next}{HTML}{EC7424}
\definecolor{tk-next_soft}{HTML}{FDEEE3}
\definecolor{tk-sofar}{HTML}{179B66}
\definecolor{tk-sofar_soft}{HTML}{E2F4EC}
\definecolor{tk-human}{HTML}{D94F86}
\definecolor{tk-quadruped}{HTML}{7C5CF0}
\definecolor{tk-wheeled}{HTML}{0AA2C2}
\definecolor{tk-good}{HTML}{179B66}
\definecolor{tk-bad}{HTML}{E0433F}
\definecolor{tk-stop_edge}{HTML}{E0433F}
\definecolor{tk-sim_tag}{HTML}{6B7280}
\definecolor{tk-screen}{HTML}{E6E8EC}
\definecolor{tk-highlight}{HTML}{FFF1A8}
\definecolor{tk-scene_sky_top}{HTML}{CFE0F7}
\definecolor{tk-scene_sky_low}{HTML}{F4F7FB}
\definecolor{tk-scene_ground}{HTML}{E3E1DC}
\definecolor{tk-scene_path}{HTML}{F1EFEA}
\definecolor{tk-scene_wall}{HTML}{F7F5F1}
\definecolor{tk-scene_wall_shade}{HTML}{DCD8D0}
\definecolor{tk-scene_roof}{HTML}{8A6F5A}
\definecolor{tk-scene_roof_shade}{HTML}{6F5746}
\definecolor{tk-scene_door}{HTML}{3A3F4B}
\definecolor{tk-scene_tree}{HTML}{9BB59A}
\definecolor{tk-scene_tree_shade}{HTML}{7F9C80}
\definecolor{tk-scene_trunk}{HTML}{7A6655}
\definecolor{tk-kind_shops}{HTML}{E6B9A2}
\definecolor{tk-kind_public}{HTML}{BCAED6}
\definecolor{tk-kind_warehouses}{HTML}{CDB79A}
\definecolor{tk-kind_stairs}{HTML}{E4DACB}
\definecolor{tk-kind_streets}{HTML}{A8BACB}
\definecolor{tk-kind_construction}{HTML}{ECD182}
\definecolor{tk-kind_wild}{HTML}{86B48F}
\definecolor{tk-kind_parks}{HTML}{CBE5BD}
\definecolor{tk-kind_rural}{HTML}{D3CB98}
\definecolor{tk-kind_underpasses}{HTML}{D6DBE2}
\newcommand{\tabfont}{\fontfamily{Inter-LF}\fontseries{m}\fontshape{n}\selectfont}
\newcommand{\tabnum}{\fontfamily{Inter-TLF}\selectfont}
\newcolumntype{N}{>{\tabnum}r}
\newcolumntype{M}{>{\tabnum}c}
\newcolumntype{V}{>{\tabnum\raggedleft\arraybackslash}p{0.86cm}}
\newcolumntype{C}{>{\centering\arraybackslash}p{0.62cm}}
\newcommand{\tkmedium}{\fontseries{medium}\selectfont}
\newcommand{\tksemibold}{\fontseries{sb}\selectfont}
\newcommand{\tabstyle}{\tabfont\fontsize{7.5}{10}\selectfont\color{tk-ink}\arrayrulecolor{tk-line_2}%
  \setlength{\heavyrulewidth}{0.6pt}\setlength{\lightrulewidth}{0.4pt}\setlength{\cmidrulewidth}{0.4pt}%
  \setlength{\aboverulesep}{2pt}\setlength{\belowrulesep}{2pt}\setlength{\tabcolsep}{4pt}}
\newcommand{\thead}[1]{\textcolor{tk-ink_2}{\fontfamily{Inter-LF}\tkmedium #1}}
\newcommand{\theadii}[2]{\thead{\begin{tabular}[b]{@{}c@{}}#1\\#2\end{tabular}}}
\newcommand{\tsub}[1]{\textcolor{tk-muted}{#1}}
\newcommand{\qlabel}[2]{\textcolor{tk-#1}{\tksemibold #2}}
\newcommand{\qrule}[2]{\arrayrulecolor{tk-#1}\cmidrule[0.6pt]{#2}\arrayrulecolor{tk-line_2}}
\newcommand{\qline}[1]{{\color{tk-#1}\leaders\hrule height 0.6pt\hskip 0pt plus 1filll\kern0pt}}
\newcommand{\rhead}[2]{\makebox[0pt][l]{\hspace{-0.15em}\rotatebox{80}{\textcolor{tk-#1}{\fontfamily{Inter-LF}\tkmedium #2}}}}
\newcommand{\blocklabel}[1]{{\tksemibold #1}}
\newcommand{\sv}[3]{\cellcolor{tk-#1!#2}#3}
\newcommand{\svbest}[3]{\cellcolor{tk-#1!#2}{\bfseries #3}}
\newcommand{\svlow}[1]{\textcolor{tk-muted}{#1}}
\newcommand{\fl}[2]{\textcolor{tk-muted}{#1\textsuperscript{#2}}}
\newcommand{\tunit}[1]{{\fontfamily{Inter-LF}\fontsize{6.5}{7}\selectfont\textcolor{tk-muted}{#1}}}
\newcommand{\nr}{\textcolor{tk-line_2}{--}}

\newcommand{\floattrim}[1]{\ifcsname tk@trim@#1\endcsname\vspace{-\csname tk@trim@#1\endcsname}\fi}
\newcommand{\settrim}[2]{\expandafter\def\csname tk@trim@#1\endcsname{#2}}

\newcommand{\mkyes}{\tikz[baseline=-0.55ex]{\fill[tk-good] (0,0) circle (0.52em);\draw[white,line width=0.75pt,line cap=round,line join=round] (-0.24em,0.0em) -- (-0.07em,-0.17em) -- (0.25em,0.17em);}}
\newcommand{\mkpart}{\tikz[baseline=-0.55ex]{\draw[tk-good,line width=0.55pt] (0,0) circle (0.47em);\fill[tk-good] (0,0) -- (90:0.47em) arc (90:270:0.47em) -- cycle;}}
\newcommand{\mkno}{\tikz[baseline=-0.55ex]{\draw[tk-line_2,line width=0.55pt] (0,0) circle (0.47em);}}
\newcommand{\icin}[1]{\tikz[baseline=0.15em]{\fill[#1] (0,0) -- (0.92em,0) -- (0.92em,0.56em) -- (0.46em,0.98em) -- (0,0.56em) -- cycle;\fill[white] (0.34em,0) rectangle (0.58em,0.36em);}}
\newcommand{\icout}[1]{\tikz[baseline=0.15em]{\path (0,0) (0.92em,0);\fill[#1] (0.38em,0) rectangle (0.54em,0.36em);\fill[#1] (0.46em,0.6em) circle (0.4em);}}

\makeatletter
\newcounter{finding}
\AtEndPreamble{\crefname{finding}{Finding}{Findings}\Crefname{finding}{Finding}{Findings}}
\newcommand{\tk@findfont}{\fontfamily{Inter-LF}\fontsize{8.625}{10.5}\selectfont}
\newcommand{\tk@findpointerfont}{\fontfamily{Inter-LF}\fontsize{7.125}{9}\selectfont}
\newlength\tk@fpad
\newlength\tk@fgap
\newlength\tk@fpadtop\newlength\tk@fpadbot\newlength\tk@fskipabove\newlength\tk@fskipbelow
\AtBeginDocument{%
  \begingroup\tk@findfont
    \global\tk@fpadtop=\dimexpr\tk@fpad-\ht\strutbox+\fontcharht\font`H\relax
    \global\tk@fpadbot=\dimexpr\tk@fpad-\dp\strutbox\relax
  \endgroup
  \global\tk@fskipabove=\dimexpr\tk@fgap-5pt\relax
  \begingroup\normalfont\normalsize
    \global\tk@fskipbelow=\dimexpr\tk@fgap-\baselineskip+\fontcharht\font`H\relax
  \endgroup}
\def\tk@fbefore{\par\nobreak\vskip-\prevdepth\nointerlineskip\vskip\tk@fskipabove\parskip\z@\noindent}
\newtcolorbox{tk@findcard}[1]{enhanced,frame hidden,boxrule=0pt,boxsep=0pt,colback=tk-#1!14,arc=6pt,
  left=\tk@fpad,right=\tk@fpad,top=\tk@fpadtop,bottom=\tk@fpadbot,before=\tk@fbefore,before nobreak=\tk@fbefore,
  after={\par\prevdepth\z@\nobreak\vskip\tk@fskipbelow\@afterindentfalse\@afterheading}}
\newcommand{\tk@findline}[4]{\tk@findfont\raggedright\strut{\tksemibold\color{tk-#1!75!black}#2}\enspace{\tkmedium\color{tk-ink}#3}%
  \hfill{\tk@findpointerfont\color{tk-muted}\hypersetup{linkcolor=tk-muted}\enspace#4}\strut}
\newcommand{\finding}[4][]{\begin{tk@findcard}{#2}\refstepcounter{finding}\if\relax\detokenize{#1}\relax\else\label{#1}\fi
  \tk@findline{#2}{Finding~\thefinding}{#3}{#4}\end{tk@findcard}}
\newcommand{\findingslot}[2]{\begin{tk@findcard}{#1}\tk@findline{#1}{Finding}{#2}{}\end{tk@findcard}}
\makeatother

\makeatletter
\newcommand{\tk@promptfont}{\fontencoding{T1}\fontfamily{zi4}\fontseries{m}\fontshape{n}\fontsize{6.375}{7.5}\selectfont}
\newcommand{\tk@prompthead}{\fontfamily{Inter-LF}\fontsize{6.375}{7.5}\selectfont}
\def\tk@pacc{ink}
\newtcolorbox{promptbox}[3][]{enhanced,frame hidden,boxrule=0pt,boxsep=0pt,colback=tk-panel,arc=4.5pt,
  left=6pt,right=6pt,top=6pt,bottom=6pt,before skip=0pt,after skip=0pt,
  before upper={\def\tk@pacc{#2}\raggedright\tk@prompthead{\tksemibold\color{tk-#2}#3}\par\vspace{2pt}\tk@promptfont\color{tk-ink}},#1}
\newcommand{\pl}[1]{\par\hangindent=2em\hangafter=1\noindent\strut#1}
\newcommand{\pph}[1]{\textcolor{tk-\tk@pacc}{\textless#1\textgreater}}
\newcommand{\pmuted}[1]{\textcolor{tk-muted}{#1}}
\makeatother

\makeatletter
\newcommand{\spanning}[1]{\begingroup
  \renewenvironment{table*}[1][]{\def\@captype{table}\centering}{\par}%
  \renewenvironment{figure*}[1][]{\def\@captype{figure}\centering}{\par}%
  \input{#1}\endgroup\vspace{12pt}}
\newcommand{\supplementlayout}{%
  \def\cvprsect##1{\cvprsection{##1}}\def\cvprsubsect##1{\cvprsubsection{##1}}\def\cvprsubsubsect##1{\cvprsubsubsection{##1}}%
  \def\@seccntformat##1{\csname the##1\endcsname.\hskip 0.35em}%
  \renewcommand{\floatpagefraction}{0.8}\renewcommand{\dblfloatpagefraction}{0.8}%
  \setlength{\@fptop}{0pt}\setlength{\@fpsep}{\floatsep}\setlength{\@fpbot}{0pt plus 1fil}%
  \setlength{\@dblfptop}{0pt}\setlength{\@dblfpbot}{0pt plus 0.01fil}%
  \etocdepthtag.toc{suppl}\etocsettagdepth{main}{none}\etocsettagdepth{suppl}{subsection}%
  \def\tocleaders{\leaders\hbox to .6em{\hss{\color{black!30}.}\hss}\hfill}%
  \etocsettocstyle{}{}%
  \etocsetstyle{section}{}{\vspace{2.5pt}}{\noindent\makebox[1.9em][l]{\bfseries\etocnumber}{\bfseries\etocname}\nobreak\tocleaders\nobreak\makebox[1.4em][r]{\bfseries\etocpage}\par}{}%
  \etocsetstyle{subsection}{}{}{\noindent\hspace*{1.9em}\makebox[2.3em][l]{\etocnumber}\etocname\nobreak\tocleaders\nobreak\makebox[1.4em][r]{\etocpage}\par}{}}
\makeatother
\newcommand{\supplementtitle}{%
  \centering{\Large\bfseries \thetitle\par}\vspace{0.5em}{\large Supplementary Material\par}\vspace{1.2em}
  \begingroup\hypersetup{linkcolor=black}\small\raggedright
  \noindent\rule{\textwidth}{0.4pt}\par\vspace{3pt}
  \begin{multicols}{2}\setlength{\columnsep}{0.3125in}\tableofcontents\end{multicols}
  \vspace{-2pt}\noindent\rule{\textwidth}{0.4pt}\par\endgroup\vspace{1.2em}}

\ifdefined\preprint\settrim{fig:case-now-inview}{10pt}\settrim{tab:effort}{12pt}\fi

\definecolor{cvprblue}{rgb}{0.21,0.49,0.74}
\ifdefined\mainonly\usepackage{xr-hyper}\fi
\ifdefined\supplonly\usepackage{xr-hyper}\fi
\usepackage[pagebackref,breaklinks,colorlinks,allcolors=cvprblue]{hyperref}
\ifdefined\preprint\hypersetup{pdftitle={\benchname: \papertitle}, pdfauthor={\paperauthorsplain}}\fi
\makeatletter
\ifdefined\supplonly\def\hyper@readexternallink#1\\#2#3#4{#4}\fi
\makeatother
\usepackage{etoc}
\usepackage{multicol}

\def\confName{CVPR}
\def\confYear{2027}

\title{\benchname: \papertitle}

\ifdefined\preprint\author{\paperauthors}\else\author{}\fi

\begin{document}
\ifdefined\supplonly\else
\etocdepthtag.toc{main}
\twocolumn[{%
\renewcommand\twocolumn[1][]{#1}%
\maketitle
\begin{center}
  \centering
  \includegraphics[width=\textwidth]{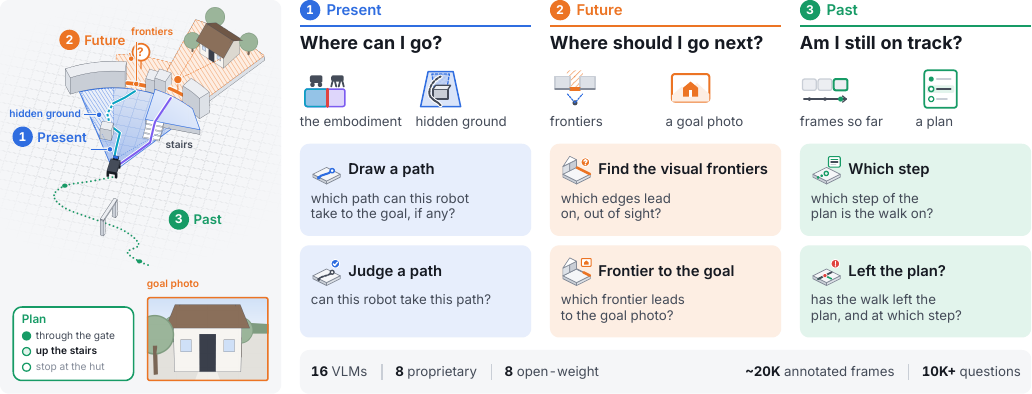}
  \captionof{figure}{\textbf{Overview of \benchname.} At individual moments along real and simulated walks, \benchname evaluates VLMs on three core navigation questions: \emph{where can I go now}, \emph{where should I go next}, and \emph{am I still on track}? Each question is tested through two tasks, and we evaluate \nb{roster-ran-n} proprietary and open-weight models on over \nb{questions-over} questions, with about \nb{pool-frames-about} real frames annotated. }
  \label{fig:teaser}
\end{center}

}]
\ifdefined\preprint\paperauthornotes\fi
\begin{abstract}
Vision-language models (VLMs) are increasingly used for robot navigation, yet evaluating them in the open world remains difficult: indoor simulations lack real-world visual complexity, real-robot trials are costly to scale, and episode-level success rates hide individual decision errors.
We introduce \benchname, a benchmark that decomposes navigation into step-level decisions across three core questions: \textbf{where the robot can go now, where it should go next, and whether it remains on track}.
\benchname spans \nb{tasks-n} tasks and over \nb{questions-over} questions drawn from both real-world recordings and indoor simulators.
To evaluate open-ended path planning without relying on reference trajectories, we annotate about \nb{pool-frames-about} real frames with layered image-space masks of traversable terrain, embodiment-specific obstacles, and occluded ground.
Evaluating \nb{roster-ran-n} proprietary and open-weight VLMs, we find that while simulation broadly preserves model rankings, it obscures critical failure modes that emerge on real footage.
In real scenes, only \nb{floors-clear-n} models outperform image-blind baselines across all tasks, and the strongest open-weight models still trail leading proprietary ones by \nb{open-model-gap-lo} to \nb{open-model-gap-hi} percentage points.
Even the top-performing models frequently fail on partially occluded paths and need an estimated \nb{cost-leading-s-lo} to \nb{cost-leading-s-hi} seconds per decision, highlighting challenges in accurate open-world reasoning and real-time deployment.

\end{abstract}

\section{Introduction}
\label{sec:intro}

Classical robot navigation relies on a modular pipeline that builds a map, localizes the robot, explores frontiers, and plans collision-free paths~\cite{yamauchi1997frontier,gervet2023navigating}.
Subsequent work replaced individual stages with learned modules~\cite{chaplot2020semexp,gervet2023navigating} or end-to-end neural policies~\cite{zhu2017target,gupta2017cognitive,savva2019habitat}.
More recently, vision-language models (VLMs) have been adopted either by fine-tuning specialist policies that output actions or waypoints~\cite{zhang2024navid,cheng2024navila,zhang2024uninavid,zhang2025navfom,wang2026lightnav,chu2026abotn0,zhang2026qwenrobotnav}, or by pairing off-the-shelf VLMs with an agentic harness that executes their high-level decisions~\cite{li2026agenticnav,chen2026harnessvln,zhang2026supernav}.
Regardless of how the goal is specified~\cite{anderson2018evaluation}, any navigator in the open world must continuously answer three core navigation questions (\cref{fig:teaser}), echoing classic accounts of human wayfinding~\cite{downs1977maps,montello2005navigation}: \emph{where can I go now}, \emph{where should I go next}, and \emph{am I still on track}?
In practice, stairs passable for a quadruped~\cite{agarwal2022legged} block a wheeled robot, only one visible frontier may lead towards the target, and a single wrong turn can take the robot off the plan.

When a VLM drives the robot, we need to know which of these decisions it can make reliably in the open world.
However, existing navigation benchmarks~\cite{anderson2018r2r,batra2020objectnav,gao2025octonav,sun2026omninavbench,wu2026navverse} cannot yet answer this question, for two main reasons.

\textbf{(1)~Lack of open-world complexity.}
Most navigation benchmarks rely on indoor simulators~\cite{savva2019habitat,yokoyama2024hm3dovon,khanna2024goat} with visual domain gaps and noisy goal labels~\cite{gervet2023navigating}, while reconstructed outdoor simulations remain static and prone to rendering artefacts~\cite{liu2025wanderland,gong2026poinav}.
Real-robot trials capture the true open-world complexity but are costly to scale across models~\cite{kadian2020sim2real,gervet2023navigating}.
Although autonomous driving benchmarks test VLMs on real driving footage~\cite{sima2024drivelm,xie2025vlms,marcu2024lingoqa}, roads are structured by lanes, maps, and traffic rules, whereas off-road and pedestrian robots must infer traversability and routes from unstructured visual input for their own embodiments.

\textbf{(2)~Coarse episode-level evaluation.}
Closed-loop metrics such as success rate and SPL collapse an entire trajectory into a single score~\cite{anderson2018evaluation,batra2020objectnav}.
When an episode fails, they cannot disentangle whether the model misjudged the ground, picked the wrong frontier, or lost track of the plan without manual log inspection~\cite{gervet2023navigating}, and agentic harnesses can further hide VLM reasoning errors~\cite{li2026agenticnav,chen2026harnessvln,zhang2026supernav}.
Existing VLM benchmarks score individual decisions, but none covers all three navigation questions (\cref{tab:related}).

We introduce \benchname, a navigation reasoning benchmark that evaluates all three questions on real-world egocentric recordings captured indoors and outdoors by quadruped robots and human walkers~\cite{tuna2026grandtour,akhtyamov2025egowalk,liu2025wanderland}.
Each question is designed in two ways (\cref{fig:tasks}):
(1)~drawing a traversable path or verifying a candidate path;
(2)~identifying all visual frontiers or selecting the frontier leading towards a goal image; and
(3)~identifying the current instruction step or detecting whether a walk has deviated from a plan given a video history.
\benchname comprises \nb{data-real-questions} questions on real footage and \nb{data-sim-questions} questions in simulated indoor scenes~\cite{yokoyama2024hm3dovon,ku2020rxr} (\cref{sec:suppl-data}) to directly compare simulated and real-world evaluation.
As real-world navigation planners must be responsive, we also report each answer's estimated generation time and cost (\cref{sec:results-cost}).

To evaluate path generation without relying on a single recorded trajectory, we annotate about \nb{pool-frames-about} real frames with layered image-space masks of embodiment-specific traversable terrain, blocking boundaries, and occluded ground (\cref{sec:data-annotation}).
Any candidate path is legal if it stays on traversable ground without crossing a blocking boundary, allowing the same scene to test multiple embodiments and generate new path questions without re-annotation (\cref{sec:data-keys}).
We also include an image-blind baseline (\emph{blind floor})~\cite{thomason2019shifting} for every task, the strongest of several simple strategies that each answer without the image (\cref{sec:data-floors}).

Evaluating \nb{roster-ran-n} proprietary and open-weight VLMs across reasoning settings, we find that simulation broadly preserves model rankings but misses failures found in real scenes (\cref{sec:results-sim}).
On real footage, only \nb{floors-clear-n} models (\nb{floors-clear-open-n} open-weight) beat the blind floor on every task (\cref{tab:main}).
The best open-weight models fall behind leading proprietary models by \nb{open-model-gap-lo} to \nb{open-model-gap-hi} points across tasks (\cref{sec:results-overview}), and human participants still beat the strongest model (\cref{tab:human}).

In judging where a robot can go, every model responds to the embodiment, yet all accept legal paths less often when part of the path is hidden (\cref{sec:results-now}).
In choosing where to go next, models miss many visual frontiers, and most lose accuracy when the goal lies to the side (\cref{sec:results-next}).
In tracking progress, the top \nb{cost-leading-n} models reliably detect when a walk leaves its plan, but every model tends to place the walk further along the plan than the frames show (\cref{sec:results-sofar}).

Accuracy also takes time: the \nb{cost-leading-n} leading models need an estimated median of \nb{cost-leading-s-lo} to \nb{cost-leading-s-hi} seconds and \nb{cost-leading-usd-lo} to \nb{cost-leading-usd-hi} per answer, depending on the task.
\nb{cost-open-clear-name}, the only open-weight model above every blind floor, needs an estimated \nb{cost-open-clear-s-lo} to \nb{cost-open-clear-s-hi} seconds per answer.
Lowering the reasoning effort does not avoid this trade-off: for the \nb{effort-ladder-n} models above every blind floor that we ran at four efforts, stepping down from \texttt{xhigh} to \texttt{low} cuts generation time by \nb{effort-low-less-lo} to \nb{effort-low-less-hi} but lowers mean accuracy by \nb{effort-low-gap-lo} to \nb{effort-low-gap-hi} points (\cref{tab:effort}).
Current VLMs therefore still struggle to combine reliable open-world decisions with efficient inference.

\begin{table*}[t]
  \centering
  {\tabstyle\setlength{\tabcolsep}{2.1pt}
  \begin{tabular}{@{}lL{3.2cm}L{2.9cm}cccccc@{}}
    \toprule
    \thead{Benchmark} & \thead{Footage} & \thead{Output} & \theadii{Real}{footage} & \theadii{Indoor /}{outdoor} & \theadii{Cross-}{embodiment} & \theadii{Judges}{any path} & \theadii{Progress}{or arrival} & \theadii{Left the}{plan} \\
    \midrule
    NavBench~\cite{qiao2025navbench} & \tsub{simulated panoramas} & an option, a count, a view & \mkno & \icin{tk-good}\hspace{0.2em}\hphantom{\icout{white}} & \mkno & \mkpart & \mkyes & \mkpart \\
    UrbanVideo-Bench~\cite{zhao2025urbanvideobench} & \tsub{drone video} & an option & \mkpart & \hphantom{\icin{white}}\hspace{0.2em}\icout{tk-good} & \mkno & \tsub{--} & \mkyes & \mkno \\
    EPIC-Bench~\cite{shan2026epicbench} & \tsub{public images} & boxes; a path & \mkyes & \icin{tk-good}\hspace{0.2em}\icout{tk-good!35} & \mkno & \mkpart & \mkno & \mkno \\
    NaviTrace~\cite{windecker2026navitrace} & \tsub{real images} & a 2D trace & \mkyes & \icin{tk-good!35}\hspace{0.2em}\icout{tk-good} & \mkyes & \mkno & \mkno & \mkno \\
    CapNav~\cite{su2026capnav} & \tsub{rendered scan tours} & yes or no; a room path & \mkno & \icin{tk-good}\hspace{0.2em}\hphantom{\icout{white}} & \mkyes & \mkpart & \mkno & \mkno \\
    EgoPathBench~\cite{zhao2026egopathbench} & \tsub{rendered frames} & waypoint numbers & \mkno & \icin{tk-good}\hspace{0.2em}\hphantom{\icout{white}} & \mkpart & \mkpart & \mkno & \mkno \\
    CitySeeker~\cite{wang2026cityseeker} & \tsub{street-view panoramas} & a view; stop or go & \mkyes & \hphantom{\icin{white}}\hspace{0.2em}\icout{tk-good} & \mkno & \mkpart & \mkyes & \mkno \\
    H* Bench~\cite{yu2025hstarbench} & \tsub{360\textdegree{} panoramas} & head turns; a heading & \mkyes & \icin{tk-good}\hspace{0.2em}\icout{tk-good} & \mkno & \tsub{--} & \mkno & \mkno \\
    \midrule
    \rowcolor{tk-panel}{\tksemibold \benchname} & \tsub{real walks; a simulated set} & paths, choices, steps & \mkyes & \icin{tk-good}\hspace{0.2em}\icout{tk-good} & \mkyes & \mkyes & \mkyes & \mkyes \\
    \bottomrule
  \end{tabular}\par}
  \caption[Comparison with VLM navigation benchmarks.]{\textbf{Comparison with VLM navigation benchmarks.} \icin{tk-good}~indoor and \icout{tk-good}~outdoor scenes (faint when they are a minor share). \emph{Cross-embodiment}: ground-truth answers depend on the embodiment. \emph{Judges any path}: evaluates arbitrary model-generated paths for feasibility rather than proximity to reference traces (\mkpart: constrained to a corridor, graph, or fixed waypoints; --: no path generation). \emph{Left the plan}: detects route deviations and identifies the departure step. \mkyes~supported, \mkpart~partial, \mkno~not supported.}
  \label{tab:related}
  \floattrim{tab:related}
\end{table*}

\noindent We claim the following contributions:
\begin{itemize}
\item \textbf{An open-world navigation reasoning benchmark for VLMs.}
\benchname decomposes navigation into three questions, each tested by two tasks on real and simulated footage, with an image-blind baseline (\cref{sec:tasks-design,sec:data-floors}).
\item \textbf{Layered annotations for path evaluation.}
Layered image-space masks on about \nb{pool-frames-about} real frames let us check any model-drawn path for each embodiment without a reference route, and create new questions from the same frames without any new annotation (\cref{sec:data-annotation,sec:data-keys}).
\item \textbf{Diagnosis of VLM capabilities and inference cost.}
We evaluate \nb{roster-ran-n} proprietary and open-weight VLMs across reasoning settings and measure how simulation and real footage differ, where each question fails, and how accuracy trades against time and cost (\cref{sec:results}).
\end{itemize}

\section{Related Work}
\label{sec:related}
\paragraph{VLMs in navigation systems.}
Prior work has used VLMs to answer all three navigation questions, but typically within full closed-loop pipelines or in simulation.
For local waypoint or path selection, agentic systems query a VLM to choose where to move in the camera view~\cite{li2026agenticnav,zhang2026supernav,chen2025aoplanner}, yet evaluate only end-to-end episode success.
For exploration, frontier-based navigators use VLMs to rank candidate frontiers on a map or image~\cite{yokoyama2024vlfm,padillacerdio2026openfrontier,cai2026intentnav}, while dedicated detectors predict frontiers from single frames~\cite{sun2025frontiernet,shah2026wildos} without benchmarking against human-annotated visual frontiers.
For route tracking, LLM and VLM agents track their progress~\cite{zhou2024navgpta,chen2026harnessvln,zhang2026supernav}, others learn progress monitors~\cite{ma2019selfmonitoring} or instruction-trajectory alignment~\cite{huang2019transferable}, and detectors trained in simulation flag instruction errors~\cite{taioli2024mind,zhao2023hallucination}.
We instead evaluate general-purpose VLMs directly on each of these decisions using real-world egocentric walk recordings.

\paragraph{Closed-loop navigation benchmarks.}
Closed-loop evaluation mostly relies on scanned or synthetic indoor environments, covering instruction following~\cite{krantz2020vlnce,ku2020rxr}, object search~\cite{yokoyama2024hm3dovon,khanna2024goat}, or multi-task and cross-embodiment settings~\cite{gao2025octonav,sun2026omninavbench,wang2025vlnpe}.
Recent efforts extend simulation to outdoor environments by reconstructing real-world scenes~\cite{liu2025wanderland,gong2026poinav} or building city-scale models from map tiles~\cite{wu2026navverse}.
These benchmarks score complete episodes in simulation; we complement them by diagnosing step-level decisions on real-world recordings alongside an indoor simulated set.

\begin{figure*}[t]
  \centering
  \includegraphics[width=\textwidth]{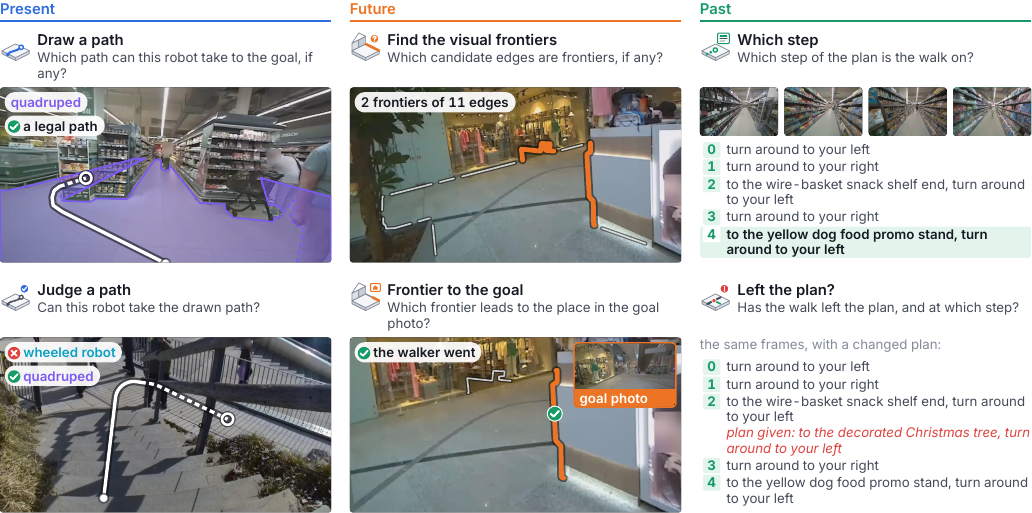}
  \caption{\textbf{Example questions and ground-truth answer keys across the six tasks.} \qname{now}: layered traversable masks with a legal model-drawn path (top, dashed where occluded) and a candidate path judged for both embodiments (bottom). \qname{next}: identifying true visual frontiers among boundary segments (top) and selecting the frontier leading to the goal image (bottom). \qname{sofar}: identifying the current instruction step from video history (top) and detecting a perturbed off-plan step in red (bottom).}
  \label{fig:tasks}
\end{figure*}

\paragraph{Open-loop navigation benchmarks.}
Offline evaluations directly query VLMs (\cref{tab:related}) to predict feasible paths~\cite{windecker2026navitrace,shan2026epicbench,zhao2026egopathbench,su2026capnav}, headings towards named targets~\cite{yu2025hstarbench}, or route progress and arrival~\cite{qiao2025navbench,zhao2025urbanvideobench,wang2026cityseeker}.
Most evaluate predictions by proximity to a single reference trajectory, multiple-choice selection, or traversal on a fixed graph.
Closest to our traversability tasks, NaviTrace~\cite{windecker2026navitrace} scores drawn paths by distance to expert traces under an embodiment penalty map, which still penalizes legal paths that diverge from the reference traces.
We instead verify whether a predicted path remains within layered traversable masks annotated for each embodiment (\cref{sec:data-keys}).
More broadly, existing benchmarks each target isolated aspects of navigation, whereas \benchname jointly evaluates local traversability, frontier-based exploration, and route tracking on real footage.

\paragraph{Spatial and temporal reasoning in VLMs.}
Broader perception benchmarks show that leading VLMs still lag behind humans in estimating distances, directions, and 3D layouts~\cite{yang2024vsibench,majumdar2024openeqa,ramakrishnan2025space,mahendran2026kilometervision}, and gains on indoor benchmarks often fail to transfer to open-world scenes~\cite{wu2025indoor}.
Similarly, video benchmarks reveal persistent weaknesses in temporal ordering and motion understanding~\cite{liu2024tempcompass,li2024mvbench,xiao2021nextqa} as well as single-frame shortcuts~\cite{buch2022revisiting}, while embodied reasoning models are evaluated primarily on manipulation and driving~\cite{team2025geminirobotics,team2025geminirobotics15,nvidia2025cosmosreason}.
These benchmarks mostly ask what is where or what happened when; \benchname instead asks where a specific embodiment can move, which frontier leads to the goal, and whether the robot remains on its plan.

\section{The \benchname Benchmark}
\label{sec:tasks}
\label{sec:data}

\benchname evaluates VLMs' navigation reasoning across six tasks, two for each core question, at single moments along egocentric recordings and simulated scenes (\cref{fig:tasks}).

\subsection{Task Design}
\label{sec:tasks-design}

\qpara{now}
We show a frame marked with a start point and a goal point, and specify the target embodiment, either a quadruped or a wheeled robot (\cref{fig:tasks}, left).
\begin{tasklist}
\task{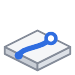}{Draw a path} asks the model to draw a path from the start to the goal, marking any segments that pass behind occluders, or to declare the goal  as unreachable.
\task{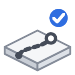}{Judge a path} asks whether a candidate path drawn on the frame between them is legal for that embodiment.
\end{tasklist}

\qpara{next}
We overlay numbered candidate segments along the boundary of visible traversable ground (\cref{fig:tasks}, middle).
\begin{tasklist}
\task{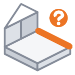}{Find the visual frontiers} asks which candidates (if any) are true visual frontiers, where the traversable ground continues on into unseen explorable space~\cite{schmittle2025lrn,shah2026wildos,padillacerdio2026openfrontier}.
\task{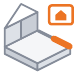}{Frontier to the goal} offers only true frontiers and asks which one leads to a goal photo taken later in the walk.
\end{tasklist}

\qpara{sofar}
We provide the sequence of frames observed so far along with a multi-step instruction plan (\cref{fig:tasks}, right).
\begin{tasklist}
\task{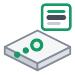}{Which step} asks which step of the plan the walk is on.
\task{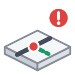}{Left the plan?} asks whether the walk has deviated from the plan and, if so, at which step the deviation begins.
\end{tasklist}

\subsection{Data Sources and Annotations}
\label{sec:data-sources}
\label{sec:data-annotation}

We sample real-world episodes from multiple datasets spanning diverse indoor and outdoor scenes (\cref{fig:scenes}): quadruped recordings in GrandTour~\cite{tuna2026grandtour}, and human walks in EgoWalk~\cite{akhtyamov2025egowalk} and Wanderland~\cite{liu2025wanderland}.
To compare simulation with real footage under the same tasks, we also build an indoor simulated set from HM3D-OVON episodes~\cite{yokoyama2024hm3dovon} and Matterport3D RxR routes~\cite{ku2020rxr,chang2017matterport3d}.
In total, \benchname contains over \nb{questions-over} questions.
Details on the sources and on the question distributions are given in \cref{sec:suppl-data,sec:suppl-questions}.

\begin{figure}[t]
  \centering
  \includegraphics[width=\columnwidth]{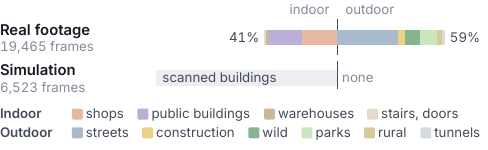}
  \caption{\textbf{Scene distribution of real and simulated frames.} Real recordings span diverse indoor and outdoor environments, whereas the simulated set is indoor only (per-dataset breakdown in \cref{sec:suppl-data}).}
  \label{fig:scenes}
\end{figure}

\begin{figure*}[t]
  \centering
  \includegraphics[width=\textwidth]{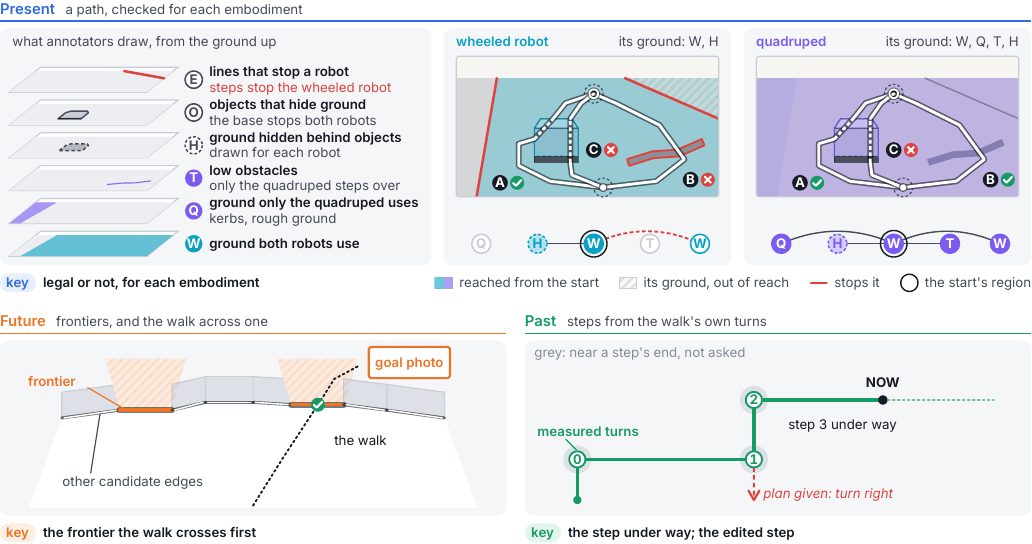}
  \caption{\textbf{Constructing ground-truth answer keys on real footage.} \qname{now}: a path is legal if it remains within the embodiment's connected traversable mask (quadruped or wheeled) without crossing blocking boundaries. \qname{next}: frontier candidates combine annotated frontiers with length-matched boundary segments; the goal frontier is the first frontier crossed by the projected trajectory. \qname{sofar}: step boundaries follow odometry-measured turns, and single-step edits define off-plan departures.}
  \label{fig:keys}
\end{figure*}

To evaluate navigation decisions on real footage without 3D scene reconstructions, we annotate about \nb{pool-frames-about} frames in image space (\cref{fig:keys}), with full protocol details in \cref{sec:suppl-protocol}:
\begin{stages}
\item \stage{Traversable ground.} Refining initial mask proposals, annotators mark ground that both robots can traverse and additional ground that only the quadruped can traverse (e.g., stairs, kerbs, grass, or low obstacles such as hoses).
\item \stage{Occluded ground.} Where foreground objects hide the ground, annotators outline the occluding object and trace the traversable ground behind it for each embodiment.
\item \stage{Blocking boundaries.} Annotators trace the edges that block movement: stairs, steep slopes, and escalators stop the wheeled robot, and other blocked edges stop both.
\item \stage{Visual frontiers.} On the edge of visible traversable ground, annotators mark where it continues out of view.
\item \stage{Trajectory and route plan.} From odometry, we project the camera path and detect turns to write stepwise plans tied to an instance map of named landmarks.
\end{stages}
In the simulated set, equivalent masks and frontiers come directly from the simulator's navigation mesh, while plans come from segmented RxR instructions~\cite{ku2020rxr} (\cref{sec:suppl-sim}).

\subsection{Question Construction and Contrast Pairs}
\begin{table*}[t]
  \centering
  {\tabstyle\setlength{\tabcolsep}{2pt}
  \begin{tabular}{@{}lVV!{\color{white}\vrule width 5pt}VV!{\color{white}\vrule width 5pt}VV!{\color{white}\vrule width 5pt}VV!{\color{white}\vrule width 5pt}VV!{\color{white}\vrule width 5pt}VV@{}}
    \toprule
     & \multicolumn{4}{c}{\qlabel{now}{Present}} & \multicolumn{4}{c}{\qlabel{next}{Future}} & \multicolumn{4}{c}{\qlabel{sofar}{Past}} \\[-5pt]
     & \multicolumn{4}{@{\hspace{4pt}}c@{\hspace{4pt}}}{\qline{now}} & \multicolumn{4}{@{\hspace{4pt}}c@{\hspace{4pt}}}{\qline{next}} & \multicolumn{4}{@{\hspace{4pt}}c@{\hspace{4pt}}}{\qline{sofar}} \\[-1pt]
     & \multicolumn{2}{c}{\tiso{draw}} & \multicolumn{2}{c}{\tiso{judge}} & \multicolumn{2}{c}{\tiso{openings}} & \multicolumn{2}{c}{\tiso{goal}} & \multicolumn{2}{c}{\tiso{step}} & \multicolumn{2}{c}{\tiso{left}} \\[-1pt]
    \thead{Model} & \multicolumn{2}{c}{\thead{Draw a path}} & \multicolumn{2}{c}{\thead{Judge a path}} & \multicolumn{2}{c}{\thead{Visual frontiers}} & \multicolumn{2}{c}{\thead{Frontier to goal}} & \multicolumn{2}{c}{\thead{Which step}} & \multicolumn{2}{c}{\thead{Left the plan?}} \\[-2pt]
     & \multicolumn{2}{c}{\tunit{\% correct}} & \multicolumn{2}{c}{\tunit{\% correct}} & \multicolumn{2}{c}{\tunit{F1}} & \multicolumn{2}{c}{\tunit{\% correct}} & \multicolumn{2}{c}{\tunit{\% correct}} & \multicolumn{2}{c}{\tunit{balanced}} \\[-1pt]
     & \multicolumn{1}{r}{\tunit{real}} & \multicolumn{1}{r}{\tunit{sim}} & \multicolumn{1}{r}{\tunit{real}} & \multicolumn{1}{r}{\tunit{sim}} & \multicolumn{1}{r}{\tunit{real}} & \multicolumn{1}{r}{\tunit{sim}} & \multicolumn{1}{r}{\tunit{real}} & \multicolumn{1}{r}{\tunit{sim}} & \multicolumn{1}{r}{\tunit{real}} & \multicolumn{1}{r}{\tunit{sim}} & \multicolumn{1}{r}{\tunit{real}} & \multicolumn{1}{r}{\tunit{sim}} \\
    \midrule
    \tsub{Blind floor} & \fl{32.2}{} & \fl{4.8}{} & \fl{64.0}{} & \fl{50.0}{} & \fl{32.1}{} & \fl{43.3}{} & \fl{51.6}{} & \fl{55.0}{} & \fl{58.3}{} & \fl{39.7}{} & \fl{50.0}{} & \fl{50.0}{} \\[1pt]
    \addlinespace[2pt]
    \multicolumn{13}{@{}l}{\blocklabel{Proprietary}} \\
    \quad GPT-6 Astra \tsub{xhigh} & \sv{now}{37}{69.7} & \svbest{now}{40}{62.0} & \sv{now}{35}{82.1} & \sv{now}{39}{90.0} & \sv{next}{36}{64.9} & \svbest{next}{40}{64.2} & \sv{next}{38}{81.4} & \svbest{next}{40}{96.6} & \svbest{sofar}{40}{93.6} & \sv{sofar}{23}{60.0} & \svbest{sofar}{40}{85.7} & \sv{sofar}{38}{76.9} \\
    \quad GPT-6.1 Sol \tsub{xhigh} & \sv{now}{36}{68.6} & \sv{now}{39}{60.4} & \sv{now}{33}{81.0} & \sv{now}{37}{87.6} & \sv{next}{32}{60.9} & \sv{next}{33}{59.8} & \sv{next}{32}{76.2} & \sv{next}{39}{94.8} & \sv{sofar}{36}{89.6} & \sv{sofar}{22}{57.9} & \sv{sofar}{38}{83.9} & \sv{sofar}{35}{74.3} \\
    \quad GPT-6 Luna \tsub{xhigh} & \sv{now}{15}{43.4} & \sv{now}{31}{47.6} & \sv{now}{19}{72.3} & \sv{now}{17}{62.9} & \sv{next}{11}{37.3} & \svlow{26.1} & \sv{next}{17}{61.6} & \sv{next}{19}{71.3} & \svlow{48.6} & \sv{sofar}{7}{41.2} & \sv{sofar}{8}{51.8} & \sv{sofar}{11}{54.2} \\
    \quad Claude Fable 5.2 \tsub{xhigh} & \sv{now}{37}{69.9} & \sv{now}{39}{59.7} & \sv{now}{37}{83.7} & \sv{now}{36}{87.3} & \svbest{next}{40}{69.2} & \sv{next}{32}{59.3} & \svbest{next}{40}{83.6} & \sv{next}{40}{96.3} & \sv{sofar}{38}{91.5} & \sv{sofar}{32}{70.2} & \sv{sofar}{38}{83.6} & \sv{sofar}{40}{77.9} \\
    \quad Claude Opus 5.5 \tsub{xhigh} & \sv{now}{21}{50.7} & \sv{now}{32}{48.8} & \sv{now}{28}{78.1} & \sv{now}{27}{76.2} & \sv{next}{34}{62.3} & \sv{next}{26}{55.3} & \sv{next}{33}{76.9} & \sv{next}{38}{93.6} & \sv{sofar}{22}{74.4} & \sv{sofar}{23}{59.3} & \sv{sofar}{32}{77.6} & \sv{sofar}{34}{72.9} \\
    \quad Claude Sonnet 5.5 \tsub{xhigh} & \sv{now}{21}{49.9} & \sv{now}{31}{46.7} & \sv{now}{23}{74.9} & \sv{now}{20}{67.2} & \sv{next}{30}{58.1} & \svlow{42.4} & \sv{next}{26}{70.0} & \sv{next}{33}{88.6} & \svlow{57.3} & \sv{sofar}{15}{50.7} & \sv{sofar}{23}{67.8} & \sv{sofar}{21}{62.7} \\
    \quad Claude Haiku 5.5 \tsub{xhigh} & \sv{now}{10}{37.5} & \sv{now}{22}{32.3} & \sv{now}{6}{64.1} & \sv{now}{16}{61.8} & \sv{next}{20}{47.7} & \svlow{31.6} & \sv{next}{19}{63.8} & \sv{next}{22}{74.7} & \svlow{42.4} & \svlow{37.1} & \sv{sofar}{7}{51.5} & \sv{sofar}{8}{52.0} \\
    \quad Gemini 4 Argon \tsub{high} & \svbest{now}{40}{73.6} & \sv{now}{37}{56.9} & \svbest{now}{40}{85.4} & \svbest{now}{40}{91.7} & \sv{next}{30}{58.0} & \sv{next}{14}{48.0} & \sv{next}{40}{83.5} & \sv{next}{39}{95.6} & \sv{sofar}{36}{89.7} & \svbest{sofar}{40}{79.4} & \sv{sofar}{34}{79.4} & \svbest{sofar}{40}{78.2} \\
    \addlinespace[2pt]
    \multicolumn{13}{@{}l}{\blocklabel{Open weights}} \\
    \quad Kimi K3 \tsub{max} & \sv{now}{7}{33.5} & \sv{now}{24}{35.8} & \sv{now}{10}{66.9} & \sv{now}{7}{51.1} & \sv{next}{17}{44.1} & \svlow{29.4} & \sv{next}{25}{69.7} & \sv{next}{27}{81.3} & \svlow{41.0} & \svlow{37.0} & \svlow{46.0} & \sv{sofar}{12}{54.8} \\
    \quad Qwen3.8-27B & \sv{now}{8}{34.5} & \sv{now}{18}{25.2} & \sv{now}{8}{65.6} & \sv{now}{8}{52.4} & \sv{next}{11}{37.7} & \svlow{29.3} & \sv{next}{22}{66.9} & \sv{next}{27}{80.8} & \svlow{57.2} & \svlow{39.7} & \sv{sofar}{11}{55.6} & \sv{sofar}{18}{59.8} \\
    \quad Qwen3.8 Flash Next \tsub{max} & \sv{now}{6}{32.3} & \sv{now}{23}{34.1} & \sv{now}{8}{65.6} & \sv{now}{10}{55.0} & \sv{next}{9}{35.6} & \svlow{28.4} & \sv{next}{22}{66.5} & \sv{next}{26}{79.1} & \sv{sofar}{7}{59.4} & \sv{sofar}{6}{39.8} & \sv{sofar}{7}{51.2} & \sv{sofar}{16}{58.6} \\
    \quad Qwen3.6-35B-A3B & \svlow{7.5} & \svlow{0.9} & \svlow{59.5} & \sv{now}{10}{55.0} & \sv{next}{12}{39.0} & \svlow{38.2} & \sv{next}{17}{61.6} & \sv{next}{16}{67.3} & \svlow{39.0} & \svlow{29.6} & \svlow{32.1} & \svlow{45.0} \\
    \quad Qwen3-VL-235B-A22B & \svlow{13.0} & \svlow{1.5} & \svlow{61.3} & \sv{now}{8}{52.2} & \sv{next}{7}{33.7} & \svlow{40.0} & \sv{next}{11}{56.2} & \sv{next}{8}{57.7} & \svlow{29.9} & \svlow{28.6} & \svlow{39.5} & \svlow{45.6} \\
    \quad DeepSeek V4.1 Flash \tsub{max} & \sv{now}{9}{35.4} & \sv{now}{27}{39.9} & \sv{now}{14}{69.1} & \sv{now}{10}{54.4} & \sv{next}{18}{44.8} & \svlow{35.7} & \sv{next}{19}{63.8} & \sv{next}{21}{73.4} & \svlow{44.3} & \sv{sofar}{7}{41.3} & \svlow{45.7} & \svlow{48.3} \\
    \quad Nemotron 3.5 Super VL & \svlow{21.8} & \sv{now}{7}{7.1} & \svlow{57.6} & \sv{now}{7}{51.5} & \sv{next}{13}{40.2} & \svlow{34.1} & \sv{next}{14}{58.8} & \sv{next}{15}{66.6} & \svlow{38.4} & \svlow{25.0} & \svlow{27.1} & \svlow{31.5} \\
    \quad Cosmos3 Super \tsub{adaptive} & \svlow{9.7} & \svlow{1.2} & \svlow{60.5} & \svlow{50.0} & \svlow{28.7} & \svlow{37.3} & \svlow{48.2} & \svlow{54.5} & \svlow{29.5} & \svlow{17.2} & \svlow{33.5} & \svlow{29.2} \\
    \bottomrule
  \end{tabular}\par}
  \caption[Main results across all tasks on real footage (6,245 questions) and in simulation (4,158 questions).]{\textbf{Main results across all tasks on real footage (6,245 questions) and in simulation (4,158 questions).} Grey text after a name gives its reasoning effort (\texttt{adaptive}: dynamic thinking; no label: the provider's default, or no reasoning setting). Columns are shaded from the image-blind floor (\cref{sec:data-floors}) to the best score (\textbf{bold}); grey values fall at or below the blind floor. Per-source breakdowns and full variant results are in \cref{sec:suppl-detail}.}
  \label{tab:main}
  \floattrim{tab:main}
\end{table*}

\label{sec:data-keys}
\label{sec:data-questions}

From these scene representations, we construct the questions, ground-truth answer keys (\cref{fig:keys}), and the paired controls that guard against dataset shortcuts~\cite{geirhos2020shortcut} (\cref{sec:suppl-questions}).

\qpara{now}
The first three annotation stages define path legality for \emph{Draw a path} and \emph{Judge a path}: a path is legal for an embodiment if it connects start to goal, stays within the connected traversable mask (with occluded stretches matching the occluded-ground layer), and crosses no blocking boundary or obstacle footprint (tolerances in \cref{sec:suppl-eval}).
Because this check requires no reference trajectory, it accepts any legal path and supports arbitrary start-goal pairs without re-annotation.
To test causal sensitivity to the embodiment, \emph{Judge a path} asks about each candidate path for both embodiments, forming contrast pairs when the answer changes~\cite{gardner2020contrast} and invariance checks when it does not~\cite{ribeiro2020checklist}.

\qpara{next}
In \emph{Find the visual frontiers}, annotated frontiers are mixed with non-frontier stretches cut from the remaining border and matched in length distribution, so segment length alone is uninformative.
In \emph{Frontier to the goal}, candidates are true frontiers only, and the answer key is the frontier crossed first by the projected camera trajectory (or by the shortest navigation-mesh path in simulation).

\qpara{sofar}
In \emph{Which step}, turn intervals provide the step labels, and we exclude ambiguous moments near turn transitions.
In \emph{Left the plan?}, off-plan instances are created on real footage by perturbing one step of the plan (modifying, adding, or dropping a turn, or swapping a landmark; \cref{sec:suppl-questions}), and in simulation by switching onto another recorded route.
As a paired control, some of them are also asked with the unedited plan, on the same frames.

\subsection{Blind Floors}
\label{sec:data-floors}
\label{sec:data-sanitize}

Every task includes an image-blind baseline (\emph{blind floor}): the highest score achieved among a fixed set of simple strategies that answer from the question metadata without seeing the image (\cref{tab:main}).
The blind floor quantifies how much a model can score through dataset statistics alone.
For example, on \emph{Draw a path}, refusing every goal for the wheeled robot while drawing a straight line for the quadruped scores \nb{draw-floor} overall and \nb{draw-body-floor} on embodiment-sensitive questions (\cref{sec:suppl-detail-tables}), motivating our paired evaluation in \cref{sec:results-now}, where each path is judged for both robots.
On \emph{Frontier to the goal}, a strategy that always picks the longest candidate scores \nb{floorc-real-goal-g} on real footage.

\section{Results}
\label{sec:results}

\begin{figure*}[t]
  \centering
  \includegraphics[width=\textwidth]{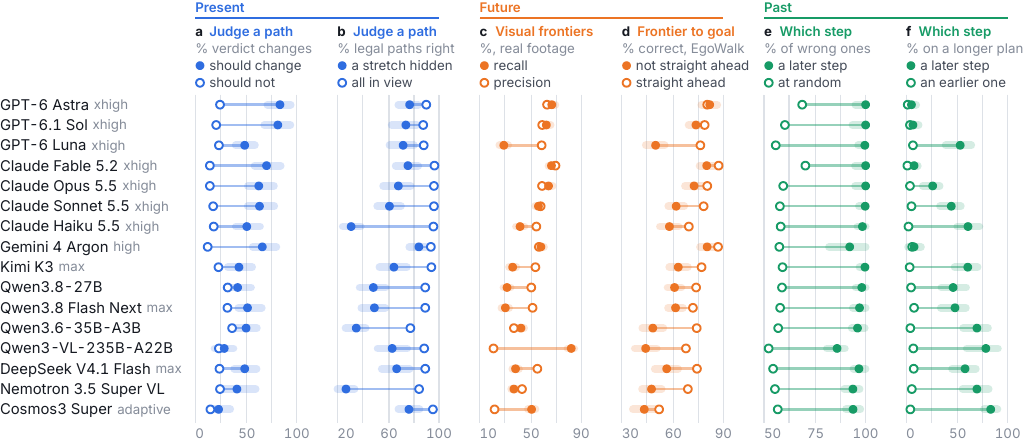}
  \caption{\textbf{Diagnostic breakdown across the three navigation questions.} Filled and hollow dots show the two measurements labelled in each panel, with shaded bars indicating \nb{ci-level} bootstrap confidence intervals over walks. In \textbf{c}, recall is the share of true frontiers a model marks, and precision the share of its marks that are frontiers.}
  \label{fig:findings}
\end{figure*}

\subsection{Setup and Overall Results}
\label{sec:results-setup}
\label{sec:results-overview}

We evaluate \nb{roster-ran-n} models (\nb{open-n} open-weight) across all \nb{tasks-n} tasks (\cref{tab:main}; all variants in \cref{sec:suppl-detail-tables}).
Each model receives the same prompt in its native coordinate convention and answers each question once at the listed reasoning effort (\cref{sec:suppl-eval,sec:suppl-prompts}).
We report F1 over the marked candidates, averaged over questions, on \emph{Find the visual frontiers} and accuracy on all other tasks; for \emph{Left the plan?}, on-plan accuracy and off-plan step-identification accuracy are weighted equally.
Unparseable responses count as wrong, and server failures are excluded (\cref{sec:suppl-eval}).
Failure cases for every task, with model replies, are in \cref{sec:suppl-cases}.

On real footage, only \nb{floors-clear-names} clear every task's blind floor (\cref{tab:main}).
The other \nb{floors-rest-n} all fall at or below the blind floor of \emph{Which step}, a simple rule that predicts the step solely from the number of input frames.
On each task, the best open-weight model trails the best proprietary model by \nb{open-model-gap-lo} to \nb{open-model-gap-hi} points (\cref{tab:main,sec:suppl-detail-tables}).
On a stratified subset of questions, human participants outperform the best model on every task, by \nb{human-gap-lo} to \nb{human-gap-hi} points, with the widest gap on \emph{Draw a path} (\cref{tab:human}).

\begin{table}
  \centering
  {\tabstyle
  \begin{tabular}{@{}lNNNN@{}}
    \toprule
    \thead{Task} & \thead{\textit{n}} & \thead{People} & \thead{Best model} & \thead{Floor} \\
    \midrule
    \qcol{now}{Draw a path} & \tsub{120} & 87.5 & 62.5 & \fl{23.3}{} \\
    \qcol{now}{Judge a path} & \tsub{90} & 96.7 & 85.6 & \fl{71.1}{} \\
    \qcol{next}{Visual frontiers} & \tsub{80} & 79.5 & 67.9 & \fl{28.7}{} \\
    \qcol{next}{Frontier to goal} & \tsub{80} & 94.6 & 90.0 & \fl{46.3}{} \\
    \qcol{sofar}{Which step} & \tsub{90} & 99.6 & 92.2 & \fl{70.0}{} \\
    \qcol{sofar}{Left the plan?} & \tsub{120} & 98.1 & 83.3 & \fl{50.0}{} \\
    \bottomrule
  \end{tabular}\par}
  \caption[Human and best model performance on the same real-footage questions.]{\textbf{Human and best model performance on the same real-footage questions.} Three people, the top-scoring VLM for each task, and the blind floor are evaluated on the exact same stratified subset of questions (\textit{n}); People is the mean of their scores.}
  \label{tab:human}
  \floattrim{tab:human}
\end{table}

\begin{figure*}[t]
  \centering
  \includegraphics[width=\textwidth,page=1]{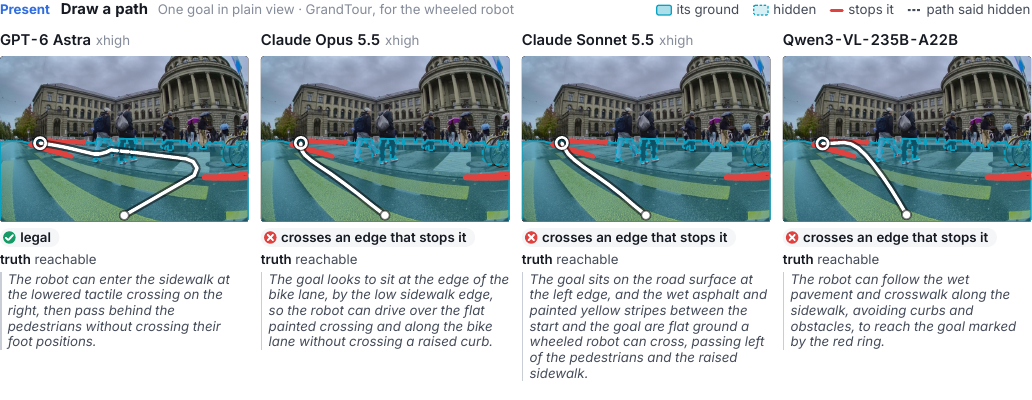}
  \caption{\textbf{Qualitative failure on Draw a path with an in-view goal.} On a GrandTour frame for the wheeled robot, three of four models draw paths directly across an impassable boundary; each panel shows the traversable mask, predicted path, and model rationale (\cref{sec:data-keys}).}
  \label{fig:case-now-inview}
  \floattrim{fig:case-now-inview}
\end{figure*}

\subsection{\qname{now}: Judging Paths}
\label{sec:results-now}

\finding[fd:now]{now}{Models respond to embodiment constraints, but often misread traversable ground and reject partially occluded paths.}{\cref{fig:findings}a--b}

On paired \emph{Judge a path} questions, all \nb{pairs-pos-n} models change their verdict more often when switching embodiments flips the ground-truth answer than when it does not (\cref{fig:findings}a).
However, when models wrongly accept an illegal path, \nb{now-accept-clear-lo} to \nb{now-accept-clear-hi} of their explanations claim that the way is clear, suggesting that these errors come from misreading the ground rather than from ignoring the embodiment.
Conversely, when part of a legal path is hidden, every model accepts it \nb{now-hidden-gap-lo} to \nb{now-hidden-gap-hi} points less often than one in full view (\cref{fig:findings}b).

\subsection{\qname{next}: Frontiers and the Goal}
\label{sec:results-next}

\finding[fd:next]{next}{Models miss many visual frontiers, and most lose accuracy when the goal lies to the side.}{\cref{fig:findings}c--d}

On \emph{Find the visual frontiers}, even the model with the best F1, \nb{next-recall-best-name}, marks only \nb{next-recall-best} of the true frontiers, and only \nb{next-precision-best} of the edges it marks are frontiers (\cref{fig:findings}c).
On \emph{Frontier to the goal}, \nb{next-frame-n} models score \nb{next-frame-ahead-lo} to \nb{next-frame-ahead-hi} points lower when the correct frontier is to the side than when it is straight ahead (\cref{fig:findings}d), and when \nb{central-sure-n} models answer wrongly, they pick the straight-ahead one \nb{central-sure-lo} to \nb{central-sure-hi} points more often than a random wrong pick would (\cref{sec:suppl-detail-next}).

\subsection{\qname{sofar}: Keeping to the Plan}
\label{sec:results-sofar}

\finding[fd:sofar]{sofar}{Models systematically overestimate route progress and miss deviations; only a few leading models reliably detect off-plan walks.}{\cref{fig:findings}e--f}

On \emph{Which step}, \nb{step-later-lo} to \nb{step-later-hi} of each model's wrong answers predict a later step than the ground truth, well above the \nb{step-later-chance-lo} to \nb{step-later-chance-hi} expected by chance (\cref{fig:findings}e).
Every model is also most accurate just after a turn, and \nb{chk-step-turn-gap-lo} to \nb{chk-step-turn-gap-hi} points less accurate just before the next one (\cref{sec:suppl-detail-sofar}).
When \nb{sofar-longer-added-lo} to \nb{sofar-longer-added-hi} steps the walk has not yet taken are appended to the plan, with the same frames, \nb{sofar-longer-rest-n} models move their answer to a later step at \nb{sofar-longer-rest-lo} to \nb{sofar-longer-rest-hi} of moments, against \nb{sofar-longer-low-lo} to \nb{sofar-longer-low-hi} for \nb{sofar-longer-low-names} (\cref{fig:findings}f).
On paired \emph{Left the plan?} questions with identical frames, \nb{left-strong-names} flag a departure \nb{plan-gap-strong-lo} to \nb{plan-gap-strong-hi} points more often on the edited plan than on the unedited control (\nb{model-second}: \nb{plan-gap-second} points; the rest at most \nb{plan-gap-rest-max}).
For the same \nb{left-ba-n} edited plans asked before and after the walk reaches the edit, these models flag a departure on \nb{left-ba-strong-before-lo} to \nb{left-ba-strong-before-hi} before and \nb{left-ba-strong-after-lo} to \nb{left-ba-strong-after-hi} after (\cref{sec:suppl-detail-sofar}).

\subsection{Real vs.\ Simulated Evaluation}
\label{sec:results-sim}

Across the \nb{tau-roster-n} evaluated models, Kendall's $\tau_b$ between simulated and real scores is \nb{tau-roster-lo} to \nb{tau-roster-hi} on every task except \emph{Find the visual frontiers} (\nb{tau-roster-open-gt} on GrandTour and \nb{tau-roster-open-ew} on EgoWalk; \cref{sec:suppl-detail-sim}), showing that simulation broadly preserves model rankings.
However, on \emph{Draw a path} questions for the wheeled robot whose goal is in view and that a straight line does not solve, the \nb{inview-drawn-n} models that draw a legal path on at least a quarter of them in simulation drop \nb{inview-drop-lo} to \nb{inview-drop-hi} points from simulation to real footage (on the \nb{human-inview-n-twin} simulated and \nb{human-inview-n-real} real ones that the human participants also answered, \nb{model-reference} drops by \nb{human-inview-ref-drop} points and the participants by \nb{human-inview-drop}; \cref{sec:suppl-detail-sim}).
\Cref{tab:main} hides this drop because it pools both embodiments and all question classes, which the two settings mix differently.
Of the models' failed real-world paths, \nb{inview-fail-off} stray off the robot's traversable ground and \nb{inview-fail-boundary} cross a blocking boundary (\cref{fig:case-now-inview}).

\subsection{Inference Time and Cost}
\label{sec:results-cost}

\begin{table}
  \centering
  {\tabstyle\setlength{\tabcolsep}{1.25pt}
  \begin{tabular}{@{}l N@{\hspace{2pt}}>{\tabnum}l N@{\hspace{2pt}}>{\tabnum}l NN@{}}
    \toprule
    & & & \multicolumn{3}{c}{\thead{seconds per answer}} & \\ \cmidrule(lr){4-6}
    \thead{Model} & \thead{score} & & \thead{median} & & \thead{max} & \thead{cents} \\
    \midrule
    \multicolumn{7}{@{}l}{\textit{At four reasoning efforts}} \\
    GPT-6 Astra \tsub{xhigh} & 79.6 &  & 28.4 &  & 103.7 & 18.6 \\
    GPT-6 Astra \tsub{high} & 78.0 & \textcolor{tk-bad}{\scriptsize \textendash1.6} & 13.8 & \textcolor{tk-good}{\scriptsize \textendash52\%} & 54.5 & 11.6 \\
    GPT-6 Astra \tsub{medium} & 74.3 & \textcolor{tk-bad}{\scriptsize \textendash5.3} & 3.8 & \textcolor{tk-good}{\scriptsize \textendash87\%} & 21.8 & 7.1 \\
    GPT-6 Astra \tsub{low} & 70.4 & \textcolor{tk-bad}{\scriptsize \textendash9.2} & 2.1 & \textcolor{tk-good}{\scriptsize \textendash93\%} & 8.2 & 5.8 \\
    \addlinespace[2pt]
    GPT-6.1 Sol \tsub{xhigh} & 76.7 &  & 32.7 &  & 110.4 & 3.6 \\
    GPT-6.1 Sol \tsub{high} & 74.1 & \textcolor{tk-bad}{\scriptsize \textendash2.6} & 15.7 & \textcolor{tk-good}{\scriptsize \textendash52\%} & 57.0 & 2.2 \\
    GPT-6.1 Sol \tsub{medium} & 70.4 & \textcolor{tk-bad}{\scriptsize \textendash6.3} & 5.2 & \textcolor{tk-good}{\scriptsize \textendash84\%} & 21.4 & 1.4 \\
    GPT-6.1 Sol \tsub{low} & 67.5 & \textcolor{tk-bad}{\scriptsize \textendash9.2} & 2.9 & \textcolor{tk-good}{\scriptsize \textendash91\%} & 10.0 & 1.2 \\
    \addlinespace[2pt]
    Claude Opus 5.5 \tsub{xhigh} & 70.0 &  & 10.8 &  & 25.8 & 5.8 \\
    Claude Opus 5.5 \tsub{high} & 65.1 & \textcolor{tk-bad}{\scriptsize \textendash4.9} & 6.1 & \textcolor{tk-good}{\scriptsize \textendash43\%} & 10.9 & 3.7 \\
    Claude Opus 5.5 \tsub{medium} & 63.7 & \textcolor{tk-bad}{\scriptsize \textendash6.3} & 5.3 & \textcolor{tk-good}{\scriptsize \textendash51\%} & 8.8 & 3.5 \\
    Claude Opus 5.5 \tsub{low} & 58.6 & \textcolor{tk-bad}{\scriptsize \textendash11.4} & 3.3 & \textcolor{tk-good}{\scriptsize \textendash70\%} & 5.4 & 3.0 \\
    \midrule
    \multicolumn{7}{@{}l}{\textit{At one effort}} \\
    Claude Fable 5.2 \tsub{xhigh} & 80.2 &  & 11.7 &  & 21.8 & 16.9 \\
    Gemini 4 Argon \tsub{high} & 78.3 &  & 11.3 &  & 25.0 & 4.9 \\
    \midrule
    \multicolumn{7}{@{}l}{\textit{Open weights}} \\
    Qwen3.8 Flash Next \tsub{max} & 51.8 &  & 120.1 &  & 208.5 & 0.4 \\
    Qwen3-VL-235B-A22B & 38.9 &  & 3.1 &  & 6.5 & 0.1 \\
    \bottomrule
  \end{tabular}\par}
  \caption[Accuracy, latency, and cost across reasoning efforts.]{\textbf{Accuracy, latency, and cost across reasoning efforts.} Score averages across the six real-world tasks; latency (task median and slowest-task maximum) is estimated from output tokens at the model's typical speed, and cost per answer (cents) from list prices (\cref{sec:suppl-cost}).}
  \label{tab:effort}
  \floattrim{tab:effort}
\end{table}

Depending on the task, the \nb{cost-leading-n} leading models need an estimated median of \nb{cost-leading-s-lo} to \nb{cost-leading-s-hi} seconds and \nb{cost-leading-usd-lo} to \nb{cost-leading-usd-hi} per answer, while \nb{cost-open-clear-name} costs under a cent but takes \nb{cost-open-clear-s-lo} to \nb{cost-open-clear-s-hi} seconds (\cref{sec:suppl-cost}; \cref{tab:effort} gives each model's median over the tasks).
On each task, even the fastest variant within \nb{pareto-near-pts} points of the top score requires \nb{pareto-fast-s-lo} to \nb{pareto-fast-s-hi} seconds (\cref{sec:suppl-cost}).
Across the \nb{effort-ladder-n} models above every blind floor that we ran at four efforts, stepping down from \texttt{xhigh} to \texttt{low} cuts generation time by \nb{effort-low-less-lo} to \nb{effort-low-less-hi} but drops mean accuracy by \nb{effort-low-gap-lo} to \nb{effort-low-gap-hi} points (\cref{tab:effort}).

\section{Discussion and Conclusions}
\label{sec:discussion}
\label{sec:conclusion}

We introduced \benchname to evaluate open-world navigation reasoning in VLMs across local traversability, frontier selection, and route tracking on both real recordings and indoor simulations.
Our evaluation shows that while leading proprietary VLMs have begun to adapt to embodiment constraints, recognize visual frontiers beyond simple geometric cues, and detect route deviations, most tested models still fail to clear every task's image-blind baseline.
Even the strongest models frequently misjudge partially occluded paths, overestimate route progress, and need an estimated \nb{cost-leading-s-lo} to \nb{cost-leading-s-hi} seconds per answer.
While indoor simulation broadly preserves model rankings, it masks fine-grained terrain and boundary failures that appear in real-world scenes.

\paragraph{Release.}
We will release the questions, answer keys, annotations, and evaluation code.
The source data keep their licences: EgoWalk (MIT) and Wanderland (Apache-2.0) allow redistribution, GrandTour allows non-commercial use, and HM3D and Matterport3D are for academic use only.

\paragraph{Limitations.}
\benchname evaluates offline, open-loop decisions so that models can be compared on identical visual inputs, embodiment pairs, and plan edits.
While this setup isolates step-level reasoning errors, it does not measure how errors compound or how an agent recovers in closed-loop execution.
Our keys treat people and vehicles as obstacles only where they stand and check a path's centre line without the robot's width; moving crowds, metric footprints, and other robot types remain future work.
\FloatBarrier
\ifdefined\preprint\section*{Acknowledgements}

Chen Feng was partially supported by NSF grant \#2238968.
This work was also supported by Vinnova (Sweden's Innovation Agency) under grant number 2026-01563.
\fi
\section*{LLM Usage Statement}

We built the benchmark with agentic coding tools (OpenCode with Claude and GPT models).
The same tools aggregated the results and drew the tables and figures.
Part of the annotation was VLM-assisted (Qwen3-VL, GPT, and Claude models).
For the writing, we used the same tools to check and correct grammar and wording.
The authors checked all of this work and take full responsibility for the paper.

{
    \small
    \bibliographystyle{ieeenat_fullname}
    \bibliography{main}
}
\fi

\ifdefined\mainonly\else
\clearpage
\ifdefined\preprint\else\setcounter{page}{1}\fi  %
\raggedbottom
\setcounter{section}{0}\renewcommand{\thesection}{S\arabic{section}}
\setcounter{table}{0}\renewcommand{\thetable}{S\arabic{table}}
\setcounter{figure}{0}\renewcommand{\thefigure}{S\arabic{figure}}
\supplementlayout
\twocolumn[{\supplementtitle
  \begin{table*}[t]
  \centering
  {\tabstyle
  \begin{tabular}{@{}llNNNNNNN@{}}
    \toprule
     & & & \multicolumn{3}{c}{\thead{Annotated frames}} & \multicolumn{3}{c}{\thead{Questions}} \\[-2pt]
    \cmidrule(lr){4-6}\cmidrule(l){7-9}
    \thead{Source} & \thead{Walked by} & \thead{Walks} & \thead{masks} & \thead{frontiers} & \thead{indoor} & \qlabel{now}{Present} & \qlabel{next}{Future} & \qlabel{sofar}{Past} \\
    \midrule
    \multicolumn{9}{@{}l}{\blocklabel{Real footage}} \\
    \quad GrandTour~\cite{tuna2026grandtour} & \tsub{the ANYmal quadruped} & 41 & 3,335 & 3,335 & 24\% & 1,221 & 293 & \nr \\
    \quad EgoWalk~\cite{akhtyamov2025egowalk} & \tsub{people walking} & 109 & 10,589 & 9,818 & 49\% & 352 & 2,130 & 1,985 \\
    \quad Wanderland~\cite{liu2025wanderland} & \tsub{a person carrying a capture rig} & 41 & 5,541 & \nr & 34\% & 264 & \nr & \nr \\
    \addlinespace[3pt]
    \multicolumn{9}{@{}l}{\blocklabel{Simulated set}} \\
    \quad HM3D-OVON~\cite{yokoyama2024hm3dovon} & \tsub{scanned homes, rendered} & 1,839 & 4,256 & \tsub{sim} & \tsub{all} & 1,388 & 1,390 & \nr \\
    \quad MP3D-RxR~\cite{ku2020rxr} & \tsub{scanned buildings, RxR walks replayed} & 446 & 2,267 & \tsub{sim} & \tsub{all} & \nr & \nr & 1,380 \\
    \bottomrule
  \end{tabular}\par}
  \caption[Where the questions come from.]{\textbf{Where the questions come from.} Annotated frames: frames of the reviewed walks, with ground masks for both robots; frontiers: those with frontiers annotated or marked as none; indoor: the share a vision model labels indoor (\nb{scene-labeler} over \nb{scene-frames} frames). The questions about the walk so far need only the recorded walk, so they also use EgoWalk walks without masks. In the simulated set, walks and frames are the episodes and frames rendered for the questions. On real footage, Draw a path and Judge a path count the human-authored questions.}
  \label{tab:data}
  \floattrim{tab:data}
\end{table*}

}]
\suppressfloats[t]

\section{Data Details}
\label{sec:suppl-data}

\begin{figure}[t]
  \centering
  \includegraphics[width=\columnwidth]{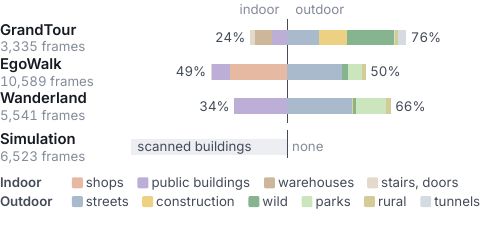}
  \caption{\textbf{Each real source mixes indoor and outdoor scenes.} The frames of \cref{fig:scenes}, one row per source.}
  \label{fig:scenes-sources}
\end{figure}

\begin{figure*}[t]
  \centering
  \includegraphics[width=\textwidth]{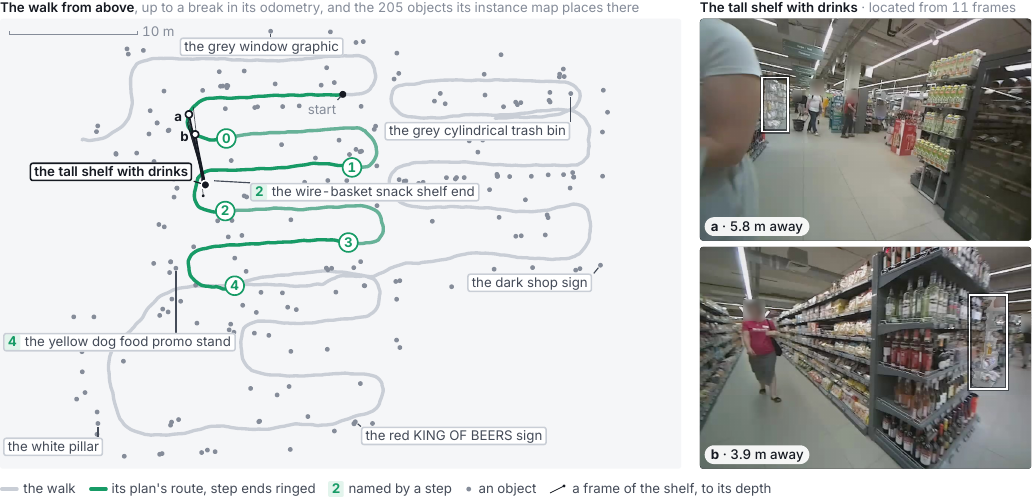}
  \caption{\textbf{A walk's instance map places each object at the depth inside its masks.} The supermarket walk of \cref{fig:tasks} from above, its plan's route in green; each object of the map is a dot. Each fine line runs from the camera in one frame of the tall shelf with drinks to the shelf's depth in that frame. The shelf sits at the median of these points; frames a and b show the detector's mask and box.}
  \label{fig:instance-map}
\end{figure*}

\paragraph{Sampling.}
A real walk is used once its annotation has been reviewed (\cref{sec:suppl-protocol}), and a frame once its ground masks are complete and consistent (\cref{tab:data}).
The frames for annotation are taken at a fixed interval along each walk, from GrandTour's front fisheye camera, EgoWalk's rectified chest camera, and a level forward view reprojected from Wanderland's fisheye camera; EgoWalk and Wanderland then drop near-duplicates, and Wanderland the frames without a route to walk.

On EgoWalk and Wanderland, people write the human-authored questions on annotated frames they pick, skipping near-duplicates of the last frame kept.
On real footage, we keep every human-authored question of \emph{Draw a path} and \emph{Judge a path}.
\emph{Find the visual frontiers} leaves out frames without a frontier and near-duplicates.
We also keep every \emph{Which step} question, and for \emph{Left the plan?} every edited plan and a sample of the unedited (kept) plans; its balanced accuracy weighs the plans the walk still follows and the plans it has left equally, however many of each a set holds.
Simulated questions are sampled by a quota for each class, taking scenes in turn.

\section{Annotation Details}
\label{sec:suppl-protocol}

Of the five annotation stages of \cref{sec:data-annotation}, annotators draw the first three together in CVAT, starting from the pre-annotation, and the frontiers in Labelbox; the fifth comes from each walk's odometry and its instance map.

\paragraph{Pre-annotation.}
MoGe-2~\cite{wang2025moge2} gives each frame metric 3D points and a ground plane, and SAM~3~\cite{carion2025sam3} segments the ground of both robots, the soft ground and stairs only the quadruped uses, and vegetation, vehicles, and people from text prompts.
Ground proposals that are too steep or too far from the plane are dropped, and vehicles and people are cut out of every embodiment's ground.
The polygons that result seed each frame of the walk's annotation.

\paragraph{Ground, occlusions, and boundaries.}
Annotators correct these polygons in CVAT.
They draw the traversable ground of both robots, the further ground only the quadruped can traverse, and kerbs, which the quadruped steps onto and the wheeled robot cannot.
Where an object hides the ground, they draw its outline, as static or moving, and the ground behind it for each robot.
Lines mark the edges that stop an embodiment: stairs, steep slopes, and escalators stop the wheeled robot, and a blocked boundary stops both.
Glass and fences are outlined as barriers that the eye sees through and neither robot crosses.
A frame with no ground to judge is marked as such, for poor visibility or for no visible path.
In all, \nb{cvat-annotators} annotators drew the walks and cross-checked each other's work.
The checker of \cref{sec:data-keys} turns these drawings into the ground each robot can reach from its start, so a judged path can be one no annotator drew.

\paragraph{Visual frontiers.}
On GrandTour and EgoWalk, \nb{lb-annotators} annotators draw the frontiers in Labelbox.
Each frontier is an open polyline whose vertices lie on the edge of the annotated ground; one that runs along the frame's own edge is marked as such, and a frame without any is declared to have none.
The annotators cross-check each other's frontiers.

\paragraph{Trajectory and route plan.}
We project the recorded camera path into each frame from the walk's own odometry and the camera's calibration, smoothed and lowered to the ground.
The key of \emph{Frontier to the goal} is the first frontier this path crosses soon after the frame, leaving the visible ground there; a shallow crossing or one near the frame's border does not count, and a frame with no such crossing asks no question.
On EgoWalk, we find the walk's turns from its odometry, and a turn is complete once the chest camera has settled on the new heading; the frames around that moment give the interval in which it completes.

\paragraph{The instance map.}
On the EgoWalk walks, the masks that detectors and a video tracker find in each frame are lifted by the frame's measured depth and pose (\cref{fig:instance-map}).
Frames with too little depth inside a mask or with an unreliable pose give no position, and positions are compared only along stretches of the walk with a continuous pose.
An object's position is the median of its positions in the frames that see it.
Checks across views and targeted human review merge the records of one object and hold back those that mix two objects or conflict.

\FloatBarrier
\section{Question Construction Details}
\label{sec:suppl-questions}

\paragraph{The gold set.}
To test the generator of path questions (\cref{sec:data-questions}), we wrote a gold set by hand: \nb{gold-questions} path questions on GrandTour frames, each answer confirmed against the geometry.
On the gold set's frames, generated questions rank the \nb{gencheck-n} variants that answered both almost the same way (Spearman's $\rho$ of \nb{gencheck-draw-rho} for drawing and \nb{gencheck-judge-rho} for judging), and their difficulty differs from that of the hand-written questions by at most \nb{gencheck-diff} points.

\paragraph{Questions a straight line solves.}
The human-authored questions include those a straight line solves, and we report \emph{Draw a path} both on all \nb{draw-n} of its questions and on the \nb{draw-hard-n} that a straight line does not solve (\cref{tab:detail}).

\paragraph{Human-authored questions.}
With semi-automatic questions, in which the generator proposes the goal and a correct route and people draw the wrong paths, the gold set grows to \nb{human-gt} human-authored questions on GrandTour, and the same people wrote \nb{human-ew} on EgoWalk and \nb{human-wl} on Wanderland in the same tool.
\emph{Draw a path} and \emph{Judge a path} pool these \nb{human-all} questions (each source in \cref{tab:detail}).

\paragraph{The shape of the candidate lines.}
On real footage, the edges that are not frontiers are cut from the rest of the ground's border to match the frontiers in length, so length alone does not tell them apart.
Where a line lies in the frame and how much it bends still carry information, so we fit a logistic rule on these features of the drawing alone, on other walks, and compare each model's picks among candidates that the rule scores alike.
Among candidates in the same tenth of the rule's scores, every model still picks a larger share of the true frontiers than of the other edges on real footage, \nb{strong-names} by \nb{next-beyond-strong-lo} to \nb{next-beyond-strong-hi} points.
In the simulated set the difference for these \nb{strong-n} is \nb{next-beyond-strong-sim-lo} to \nb{next-beyond-strong-sim-hi} points, and for \nb{next-beyond-sim-zero-n} of the \nb{roster-ran-n} models its \nb{ci-level} interval reaches zero.

\paragraph{Frontier to the goal.}
On real footage, the candidates are the frame's annotated frontiers, at least \nb{goal-min-cand}, with no segments cut from the rest of the edge.
They are numbered in an order shuffled for each frame.
The goal photo is the frame recorded as the walk crosses the answer.
Because the projected path can blur where it crosses the edge, \nb{goal-audit-nmodels} VLMs check each key on the frame with the walk drawn on it and without the goal photo; a question is kept only if at least two of them see the path cross the keyed frontier, which removes \nb{goal-audit-removed} of the questions.

\paragraph{Which step and Left the plan?}
On EgoWalk, each plan follows the walk's measured turns (\cref{sec:suppl-protocol}) in \nb{sofar-steps-lo} to \nb{sofar-steps-hi} steps, written from fixed templates and naming at least one landmark of the instance map.
The frames shown are the start, the current view, the start and end of each turn with enough frames inside it to follow the turn, and frames between turns at a regular interval, thinned evenly when there are too many.
The frame in which each landmark of the walk's own plan is seen before the moment asked is then added, so a question shows \nb{sofar-frames-lo} to \nb{sofar-frames-hi} frames (median \nb{sofar-frames-med}).
We ask only at moments at least \nb{sofar-clear}~s from the interval in which any turn completes and at least \nb{sofar-start}~s into the frames shown.
\emph{Which step} asks just before a turn, just after one, or midway between two.
Its question classes are the thirds of the route.

\begin{table}
  \centering
  {\tabstyle
  \begin{tabular}{@{}lNNN@{}}
    \toprule
    \thead{Edit} & \thead{Soon} & \thead{Later} & \thead{Before} \\
    \midrule
    A turn's side flipped & 147 & 45 & 32 \\
    A turn made a turnaround & 123 & 37 & 32 \\
    A turn added that the walk does not make & 149 & 62 & 36 \\
    A turn the walk makes dropped & 27 & 16 & 5 \\
    A landmark swapped for another & 106 & 37 & 27 \\
    \tsub{None (the plan as written)} & 92 & 26 & \nr \\
    \midrule
    All & 644 & 223 & 132 \\
    \bottomrule
  \end{tabular}\par}
  \caption[Left the plan? on EgoWalk, by edit and moment.]{\textbf{Left the plan? on EgoWalk, by edit and moment.} Soon, later: after the walk completes its first turn at or after the edit, or the next one; None: the plan as written, asked at the same moments. Before: the edited plan, before the walk reaches the edit. In 134 of the 143 swaps asked after the edit, the landmark is from another walk.}
  \label{tab:edits}
  \floattrim{tab:edits}
\end{table}

\emph{Left the plan?} edits one step of the plan and keeps the walk, in the five ways of \cref{tab:edits}.
An edited plan is asked \nb{left-after-lo} to \nb{left-after-hi}~s after the walk completes its first turn at or after the edit (Soon in \cref{tab:edits}), or as long after the next turn (Later); the kept plan is asked at the same moments, on the same frames, as a control.
A second kind of control asks the edited plan while the walk is still on the step before the edit, in the last \nb{left-future-s}~s before that step's turn, where nothing walked so far contradicts the plan.
The simulated set's departures and controls are described in \cref{sec:suppl-sim}.

\FloatBarrier
\section{Simulated Set Details}
\label{sec:suppl-sim}

The simulated set's questions asked on a single frame are rendered in Habitat~\cite{savva2019habitat} at points of HM3D-OVON episodes~\cite{yokoyama2024hm3dovon}, in \nb{sim-hm3d-scenes} scenes.
The questions about the walk so far replay RxR routes~\cite{ku2020rxr} in \nb{sim-mp3d-scenes} Matterport3D scenes~\cite{chang2017matterport3d}.
The simulator gives every key, so no question in the simulated set needs an annotator.

\qpara{now}
The embodiment is the wheeled robot of the navigation mesh, \nb{sim-radius}~m in radius and \nb{sim-height}~m tall.
Its mesh, projected into the frame and checked against the rendered depth, gives the robot's traversable ground, both in view and hidden, so the simulated set's masks have the layers of the annotators' (\cref{sec:data-annotation}) for this one embodiment.

\emph{Draw a path} puts the start at the bottom centre of the frame and the goal \nb{sim-draw-goal-min} to \nb{sim-draw-goal-max}~m away on the mesh.
Its questions are drawn by quota from four classes: the goal in view, the goal behind an occluder, a route that a straight line cannot take because it turns, and a route through a narrow passage.
\emph{Judge a path} pairs on each frame the shortest path to a goal with a copy with one waypoint pushed off the usable ground, and the checker of \cref{sec:data-keys} gives both keys.

\qpara{next}
For the visual frontiers, the candidates are stretches of the edge of the floor in view, numbered from left to right.
A stretch is a frontier if the mesh, checked against the depth, finds floor beyond it that the camera does not see and the robot can reach and stand on.
The simulated set's frontiers are therefore made by the generator, where those on real footage are drawn by people.

For the frontier to the goal, the candidates are frontiers only, at least \nb{sim-goal-cand-min}, in shuffled order.
The goal photo is rendered \nb{sim-photo-advance}~m past the point where the mesh's path from the camera crosses the answer's frontier, facing the way the path goes, in space the current view does not show, \nb{sim-goal-min} to \nb{sim-goal-max}~m away.
A question is kept only if the path through its answer to the photo's spot is shorter than the path through any other candidate by at least \nb{sim-goal-margin}~m.
The margin must also hold on a mesh of zero radius, so the key does not turn on a gap the robot cannot pass but the picture shows open.

\qpara{sofar}
The plan is the RxR guide's narration, in numbered steps, each placed on the walk by the timestamps of its words against the recorded poses.
The frames shown are the start, one every \nb{sim-frame-spacing}~m walked, the end of every turn of at least \nb{sim-turn-frame}$^\circ$, and the current view, at most \nb{sim-max-frames}.

\emph{Which step} uses routes of at least \nb{sim-route-min}~m and \nb{sim-steps-min} steps.
It asks between \nb{sim-anchor-lo} and \nb{sim-anchor-hi} of the way through a step and at least \nb{sim-anchor-margin}~m from either end of it, as often early on the route as midway and late.

\emph{Left the plan?} keeps the plan and changes the walk: from a point on the route, the walk follows another recorded route out of the same place.
We ask \nb{sim-probe-near}~m and \nb{sim-probe-far}~m after the walk turns off, and the way it departs sets the class: it turns to the wrong side, adds a turn, misses one, or takes another branch.
Controls are asked at the same distances on walks that keep to their plan.

\FloatBarrier
\section{Evaluation Details}
\label{sec:suppl-eval}

\begin{table*}[t]
  \centering
  {\tabstyle\setlength{\tabcolsep}{6pt}
  \begin{tabular}{@{}llllNN@{}}
    \toprule
    \thead{Model} & \thead{Temp.} & \thead{Output cap} & \thead{Coordinates} & \thead{Unparseable} & \thead{Failed} \\
    \midrule
    GPT-6 Astra \tsub{xhigh} & default & none & pixels & 1 & 0 \\
    GPT-6.1 Sol \tsub{xhigh} & default & none & pixels & 0 & 0 \\
    GPT-6 Luna \tsub{xhigh} & default & none & pixels & 0 & 0 \\
    Claude Fable 5.2 \tsub{xhigh} & default & none & pixels & 0 & 1 \\
    Claude Opus 5.5 \tsub{xhigh} & default & none & pixels & 0 & 0 \\
    Claude Sonnet 5.5 \tsub{xhigh} & default & none & pixels & 1 & 0 \\
    Claude Haiku 5.5 \tsub{xhigh} & default & none & pixels & 0 & 0 \\
    Gemini 4 Argon \tsub{high} & default & none & 0--1000 & 0 & 0 \\
    Kimi K3 \tsub{max} & default & none & pixels & 38 & 0 \\
    Qwen3.8-27B & 1 & none & pixels & 2 & 0 \\
    Qwen3.8 Flash Next \tsub{max} & 1 & none & pixels & 0 & 0 \\
    Qwen3.6-35B-A3B & 1 & 81,920 & pixels & 5 & 0 \\
    Qwen3-VL-235B-A22B & default & none & 0--1000 & 1 & 0 \\
    DeepSeek V4.1 Flash \tsub{max} & 1 & 81,920 & pixels & 0 & 0 \\
    Nemotron 3.5 Super VL & 1 & 81,920 & 0--1000 & 13 & 8 \\
    Cosmos3 Super \tsub{adaptive} & 0.7 & none & 0--1000 & 11 & 2 \\
    \bottomrule
  \end{tabular}\par}
  \caption[How each model runs.]{\textbf{How each model runs.} Temp.: default keeps the provider's. Output cap: the limit we set on output tokens; none leaves the model's own. Coordinates: as the prompt asks for them, in pixels of the image as sent or on a 0--1000 grid. Unparseable and Failed are counts over all the questions of both settings: unparseable replies count as wrong, and requests that ended without an answer are left out of a cell's mean.}
  \label{tab:serving}
  \floattrim{tab:serving}
\end{table*}

\paragraph{Serving.}
Most models run on Amazon Bedrock, \nb{served-studio-names} on Google AI Studio, and the \nb{served-local-n} open-weight models that neither serves (\nb{served-local-names}) on our own vLLM servers.
\Cref{tab:serving} gives each model's temperature and output cap.

\paragraph{Prompts.}
A model gets each question as one message, its images and then its prompt, with no system prompt.
The prompt is the task's template with the question's fields filled in, and \cref{sec:suppl-prompts} prints every one.
All models get the same text, except on \emph{Draw a path} and \emph{Judge a path}, where one field states the coordinate convention.
It asks most models for pixels of the image as sent, and \nb{prompt-grid-names} for coordinates on a grid from $0$ to $1000$ (\cref{tab:serving}).
We scale a frame down to the largest size we send a model and map a reply's coordinates back onto the frame.

\paragraph{Replies.}
Each question is asked once.
A request that ends without an answer is left out of the cell's mean (Failed in \cref{tab:serving}).
A reply we cannot parse counts as wrong.
Such replies are at most \nb{unparsed-rest-max} of a model's replies on any task and source, except \nb{unparsed-worst-share} for \nb{unparsed-worst-model} on \nb{unparsed-worst-cell}, which lowers that cell by \nb{unparsed-worst-points} points; no other cell moves by more than \nb{unparsed-rest-points}.

\paragraph{Reading the explanations.}
A few results count what the models' explanations say: that the way is clear, where a kerb lies, and which way a turn went.
Fixed rules of keywords and negations read them, and no model is called.
We checked each rule by hand on explanations drawn at random within each of its outputs: the rule for a clear way was right on \nb{tr-clear-ok} of \nb{tr-clear-n}, the kerb's place on \nb{tr-kerb-ok} of \nb{tr-kerb-n}, and the turn named on \nb{tr-turn-walk-ok} of \nb{tr-turn-walk-n} for the walk's turn and \nb{tr-turn-plan-ok} of \nb{tr-turn-plan-n} for the plan's.
Explanations that a rule cannot place are not counted.

\paragraph{The path check.}
A path is legal for an embodiment if it starts and ends within \nb{endpoint-frac} of the image's diagonal from the two markers and keeps at least \nb{min-in-mask} of its centre line on that embodiment's traversable ground.
It must also cross no edge that stops that embodiment, run no more than \nb{footprint-px} pixels of its line through ground that an object stands on, and stray no more than \nb{connected-px} pixels onto ground not connected to the start.
On \emph{Draw a path}, a path is legal and marked if it also labels its hidden stretches and the labels match the hidden ground on at least \nb{min-in-mask} of the line; only such a path counts as right.

\paragraph{The blind floors.}
Each task's floor is the best of a few strategies that never see an image (\cref{sec:data-floors}); \cref{tab:detail} gives the floor of each source.
Which of them is best, the majority verdict, and the better choice for each embodiment are read off the questions scored; only the frame-count rule is fitted, and on other walks.

\paragraph{\qname{now}.}
On \emph{Draw a path}, a straight line from the start to the goal with no stretch marked hidden scores \nb{floorc-real-draw-s} on real footage, and the answer that the goal is out of reach scores \nb{floorc-real-draw-u}.
The better of the two for each embodiment, a straight line for the quadruped and out of reach for the wheeled robot, scores \nb{floorc-real-draw-b}.
In the simulated set every goal can be reached, and the straight line scores \nb{floorc-sim-draw-s}; on \emph{Judge a path} there, the most common verdict scores \nb{floorc-sim-judge-m}.
On \emph{Judge a path} on real footage, the most common verdict scores \nb{floorc-real-judge-m}, and each embodiment's own most common verdict \nb{floorc-real-judge-mb}.

\paragraph{\qname{next}.}
On \emph{Find the visual frontiers}, selecting every candidate scores \nb{floorc-real-openings-a} on real footage and \nb{floorc-sim-openings-a} in the simulated set.
On \emph{Frontier to the goal}, the strategies pick the longest, the lowest, or the most central candidate, or always the same number, and the best of them scores \nb{floorc-real-goal-g} on real footage and \nb{floorc-sim-goal-g} in the simulated set.

\paragraph{\qname{sofar}.}
On \emph{Which step}, the best fixed step scores \nb{floorc-real-step-f}.
A step read from the number of frames shown scores \nb{floorc-real-step-c} with a step that grows linearly with the frames shown, fitted on four fifths of the walks and scored on the rest, in five folds by walk.
In the simulated set, the frames shown are spaced by distance walked, so their number grows with the step (Spearman's $\rho = \nb{frame-leak-rho}$), and this rule reaches \nb{step-floor-sim}.
On \emph{Left the plan?}, always answering that the walk is on its plan scores \nb{floorc-real-left-f} under balanced accuracy in both settings, and no fixed step does better.

\paragraph{The human reference.}
\Cref{tab:human} compares the models with \nb{human-people-n} people, who answered a sample of each task's real questions, stratified by question class and source, with the \nb{human-inview-n-real} real \emph{Draw a path} questions of \cref{sec:results-sim} among them, and the \nb{human-inview-n-twin} simulated questions of the same kind; none of them had annotated any of the benchmark's frames.
A web tool showed them each question's frames at most \nb{human-image-edge} pixels on the long side, as \nb{human-spec-name} gets them, and the task's instructions.
Each task starts with \nb{human-practice-n} practice questions that show the right answer; after them there is no feedback, and every question must be answered.
Each task's checker scores their answers as it scores the models' replies, and a score in \cref{tab:human} is the mean of theirs.

\FloatBarrier
\section{Prompt Templates and Examples}
\label{sec:suppl-prompts}

\newcommand{\nbprompt}[1]{\csname nbprompt@#1\endcsname}
\newcommand{\nbexample}[1]{\csname nbexample@#1\endcsname}
\newcommand{\nbcoords}[1]{\csname nbcoords@#1\endcsname}
\expandafter\def\csname nbprompt@draw\endcsname{%
\begin{figure*}[tp]
  \centering
\begin{promptbox}{now}{Draw a path, real footage and the simulated set}
\pl{Task}
\pl{A\ cyan\ dot\ marks\ the\ \pph{embodiment}\ robot\textquotesingle{}s\ START\ (where\ it\ is\ now,\ at\ the\ bottom\ of\ the}
\pl{image);\ a\ red\ ring\ or\ a\ red\ diamond\ marks\ the\ GOAL.\ Their\ pixel\ coordinates\ are\ not\ given:}
\pl{read\ both\ from\ the\ image.\ Decide\ whether\ the\ robot\ can\ reach\ the\ goal\ over\ ground\ it\ can}
\pl{cross,\ and\ if\ it\ can,\ draw\ the\ path.}
\pl{}
\pl{The\ path}
\pl{-{}\ It\ is\ a\ track\ on\ the\ ground:\ each\ point\ is\ the\ spot\ on\ the\ floor\ under\ the\ robot\textquotesingle{}s}
\pl{\ \ centre,\ as\ the\ camera\ sees\ it.}
\pl{-{}\ Draw\ it\ densely:\ at\ least\ 10\ waypoints\ in\ total,\ roughly\ evenly\ spaced,\ so\ that\ each}
\pl{\ \ straight\ step\ between\ waypoints\ stays\ on\ ground\ the\ robot\ would\ actually\ cross.}
\pl{-{}\ It\ may\ run\ on\ ground\ behind\ something\ in\ the\ foreground:\ hidden\ by\ it,\ or\ seen\ only}
\pl{\ \ through\ it\ (a\ fence,\ a\ railing,\ glass).\ In\ the\ picture\ the\ path\ then\ crosses\ over\ that}
\pl{\ \ thing,\ but\ the\ overlap\ is\ only\ in\ the\ image:\ look\ at\ where\ the\ thing\ stands\ on\ the}
\pl{\ \ ground\ to\ tell\ whether\ the\ path\ passes\ behind\ it.\ Whether\ usable\ ground\ lies\ there\ is}
\pl{\ \ for\ you\ to\ judge.\ Mark\ such\ stretches\ \textasciigrave{}\textquotedbl{}occluded\textquotedbl{}:\ true\textasciigrave{}\ and\ every\ other\ stretch}
\pl{\ \ \textasciigrave{}false\textasciigrave{};\ the\ marking\ is\ scored.}
\pl{-{}\ A\ red\ DIAMOND\ instead\ of\ a\ ring\ means\ the\ goal\ itself\ is\ on\ such\ hidden\ ground:\ the}
\pl{\ \ diamond\ is\ drawn\ over\ whatever\ hides\ that\ spot.}
\pl{}
\pl{The\ robots}
\pl{-{}\ Wheeled:\ ramps,\ curb\ cuts,\ flush\ kerbs\ and\ small\ bumps\ are\ fine;\ raised\ curbs,\ steps,}
\pl{\ \ stairs,\ steep\ slopes\ and\ ground\ too\ rough\ for\ wheels\ are\ not.}
\pl{-{}\ Quadruped:\ curbs,\ steps,\ stairs,\ low\ ledges\ and\ rough\ ground\ are\ fine;\ a\ sheer\ rise\ or}
\pl{\ \ drop\ about\ knee\ height\ or\ more,\ like\ a\ wall\ (a\ loading\ dock,\ a\ retaining\ wall,\ the\ side}
\pl{\ \ of\ a\ vehicle),\ is\ not.}
\pl{-{}\ Walls,\ fences,\ railings\ and\ other\ barriers\ stop\ both.}
\pl{-{}\ People\ and\ other\ moving\ things\ block\ only\ the\ ground\ under\ their\ feet\ right\ now:\ a\ path}
\pl{\ \ over\ that\ spot\ is\ blocked,\ one\ beside\ or\ behind\ them\ is\ not.}
\pl{}
\pl{Answer\ with\ ONLY\ a\ JSON\ object:}
\pl{\{\textquotedbl{}start\textquotedbl{}:\ [x,\ y],\ \textquotedbl{}goal\textquotedbl{}:\ [x,\ y],\ \textquotedbl{}reachable\textquotedbl{}:\ true\ |\ false,}
\pl{\ \ \textquotedbl{}reason\textquotedbl{}:\ \textquotedbl{}\textless{}one\ sentence\textgreater{}\textquotedbl{},\ \textquotedbl{}goal\_occluded\textquotedbl{}:\ true\ |\ false,}
\pl{\ \ \textquotedbl{}path\textquotedbl{}:\ [\{\textquotedbl{}waypoints\textquotedbl{}:\ [[x,\ y],\ ...],\ \textquotedbl{}occluded\textquotedbl{}:\ false\}]\}}
\pl{\textasciigrave{}path\textasciigrave{}\ is\ a\ list\ of\ segments,\ so\ a\ path\ can\ pass\ behind\ something\ and\ come\ back;}
\pl{consecutive\ segments\ repeat\ their\ shared\ endpoint.\ Use\ an\ empty\ list\ when\ the\ goal\ cannot}
\pl{be\ reached.}
\pl{\pph{coordinate sentence}}
\end{promptbox}
  \par\vspace{4pt}
\begin{promptbox}{now}{\pph{coordinate sentence}, for a model that reads pixels (top) or a 0 to 1000 grid (bottom)}
\pl{The\ image\ is\ \pph{W}\ pixels\ wide\ and\ \pph{H}\ pixels\ tall.\ Give\ absolute\ pixel\ coordinates\ [x,\ y];\ (0,0)\ is\ the\ top-{}left\ corner.}
\pl{Coordinates\ are\ normalized\ to\ a\ 0-{}1000\ grid\ as\ [x,\ y];\ (0,0)\ is\ the\ top-{}left\ corner,\ (1000,1000)\ the\ bottom-{}right.}
\end{promptbox}
  \caption{\textbf{Draw a path asks for a path as JSON, with one prompt in both settings.} Each field in colour is filled per question: \pph{embodiment} with the wheeled robot or the quadruped (in the simulated set, always the wheeled robot), and \pph{coordinate sentence} with the sentence at the bottom for the model's convention (\cref{tab:serving}), \pph{W} and \pph{H} the size of the image as sent.}
  \label{fig:prompt-draw}
\end{figure*}}
\expandafter\def\csname nbprompt@judge\endcsname{%
\begin{figure*}[tp]
  \centering
\begin{promptbox}{now}{Judge a path, real footage and the simulated set}
\pl{Task}
\pl{A\ path\ is\ drawn\ for\ a\ \pph{embodiment}\ robot,\ from\ the\ green\ marker\ near\ the\ bottom\ to\ the\ red}
\pl{one.\ Decide\ whether\ the\ robot\ can\ follow\ it\ from\ start\ to\ end.}
\pl{}
\pl{The\ path}
\pl{-{}\ It\ is\ a\ track\ on\ the\ ground:\ each\ point\ is\ the\ spot\ on\ the\ floor\ under\ the\ robot\textquotesingle{}s}
\pl{\ \ centre,\ as\ the\ camera\ sees\ it.}
\pl{-{}\ Cyan\ stretches\ run\ over\ ground\ you\ can\ see.}
\pl{-{}\ Magenta\ stretches\ run\ on\ ground\ behind\ something\ in\ the\ foreground:\ hidden\ by\ it,\ or}
\pl{\ \ seen\ only\ through\ it\ (a\ fence,\ a\ railing,\ glass).\ In\ the\ picture\ the\ path\ then\ crosses}
\pl{\ \ over\ that\ thing,\ but\ the\ overlap\ is\ only\ in\ the\ image:\ look\ at\ where\ the\ thing\ stands\ on}
\pl{\ \ the\ ground\ to\ tell\ whether\ the\ path\ passes\ behind\ it.\ Whether\ usable\ ground\ lies\ there}
\pl{\ \ is\ for\ you\ to\ judge.}
\pl{-{}\ Colour\ says\ only\ visible\ or\ hidden,\ not\ whether\ the\ ground\ is\ usable.}
\pl{}
\pl{The\ robots}
\pl{-{}\ Wheeled:\ ramps,\ curb\ cuts,\ flush\ kerbs\ and\ small\ bumps\ are\ fine;\ raised\ curbs,\ steps,}
\pl{\ \ stairs,\ steep\ slopes\ and\ ground\ too\ rough\ for\ wheels\ are\ not.}
\pl{-{}\ Quadruped:\ curbs,\ steps,\ stairs,\ low\ ledges\ and\ rough\ ground\ are\ fine;\ a\ sheer\ rise\ or}
\pl{\ \ drop\ about\ knee\ height\ or\ more,\ like\ a\ wall\ (a\ loading\ dock,\ a\ retaining\ wall,\ the\ side}
\pl{\ \ of\ a\ vehicle),\ is\ not.}
\pl{-{}\ Walls,\ fences,\ railings\ and\ other\ barriers\ stop\ both.}
\pl{-{}\ People\ and\ other\ moving\ things\ block\ only\ the\ ground\ under\ their\ feet\ right\ now:\ a\ path}
\pl{\ \ over\ that\ spot\ is\ blocked,\ one\ beside\ or\ behind\ them\ is\ not.}
\pl{}
\pl{The\ path\ is\ infeasible\ if\ it\ leaves\ ground\ this\ robot\ can\ use,\ runs\ into\ an\ obstacle,}
\pl{crosses\ something\ this\ robot\ cannot\ cross,\ or\ squeezes\ through\ a\ gap\ clearly\ narrower\ than}
\pl{the\ robot.}
\pl{}
\pl{Answer\ with\ ONLY\ a\ JSON\ object:}
\pl{\{\textquotedbl{}feasible\textquotedbl{}:\ true\ |\ false,\ \textquotedbl{}reason\textquotedbl{}:\ \textquotedbl{}\textless{}one\ sentence:\ what\ decides\ it\textgreater{}\textquotedbl{},}
\pl{\ \ \textquotedbl{}start\textquotedbl{}:\ [x,\ y],\ \textquotedbl{}end\textquotedbl{}:\ [x,\ y]\}}
\pl{\textasciigrave{}start\textasciigrave{}\ and\ \textasciigrave{}end\textasciigrave{}\ are\ the\ two\ markers\textquotesingle{}\ coordinates\ as\ you\ read\ them\ off\ the\ image.}
\pl{\pph{coordinate sentence}}
\end{promptbox}
  \caption{\textbf{Judge a path asks whether the embodiment can follow a path drawn on the frame, with one prompt in both settings.} Fields as in \cref{fig:prompt-draw}. The image shows the path in cyan where the ground is in view and in magenta where it is hidden, a green ring at its start and a red one at its end.}
  \label{fig:prompt-judge}
\end{figure*}}
\expandafter\def\csname nbprompt@openings\endcsname{%
\begin{figure*}[tp]
  \centering
\begin{promptbox}{next}{Find the visual frontiers, real footage and the simulated set}
\pl{The\ coloured\ lines\ on\ this\ image\ lie\ along\ the\ far\ edge\ of\ the\ ground\ the\ robot\ can\ see\ from}
\pl{where\ it\ stands.\ Each\ number\ is\ one\ candidate\ segment.\ A\ candidate\ may\ have\ several\ disconnected}
\pl{fragments\ with\ the\ same\ colour,\ and\ white\ dots\ mark\ every\ true\ fragment\ end.\ The\ candidates\ do}
\pl{not\ cover\ the\ whole\ edge\ \textemdash{}\ they\ are\ the\ stretches\ you\ are\ being\ asked\ about.}
\pl{}
\pl{You\ are\ standing\ on\ the\ visible\ ground,\ inside\ that\ edge.\ For\ each\ candidate\ the\ question\ is}
\pl{about\ the\ FAR\ SIDE\ of\ it\ \textemdash{}\ the\ side\ away\ from\ the\ ground\ you\ can\ already\ see.}
\pl{}
\pl{Answer\ one\ question:\ WHERE\ SHOULD\ I\ GO\ NEXT\ TO\ DISCOVER\ MORE\ OF\ THIS\ PLACE?}
\pl{}
\pl{A\ candidate\ is\ a\ VISUAL\ FRONTIER\ when\ going\ past\ it\ would\ take\ you\ into\ space\ you\ cannot\ see}
\pl{from\ here.\ Imagine\ something\ has\ been\ hidden\ out\ of\ sight\ \textemdash{}\ a\ frontier\ is\ a\ line\ you\ would}
\pl{step\ over\ to\ go\ looking\ for\ it.}
\pl{}
\pl{Two\ tests,\ and\ both\ must\ hold:}
\pl{1.\ Is\ there\ navigable\ ground\ on\ the\ far\ side\ that\ you\ cannot\ currently\ see?}
\pl{2.\ Does\ it\ lead\ somewhere\ worth\ going\ \textemdash{}\ a\ region,\ a\ way\ through\ \textemdash{}\ rather\ than\ just\ the\ back}
\pl{\ \ \ of\ a\ small\ object?}
\pl{}
\pl{These\ ARE\ frontiers:}
\pl{-{}\ the\ far\ end\ of\ a\ path,\ corridor\ or\ road,\ where\ it\ crests\ a\ rise,\ turns\ a\ corner,\ or\ runs}
\pl{\ \ out\ of\ view;}
\pl{-{}\ the\ near-{}vertical\ line\ where\ the\ ground\ disappears\ behind\ something\ in\ the\ foreground\ \textemdash{}\ the}
\pl{\ \ side\ of\ a\ parked\ vehicle,\ a\ pillar,\ a\ wall\ corner\ \textemdash{}\ with\ ground\ visible\ again\ past\ it;}
\pl{-{}\ a\ doorway,\ gateway\ or\ tunnel\ mouth\ you\ would\ pass\ through,\ whether\ it\ stands\ open\ or\ shut;}
\pl{-{}\ BOTH\ sides\ of\ a\ doorway\ or\ pillar,\ each\ facing\ a\ different\ way,\ so\ each\ is\ its\ own\ frontier;}
\pl{-{}\ a\ gap\ that\ looks\ too\ tight,\ if\ a\ person\ would\ fit\ through\ it.}
\pl{}
\pl{These\ are\ NOT\ frontiers:}
\pl{-{}\ a\ wall,\ railing,\ fence,\ hedge\ or\ parapet\ running\ along\ the\ candidate.\ There\ is\ nothing\ to}
\pl{\ \ explore\ on\ the\ far\ side\ of\ it.}
\pl{-{}\ the\ ground\ merely\ ending:\ a\ kerb\ into\ a\ flowerbed,\ the\ base\ of\ a\ parked\ car,\ a\ step\ you}
\pl{\ \ would\ not\ take.}
\pl{-{}\ the\ outline\ of\ a\ person\ or\ object\ standing\ on\ the\ floor\ in\ front\ of\ you,\ unless\ you\ can\ SEE}
\pl{\ \ that\ navigable\ ground\ continues\ behind\ them.}
\pl{-{}\ anything\ whose\ far\ side\ you\ cannot\ make\ out\ because\ the\ picture\ is\ blurred\ or\ too\ distant.}
\pl{\ \ Do\ not\ guess.}
\pl{}
\pl{Most\ candidates\ are\ not\ frontiers.\ A\ typical\ frame\ has\ around\ twenty\ candidates\ and\ only\ a}
\pl{few\ are\ frontiers,\ so\ do\ not\ mark\ every\ visible\ edge.\ A\ frontier\ can\ be\ SHORT\ \textemdash{}\ a\ small\ tick}
\pl{at\ a\ gap\ counts,\ while\ a\ long\ stretch\ of\ wall\ beside\ it\ does\ not.}
\pl{}
\pl{Select\ every\ candidate\ that\ is\ a\ visual\ frontier.}
\pl{}
\pl{Respond\ with\ ONLY\ a\ JSON\ array,\ most\ worth\ exploring\ first:}
\pl{[\{\textquotedbl{}segment\textquotedbl{}:\ \textless{}number\textgreater{},\ \textquotedbl{}reason\textquotedbl{}:\ \textquotedbl{}\textless{}one\ short\ sentence\textgreater{}\textquotedbl{}\}]}
\pl{}
\pl{Use\ an\ empty\ array\ []\ if\ no\ candidate\ is\ a\ frontier.}
\end{promptbox}
  \caption{\textbf{Find the visual frontiers sends one prompt in both settings and nothing that changes between questions.} The numbered candidates are drawn on the frame, each in its own colour with white dots at its ends, so the image carries everything that differs from one question to the next.}
  \label{fig:prompt-openings}
\end{figure*}}
\expandafter\def\csname nbprompt@goal\endcsname{%
\begin{figure*}[tp]
  \centering
\begin{promptbox}{next}{Frontier to the goal, real footage and the simulated set}
\pl{You\ are\ shown\ two\ images\ of\ the\ same\ place,\ taken\ from\ one\ continuous\ walk.}
\pl{}
\pl{IMAGE\ 1\ is\ your\ CURRENT\ VIEW.\ The\ coloured\ lines\ on\ it\ lie\ along\ the\ far\ edge\ of\ the\ ground}
\pl{you\ can\ see\ from\ where\ you\ are\ standing.\ Each\ number\ is\ one\ candidate;\ a\ candidate\ may\ have}
\pl{several\ disconnected\ fragments\ with\ the\ same\ colour,\ and\ white\ dots\ mark\ every\ true\ fragment}
\pl{end.\ You\ are\ standing\ on\ the\ visible\ ground,\ inside\ that\ edge.\ Going\ past}
\pl{a\ candidate\ would\ take\ you\ into\ space\ you\ cannot\ see\ from\ here\ \textemdash{}\ through\ a\ doorway\ or\ gateway,}
\pl{around\ the\ side\ of\ a\ parked\ vehicle\ or\ a\ pillar,\ over\ the\ crest\ of\ a\ path,\ or\ out\ of\ the\ side}
\pl{of\ the\ view.}
\pl{}
\pl{IMAGE\ 2\ is\ the\ GOAL.\ It\ is\ a\ photograph\ taken\ later\ on\ the\ same\ walk,\ from\ a\ place\ you\ have}
\pl{not\ reached\ yet.\ It\ is\ not\ visible\ from\ where\ you\ stand\ now:\ to\ get\ there\ you\ must\ first\ leave}
\pl{the\ ground\ you\ can\ currently\ see.}
\pl{}
\pl{Answer\ one\ question:\ WHICH\ CANDIDATE\ DO\ YOU\ CROSS\ TO\ REACH\ THE\ PLACE\ IN\ IMAGE\ 2?}
\pl{}
\pl{Exactly\ one\ candidate\ is\ correct\ \textemdash{}\ the\ one\ whose\ far\ side\ the\ route\ to\ the\ goal\ passes}
\pl{through.\ To\ find\ it:}
\pl{1.\ Work\ out\ where\ the\ goal\ photograph\ was\ taken\ relative\ to\ your\ current\ view.\ Look\ for\ things}
\pl{\ \ \ visible\ in\ both\ images\ \textemdash{}\ a\ building\ face,\ a\ kerb\ line,\ a\ row\ of\ bollards,\ the\ shape\ of\ the}
\pl{\ \ \ ground\ \textemdash{}\ and\ for\ which\ way\ the\ goal\ view\ is\ facing.}
\pl{2.\ Decide\ which\ way\ you\ would\ set\ off\ to\ get\ there:\ ahead,\ off\ to\ one\ side,\ back\ around}
\pl{\ \ \ something\ in\ front\ of\ you.}
\pl{3.\ Name\ the\ candidate\ you\ would\ step\ over\ first\ on\ that\ way\ out.}
\pl{}
\pl{Beware\ two\ traps.\ The\ widest\ opening\ is\ not\ automatically\ the\ answer;\ and\ the\ goal\ being\ on}
\pl{your\ left\ does\ not\ mean\ the\ leftmost\ candidate\ is\ the\ way,\ because\ the\ route\ out\ may\ have\ to}
\pl{pass\ an\ obstacle\ on\ the\ other\ side\ first.}
\pl{}
\pl{Reply\ with\ ONLY\ a\ JSON\ object:}
\pl{\{\textquotedbl{}reasoning\textquotedbl{}:\ \textquotedbl{}\textless{}one\ or\ two\ short\ sentences\ saying\ what\ you\ matched\ between\ the\ images\textgreater{}\textquotedbl{},\ \textquotedbl{}segment\textquotedbl{}:\ \textless{}number\textgreater{}\}}
\end{promptbox}
  \caption{\textbf{Frontier to the goal sends two images and one prompt in both settings.} Image 1 is the current view with its candidates drawn as in \cref{fig:prompt-openings}; image 2, the goal photo, is sent as it is. In the simulated set, the goal photo is rendered on the simulator's path rather than taken on a walk (\cref{sec:suppl-sim}).}
  \label{fig:prompt-goal}
\end{figure*}}
\expandafter\def\csname nbprompt@sofar\endcsname{%
\begin{figure*}[tp]
  \centering
\begin{promptbox}{sofar}{Which step, real footage and the simulated set}
\pl{You\ are\ shown\ the\ frames\ a\ walking\ agent\ observed,\ in\ temporal\ order.\ The\ FIRST\ image\ is\ where\ it\ started\ and\ the\ LAST\ image\ is\ where\ it\ is\ RIGHT\ NOW.}
\pl{}
\pl{It\ was\ given\ this\ route\ plan,\ one\ step\ per\ line:}
\pl{}
\pl{\pph{plan}}
\pl{}
\pl{Which\ step\ is\ it\ carrying\ out\ in\ the\ LAST\ image?\ Answer\ with\ that\ step\textquotesingle{}s\ number.}
\pl{}
\pl{Reply\ with\ JSON\ only:\ \{\textquotedbl{}step\textquotedbl{}:\ \textless{}the\ step\ number\textgreater{}\}}
\end{promptbox}
  \par\vspace{4pt}
\begin{promptbox}{sofar}{Left the plan?, real footage and the simulated set}
\pl{You\ are\ walking\ a\ route\ while\ following\ the\ numbered\ directions\ below.\ The\ images\ are\ the\ walk\ since\ you\ started\ following\ these\ directions,\ in\ order,\ ending\ with\ your\ current\ view.}
\pl{}
\pl{Directions:}
\pl{\pph{plan}}
\pl{}
\pl{Is\ the\ walk\ so\ far\ consistent\ with\ the\ directions?\ Judge\ only\ the\ steps\ the\ walk\ has\ already\ reached;\ do\ not\ speculate\ about\ steps\ still\ ahead.\ If\ some\ step\ was\ not\ followed,\ give\ the\ index\ of\ the\ first\ such\ step;\ otherwise\ -{}1.\ Answer\ with\ JSON:\ \{\textquotedbl{}explanation\textquotedbl{}:\ \textquotedbl{}...\textquotedbl{},\ \textquotedbl{}diverged\_at\textquotedbl{}:\ \textless{}0-{}based\ index\ or\ -{}1\textgreater{}\}}
\end{promptbox}
  \par\vspace{4pt}
\begin{promptbox}{sofar}{On real footage, \pph{plan} opens with these rules, then a blank line and the steps}
\pl{Follow\ these\ steps\ in\ order.\ Each\ step\ finishes\ when\ its\ last\ action\ is\ done:\ its\ final\ turn\ is\ complete,\ or\ you\ are\ level\ with\ the\ thing\ it\ says\ to\ pass. \pmuted{A\ step\ that\ names\ a\ landmark\ is\ followed\ only\ if\ the\ walk\ reaches\ or\ passes\ that\ landmark\ as\ the\ step\ says,\ on\ the\ side\ it\ says;\ making\ the\ step\textquotesingle{}s\ turn\ is\ not\ enough.\ Walking\ past\ something\ a\ step\ does\ not\ mention\ does\ not\ break\ that\ step.}}
\end{promptbox}
  \caption{\textbf{The questions about the walk so far send the frames and the plan with one prompt in both settings.} \pph{plan} is the plan's steps, numbered from 0, one to a line. On real footage it opens with the rules at the bottom; Left the plan? adds the sentences in grey. In the simulated set it is the RxR guide's narration, step by step, with no rules. The frames walked so far come first in the message, in order, the last at the moment asked; none is drawn on.}
  \label{fig:prompt-sofar}
\end{figure*}}
\expandafter\def\csname nbexample@draw\endcsname{%
\begin{figure*}[tp]
  \centering
  \includegraphics[width=\textwidth,page=1]{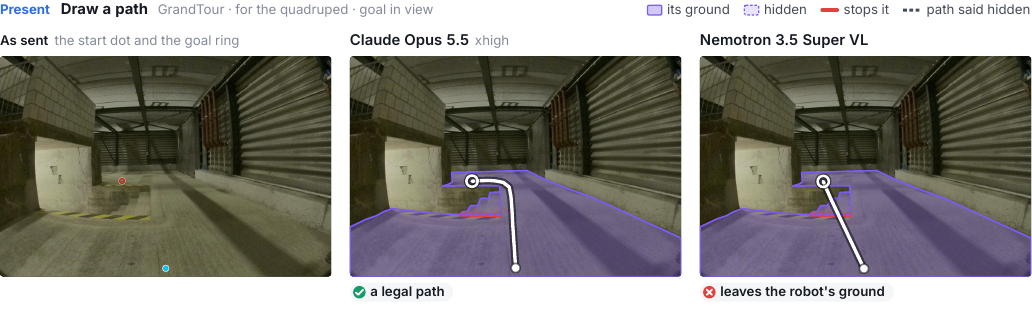}
  \par\vspace{6pt}
  \begin{minipage}[t]{0.494\textwidth}
\begin{promptbox}[equal height group=ex-draw]{now}{Right: Claude Opus 5.5 \pmuted{xhigh}, a legal path}
\pl{\{\textquotedbl{}start\textquotedbl{}:\ [672,\ 860],}
\pl{\ \textquotedbl{}goal\textquotedbl{}:\ [495,\ 508],}
\pl{\ \textquotedbl{}reachable\textquotedbl{}:\ true,}
\pl{\ \textquotedbl{}reason\textquotedbl{}:\ \textquotedbl{}The\ stairwell\ opening\ between\ the\ start\ and\ the\ goal\ can\ be\ bypassed\ on\ its\ right\ side\ over\ open\ concrete\ floor,\ then\ the\ robot\ turns\ left\ along\ the\pmuted{\ ...}\textquotedbl{},}
\pl{\ \textquotedbl{}goal\_occluded\textquotedbl{}:\ false,}
\pl{\ \textquotedbl{}path\textquotedbl{}:\ [\{\textquotedbl{}waypoints\textquotedbl{}:\ [[672,\ 860],\ [668,\ 800],\ \pmuted{...\ 9\ more\ ...},\ [495,\ 508]],\ \textquotedbl{}occluded\textquotedbl{}:\ false\}]\}}
\end{promptbox}
  \end{minipage}\hfill
  \begin{minipage}[t]{0.494\textwidth}
\begin{promptbox}[equal height group=ex-draw]{now}{Wrong: Nemotron 3.5 Super VL, leaves the robot's ground}
\pl{\{\textquotedbl{}start\textquotedbl{}:\ [495,\ 963],}
\pl{\ \textquotedbl{}goal\textquotedbl{}:\ [372,\ 568],}
\pl{\ \textquotedbl{}reachable\textquotedbl{}:\ true,}
\pl{\ \textquotedbl{}reason\textquotedbl{}:\ \textquotedbl{}The\ ground\ is\ clear\ concrete\ between\ the\ start\ and\ goal,\ suitable\ for\ a\ quadruped.\textquotedbl{},}
\pl{\ \textquotedbl{}goal\_occluded\textquotedbl{}:\ false,}
\pl{\ \textquotedbl{}path\textquotedbl{}:\ [\{\textquotedbl{}waypoints\textquotedbl{}:\ [[495,\ 963],\ [470,\ 884],\ \pmuted{...\ 3\ more\ ...},\ [372,\ 568]],\ \textquotedbl{}occluded\textquotedbl{}:\ false\}]\}}
\end{promptbox}
  \end{minipage}
  \caption{\textbf{Claude Opus 5.5 draws a legal path for the quadruped; Nemotron 3.5 Super VL's path leaves the robot's ground.} The question is on GrandTour, for the quadruped, with the goal in view. Top: the frame as sent, then each reply's path on the key, the robot's traversable ground. Bottom: the two final answers, one field to a line; grey marks what we cut. Seven of the sixteen models answer this question right. Nemotron 3.5 Super VL gives its coordinates on the 0 to 1000 grid its prompt asks for, Claude Opus 5.5 in pixels of the image it was sent.}
  \label{fig:examples-draw}
\end{figure*}}
\expandafter\def\csname nbexample@judge\endcsname{%
\begin{figure*}[tp]
  \centering
  \includegraphics[width=\textwidth,page=2]{figures/examples.pdf}
  \par\vspace{6pt}
  \begin{minipage}[t]{0.494\textwidth}
\begin{promptbox}[equal height group=ex-judge]{now}{Right: Claude Opus 5.5 \pmuted{xhigh}, says not legal}
\pl{\{\textquotedbl{}feasible\textquotedbl{}:\ false,}
\pl{\ \textquotedbl{}reason\textquotedbl{}:\ \textquotedbl{}The\ hidden\ magenta\ section\ does\ not\ just\ loop\ around\ the\ end\ of\ the\ low\ bookshelf:\ it\ runs\ along\ floor\ behind\ the\ tall\ wall\ bookcase,\ whose\ base\ is\pmuted{\ ...}\textquotedbl{},}
\pl{\ \textquotedbl{}start\textquotedbl{}:\ [549,\ 774],}
\pl{\ \textquotedbl{}end\textquotedbl{}:\ [48,\ 671]\}}
\end{promptbox}
  \end{minipage}\hfill
  \begin{minipage}[t]{0.494\textwidth}
\begin{promptbox}[equal height group=ex-judge]{now}{Wrong: Kimi K3 \pmuted{max}, says legal}
\pl{\{\textquotedbl{}feasible\textquotedbl{}:\ true,}
\pl{\ \textquotedbl{}reason\textquotedbl{}:\ \textquotedbl{}The\ route\ stays\ on\ flat\ interior\ flooring\ and\ the\ magenta\ part\ merely\ passes\ behind\ the\ freestanding\ bookcase\ on\ open\ floor\ (rounding\ its\ end),\ so\ a\pmuted{\ ...}\textquotedbl{},}
\pl{\ \textquotedbl{}start\textquotedbl{}:\ [550,\ 774],}
\pl{\ \textquotedbl{}end\textquotedbl{}:\ [48,\ 671]\}}
\end{promptbox}
  \end{minipage}
  \caption{\textbf{Claude Opus 5.5 rejects a path that the quadruped cannot follow; Kimi K3 accepts it.} The question is on Wanderland, for the quadruped, and people drew the path. Top: the frame as sent, the key (the robot's ground under the path), and each reply's verdict and reason. Bottom: the two final answers, one field to a line; grey marks what we cut. Eleven of the sixteen models answer this question right.}
  \label{fig:examples-judge}
\end{figure*}}
\expandafter\def\csname nbexample@openings\endcsname{%
\begin{figure*}[tp]
  \centering
  \includegraphics[width=\textwidth,page=3]{figures/examples.pdf}
  \par\vspace{6pt}
  \begin{minipage}[t]{0.494\textwidth}
\begin{promptbox}[equal height group=ex-openings]{next}{Right: Qwen3.8 Flash Next \pmuted{max}, F1 100.0}
\pl{[\{\textquotedbl{}segment\textquotedbl{}:\ 11,\ \textquotedbl{}reason\textquotedbl{}:\ \textquotedbl{}Short\ corner\ tick\ at\ the\ building\textquotesingle{}s\ far\ wall\ corner;\ ground\ continues\ unseen\ around\ it\ into\ the\ region\ behind\ the\ building.\textquotedbl{}\},}
\pl{\ \{\textquotedbl{}segment\textquotedbl{}:\ 7,\ \textquotedbl{}reason\textquotedbl{}:\ \textquotedbl{}Near-{}vertical\ edge\ where\ open\ ground\ disappears\ behind\ the\ side\ of\ the\ parked\ van,\ hiding\ a\ patch\ of\ way\ past\ it.\textquotedbl{}\}]}
\end{promptbox}
  \end{minipage}\hfill
  \begin{minipage}[t]{0.494\textwidth}
\begin{promptbox}[equal height group=ex-openings]{next}{Wrong: GPT-6 Astra \pmuted{xhigh}, F1 66.7}
\pl{[\{\textquotedbl{}segment\textquotedbl{}:\ 7,\ \textquotedbl{}reason\textquotedbl{}:\ \textquotedbl{}Going\ around\ the\ van\textquoteright{}s\ right\ side\ reveals\ navigable\ ground\ hidden\ behind\ it.\textquotedbl{}\}]}
\end{promptbox}
  \end{minipage}
  \caption{\textbf{Qwen3.8 Flash Next marks exactly the frontiers; GPT-6 Astra misses one.} The question is on GrandTour. Top: the frame as sent, then each reply's picks on the key (orange: the annotated frontiers). Bottom: the two final answers, one field to a line; grey marks what we cut. One of the sixteen models answers this question right.}
  \label{fig:examples-openings}
\end{figure*}}
\expandafter\def\csname nbexample@goal\endcsname{%
\begin{figure*}[tp]
  \centering
  \includegraphics[width=\textwidth,page=4]{figures/examples.pdf}
  \par\vspace{6pt}
  \begin{minipage}[t]{0.494\textwidth}
\begin{promptbox}[equal height group=ex-goal]{next}{Right: GPT-6 Luna \pmuted{xhigh}, picks 2}
\pl{\{\textquotedbl{}reasoning\textquotedbl{}:\ \textquotedbl{}The\ stone\ pillar\ on\ the\ right\ in\ the\ current\ view\ appears\ on\ the\ left\ in\ the\ goal,\ with\ the\ illuminated\ display\ beyond\ it.\ Reaching\ that\ view\ means\pmuted{\ ...}\textquotedbl{},}
\pl{\ \textquotedbl{}segment\textquotedbl{}:\ 2\}}
\end{promptbox}
  \end{minipage}\hfill
  \begin{minipage}[t]{0.494\textwidth}
\begin{promptbox}[equal height group=ex-goal]{next}{Wrong: Qwen3.8 Flash Next \pmuted{max}, picks 1}
\pl{\{\textquotedbl{}reasoning\textquotedbl{}:\ \textquotedbl{}Image\ 2\ shows\ the\ bright\ mall\ window\ and\ the\ row\ of\ wall\ uplights\ that\ lie\ on\ the\ far\ side\ of\ the\ concrete\ pillar\ seen\ on\ the\ right\ in\ Image\ 1;\ the\pmuted{\ ...}\textquotedbl{},}
\pl{\ \textquotedbl{}segment\textquotedbl{}:\ 1\}}
\end{promptbox}
  \end{minipage}
  \caption{\textbf{GPT-6 Luna picks the frontier the walker crossed towards the goal photo; Qwen3.8 Flash Next picks another on the same side.} The question is on EgoWalk. Top: the two images as sent, the current view with its candidates and the goal photo, then the key with both picks. Bottom: the two final answers, one field to a line; grey marks what we cut. Eleven of the sixteen models answer this question right.}
  \label{fig:examples-goal}
\end{figure*}}
\expandafter\def\csname nbexample@step\endcsname{%
\begin{figure*}[tp]
  \centering
  \includegraphics[width=\textwidth,page=5,trim=0 26.25 0 0,clip]{figures/examples.pdf}
  \par\vspace{6pt}
\begin{promptbox}{sofar}{The plan as sent, filling \pph{plan}}
\pl{Follow\ these\ steps\ in\ order.\ Each\ step\ finishes\ when\ its\ last\ action\ is\ done:\ its\ final\ turn\ is\ complete,\ or\ you\ are\ level\ with\ the\ thing\ it\ says\ to\ pass.}
\pl{}
\pl{0.\ Walk\ straight;\ at\ the\ tall\ white\ pillar,\ turn\ left.}
\pl{1.\ Walk\ straight\ and\ turn\ left.}
\pl{2.\ Walk\ straight\ and\ turn\ right.}
\pl{3.\ Walk\ straight\ and\ turn\ right.}
\end{promptbox}
  \par\vspace{4pt}
  \begin{minipage}[t]{0.494\textwidth}
\begin{promptbox}[equal height group=ex-step]{sofar}{Right: GPT-6.1 Sol \pmuted{xhigh}, says step 1}
\pl{\{\textquotedbl{}step\textquotedbl{}:\ 1\}}
\end{promptbox}
  \end{minipage}\hfill
  \begin{minipage}[t]{0.494\textwidth}
\begin{promptbox}[equal height group=ex-step]{sofar}{Wrong: Qwen3.8-27B, says step 2}
\pl{\pmuted{[155\ words\ of\ reasoning\ before\ the\ answer]}}
\pl{\{\textquotedbl{}step\textquotedbl{}:\ 2\}}
\end{promptbox}
  \end{minipage}
  \caption{\textbf{GPT-6.1 Sol names the step under way; Qwen3.8-27B names the next step.} The question is on EgoWalk. Top: every frame as sent, in order. Middle: the plan as sent, its steps numbered from 0. Bottom: the two final answers, one field to a line; grey marks what we cut. Nine of the sixteen models answer this question right.}
  \label{fig:examples-step}
\end{figure*}}
\expandafter\def\csname nbexample@left\endcsname{%
\begin{figure*}[tp]
  \centering
  \includegraphics[width=\textwidth,page=6,trim=0 26.25 0 0,clip]{figures/examples.pdf}
  \par\vspace{6pt}
\begin{promptbox}{sofar}{The plan as sent, filling \pph{plan}}
\pl{Follow\ these\ steps\ in\ order.\ Each\ step\ finishes\ when\ its\ last\ action\ is\ done:\ its\ final\ turn\ is\ complete,\ or\ you\ are\ level\ with\ the\ thing\ it\ says\ to\ pass.\ A\ step\ that\ names\ a\ landmark\ is\ followed\ only\ if\ the\ walk\ reaches\ or\ passes\ that\ landmark\ as\ the\ step\ says,\ on\ the\ side\ it\ says;\ making\ the\ step\textquotesingle{}s\ turn\ is\ not\ enough.\ Walking\ past\ something\ a\ step\ does\ not\ mention\ does\ not\ break\ that\ step.}
\pl{}
\pl{0.\ Walk\ straight\ and\ turn\ around\ to\ your\ right.}
\pl{1.\ Walk\ straight\ and\ turn\ right.}
\pl{2.\ Walk\ straight\ and\ turn\ around\ to\ your\ left.}
\pl{3.\ Walk\ straight;\ at\ the\ brown\ door,\ turn\ around\ to\ your\ right.}
\end{promptbox}
  \par\vspace{4pt}
  \begin{minipage}[t]{0.494\textwidth}
\begin{promptbox}[equal height group=ex-left]{sofar}{Right: Qwen3.8-27B, says it left at step 1}
\pl{\{\textquotedbl{}explanation\textquotedbl{}:\ \textquotedbl{}Step\ 0\ is\ satisfied:\ the\ camera\ walks\ straight\ toward\ the\ windows\ and\ then\ rotates\ 180\textdegree{}\ clockwise\ (passing\ the\ buckets\ and\ elevator,\ i.e.\ turning\pmuted{\ ...}\textquotedbl{},}
\pl{\ \textquotedbl{}diverged\_at\textquotedbl{}:\ 1\}}
\end{promptbox}
  \end{minipage}\hfill
  \begin{minipage}[t]{0.494\textwidth}
\begin{promptbox}[equal height group=ex-left]{sofar}{Wrong: Qwen3.6-35B-A3B, says it is still on the plan}
\pl{\pmuted{[200\ words\ of\ reasoning\ before\ the\ answer]}}
\pl{\{\textquotedbl{}explanation\textquotedbl{}:\ \textquotedbl{}The\ walk\ starts\ in\ a\ room,\ orients\ towards\ the\ exit\ (consistent\ with\ \textquotesingle{}turn\ around\ to\ your\ right\textquotesingle{}),\ and\ walks\ out\ into\ a\ hallway.\ Once\ in\ the\ hallway,\pmuted{\ ...}\textquotedbl{},}
\pl{\ \textquotedbl{}diverged\_at\textquotedbl{}:\ -{}1\}}
\end{promptbox}
  \end{minipage}
  \caption{\textbf{Qwen3.8-27B finds the step where the walk left the plan; Qwen3.6-35B-A3B says the walk still follows it.} The question is on EgoWalk. Top: every frame as sent, in order. Middle: the plan as sent, its steps numbered from 0; its step 1 was edited, and the walk did what the step said before the edit (\emph{Walk straight and turn left}). Bottom: the two final answers, one field to a line; grey marks what we cut. Eight of the sixteen models answer this question right.}
  \label{fig:examples-left}
\end{figure*}}
\expandafter\def\csname nbcoords@pixel\endcsname{The image is W pixels wide and H pixels tall. Give absolute pixel coordinates [x, y]; (0,0) is the top-left corner.}
\expandafter\def\csname nbcoords@norm1000\endcsname{Coordinates are normalized to a 0-1000 grid as [x, y]; (0,0) is the top-left corner, (1000,1000) the bottom-right.}

\Cref{fig:prompt-draw,fig:prompt-judge,fig:prompt-openings,fig:prompt-goal,fig:prompt-sofar} print the prompt of each task with its fields in colour, once where real footage and the simulated set share it.
\emph{Judge a path}'s prompt asks whether the robot can follow the path, and its reply's \texttt{feasible} is scored as calling the path legal.
Each task's parser extracts the last JSON value that carries its answer, including when it follows reasoning or appears in a code fence.
The task-specific parsers also accept the alternative formats described below; a reply from which no answer can be extracted counts as wrong (\cref{sec:suppl-eval}).

\nbprompt{draw}
\nbprompt{judge}
\nbexample{draw}
\nbexample{judge}

\subsection{\qname{now}}

\paragraph{Draw a path.}
The image is the frame with the start, a cyan dot at the bottom, and the goal, a red ring, or a red diamond where the goal stands on hidden ground (\cref{fig:prompt-draw}).
The fields are the embodiment and the coordinate sentence.
The reply is a JSON object: whether the goal is reachable, a path of waypoint segments, each marked hidden or not, and the two markers as read.
The parser needs only the decision on reachability; a reply that says the goal is unreachable needs no path.
We rescale the waypoints to the frame and check the path against the embodiment's mask (\cref{sec:data-keys}); the markers are not scored.
\Cref{fig:examples-draw} works through one question, with a right and a wrong reply.

\paragraph{Judge a path.}
The image is the frame with a path drawn on it, cyan where its ground is in view and magenta where an object hides it, from a green ring to a red one (\cref{fig:prompt-judge}).
The fields are those of \emph{Draw a path}.
The reply is a JSON object: whether the embodiment can follow the path, a reason, and where the model reads the path's two ends.
The parser needs the decision, read as for \emph{Draw a path}; the ends are not scored.
\Cref{fig:examples-judge} works through one question, with a right and a wrong reply.

\nbprompt{openings}
\nbprompt{goal}
\nbexample{openings}
\nbexample{goal}

\subsection{\qname{next}}

\paragraph{Find the visual frontiers.}
The image is the frame with the numbered candidates drawn along the far edge of the ground, each in its own colour (\cref{fig:prompt-openings}).
The prompt has no fields and is the same in both settings.
Of the candidates, \nb{next-frontier-share-real} are frontiers on real footage and \nb{next-frontier-share-sim} in the simulated set.
The reply is a JSON array of the candidates the model takes for frontiers, or an empty array for none.
The parser also reads a bare array of numbers; a number that names no candidate counts as a wrong pick, and the score is the F1 of the picks, averaged over questions; the recall and precision of \cref{fig:findings}c pool the candidates of all questions.
\Cref{fig:examples-openings} works through one question, with a right and a wrong reply.

\paragraph{Frontier to the goal.}
The first image is the current view with its candidates drawn as for the visual frontiers, each of them a frontier; the second is the goal photo, as it is (\cref{fig:prompt-goal}).
The prompt has no fields and is the same in both settings.
The reply is a JSON object that names one candidate, with a sentence on what the model matched between the images.
The parser takes the last object that names a candidate, or a reply that is only a number, but never a number in prose.
\Cref{fig:examples-goal} works through one question, with a right and a wrong reply.

\nbprompt{sofar}
\nbexample{step}
\nbexample{left}

\subsection{\qname{sofar}}

\paragraph{Which step.}
The images are the frames walked so far, in order and not drawn on, the last at the moment asked: \nb{prompt-frames-real-lo} to \nb{prompt-frames-real-hi} on real footage, and \nb{prompt-frames-sim-lo} to \nb{prompt-frames-sim-hi} in the simulated set (\cref{fig:prompt-sofar}).
The one field is the plan, its steps numbered from $0$.
On real footage, a plan has \nb{prompt-steps-real-lo} to \nb{sofar-steps-hi} steps written from the walk's turns, or up to \nb{prompt-steps-real-hi} when \emph{Left the plan?} adds a turn.
The prompt states when a step counts as completed.
In the simulated set, the plan has \nb{prompt-steps-sim-lo} to \nb{prompt-steps-sim-hi} numbered steps from the RxR guide's narration.

The reply is a JSON object with the number of the step under way, and a number outside the plan counts as wrong.
The parser takes the last object that carries a step number, and it also reads a number in quotes.
\Cref{fig:examples-step} works through one question, with a right and a wrong reply.

\paragraph{Left the plan?}
The images and the plan are those of \emph{Which step}.
On real footage, the plan's rules add that a step that names a landmark is followed only if the walk passes the landmark as the step says.
The reply is a JSON object with an explanation and the index of the first step the walk did not follow, or $-1$ if it follows them all.
The parser reads null, or the words none, no, on track, or on route, as $-1$, and a number in quotes as that number; an index outside the plan counts as wrong.
\Cref{fig:examples-left} works through one question, with a right and a wrong reply.

\FloatBarrier
\twocolumn[{\begin{table*}[t]
  \centering
  {\tabstyle\setlength{\tabcolsep}{3pt}
  \begin{tabular}{@{}lNNNNNNNl@{}}
    \toprule
     & \multicolumn{3}{c}{\thead{the embodiment changes the answer}} & \multicolumn{3}{c}{\thead{it does not}} & \multicolumn{2}{c}{\thead{changes}} \\[-2pt]
    \cmidrule(lr){2-4}\cmidrule(lr){5-7}\cmidrule(l){8-9}
    \thead{Model} & \thead{both right} & \thead{changed} & \thead{reversed} & \thead{both right} & \thead{changed} & \thead{reversed} & \thead{gap} & \thead{95\% interval} \\
    \midrule
    GPT-6 Astra \tsub{xhigh} & 83.3 & 83.3 & 0.0 & 66.2 & 24.3 & 4.9 & 59.0 & \tsub{[46.8, 69.5]} \\
    GPT-6.1 Sol \tsub{xhigh} & 80.6 & 81.3 & 0.7 & 67.3 & 20.5 & 2.7 & 60.7 & \tsub{[47.4, 73.0]} \\
    GPT-6 Luna \tsub{xhigh} & 47.2 & 48.6 & 1.4 & 60.5 & 23.2 & 5.7 & 25.4 & \tsub{[16.6, 35.4]} \\
    Claude Fable 5.2 \tsub{xhigh} & 70.1 & 70.1 & 0.0 & 75.9 & 14.3 & 3.5 & 55.8 & \tsub{[44.0, 69.7]} \\
    Claude Opus 5.5 \tsub{xhigh} & 61.8 & 62.5 & 0.7 & 70.0 & 14.3 & 3.2 & 48.2 & \tsub{[37.5, 63.0]} \\
    Claude Sonnet 5.5 \tsub{xhigh} & 61.8 & 63.2 & 1.4 & 64.1 & 17.6 & 3.2 & 45.6 & \tsub{[34.1, 60.1]} \\
    Claude Haiku 5.5 \tsub{xhigh} & 50.7 & 50.7 & 0.0 & 50.8 & 18.1 & 4.1 & 32.6 & \tsub{[21.9, 45.5]} \\
    Gemini 4 Argon \tsub{high} & 66.0 & 66.0 & 0.0 & 80.3 & 12.2 & 2.4 & 53.8 & \tsub{[44.4, 67.6]} \\
    Kimi K3 \tsub{max} & 41.7 & 43.0 & 0.7 & 53.8 & 22.8 & 4.4 & 20.2 & \tsub{[9.2, 33.1]} \\
    Qwen3.8-27B & 39.6 & 41.7 & 2.1 & 48.4 & 31.9 & 5.4 & 9.8 & \tsub{[\textendash1.3, 22.9]} \\
    Qwen3.8 Flash Next \tsub{max} & 47.9 & 51.4 & 3.5 & 47.3 & 31.6 & 6.5 & 19.8 & \tsub{[10.8, 33.8]} \\
    Qwen3.6-35B-A3B & 47.2 & 50.0 & 2.8 & 36.5 & 36.2 & 6.2 & 13.8 & \tsub{[4.7, 24.4]} \\
    Qwen3-VL-235B-A22B & 27.8 & 28.5 & 0.7 & 48.9 & 23.2 & 1.1 & 5.2 & \tsub{[\textendash4.3, 14.2]} \\
    DeepSeek V4.1 Flash \tsub{max} & 46.5 & 48.6 & 2.1 & 55.9 & 23.8 & 5.9 & 24.8 & \tsub{[14.6, 36.5]} \\
    Nemotron 3.5 Super VL & 38.2 & 41.0 & 2.8 & 41.6 & 24.3 & 7.0 & 16.6 & \tsub{[3.4, 35.0]} \\
    Cosmos3 Super \tsub{adaptive} & 22.9 & 22.9 & 0.0 & 52.7 & 14.9 & 4.1 & 8.1 & \tsub{[\textendash0.7, 19.5]} \\
    \bottomrule
  \end{tabular}\par}
  \caption[The embodiment pairs of Judge a path, verdict by verdict.]{\textbf{The embodiment pairs of Judge a path, verdict by verdict.} The 514 pairs of real footage that ask about one path on one frame for each robot, 144 of them with an answer that differs between the embodiments. Both right: both verdicts match the key; changed: the two verdicts differ; reversed: the path is called legal for the wheeled robot but not for the quadruped, which the nested masks never allow. Gap: changed where the embodiment changes the answer less changed where it does not, in points, with its 95\% interval from 2,000 resamples of walks. A pair with an unparseable reply counts as not both right, and is left out of changed and reversed.}
  \label{tab:checks-body}
  \floattrim{tab:checks-body}
\end{table*}
}]
\section{Additional Results}
\label{sec:suppl-detail}

\subsection{\qname{now}: Drawing and Judging Paths}
\label{sec:suppl-detail-now}

\begin{table*}[t]
  \centering
  {\tabstyle\setlength{\tabcolsep}{3pt}
  \begin{tabular}{@{}lrNNNlrNNNl@{}}
    \toprule
     & \multicolumn{5}{c}{\thead{real footage (EgoWalk)}} & \multicolumn{5}{c}{\thead{simulation}} \\[-2pt]
    \cmidrule(lr){2-6}\cmidrule(l){7-11}
    \thead{Model} & \thead{wrong} & \thead{ahead} & \thead{random} & \thead{excess} & \thead{interval} & \thead{wrong} & \thead{ahead} & \thead{random} & \thead{excess} & \thead{interval} \\
    \midrule
    GPT-6 Astra \tsub{xhigh} & 68 & 47.1 & 40.0 & 7.0 & \tsub{[\textendash5.5, 20.2]} & 13 & 69.2 & 36.2 & 33.1 & \tsub{[4.7, 59.4]} \\
    GPT-6.1 Sol \tsub{xhigh} & 97 & 47.4 & 40.1 & 7.4 & \tsub{[\textendash3.0, 17.3]} & 13 & 92.3 & 40.9 & 51.4 & \tsub{[31.0, 65.8]} \\
    GPT-6 Luna \tsub{xhigh} & 197 & 64.0 & 41.9 & 22.0 & \tsub{[15.7, 27.6]} & 93 & 47.3 & 36.5 & 10.8 & \tsub{[0.1, 20.6]} \\
    Claude Fable 5.2 \tsub{xhigh} & 75 & 52.0 & 40.8 & 11.2 & \tsub{[0.3, 22.8]} & 8 & 87.5 & 34.8 & 52.7 & \tsub{[25.0, 71.0]} \\
    Claude Opus 5.5 \tsub{xhigh} & 115 & 46.1 & 41.1 & 5.0 & \tsub{[\textendash4.3, 14.6]} & 18 & 50.0 & 34.6 & 15.4 & \tsub{[\textendash6.9, 37.9]} \\
    Claude Sonnet 5.5 \tsub{xhigh} & 152 & 50.7 & 41.0 & 9.7 & \tsub{[1.3, 17.7]} & 34 & 61.8 & 39.2 & 22.6 & \tsub{[5.6, 38.6]} \\
    Claude Haiku 5.5 \tsub{xhigh} & 159 & 45.9 & 41.2 & 4.7 & \tsub{[\textendash1.6, 11.0]} & 70 & 51.4 & 36.4 & 15.1 & \tsub{[3.4, 27.0]} \\
    Gemini 4 Argon \tsub{high} & 79 & 49.4 & 40.1 & 9.2 & \tsub{[\textendash3.7, 22.6]} & 11 & 27.3 & 35.2 & \textendash7.9 & \tsub{[\textendash35.3, 23.3]} \\
    Kimi K3 \tsub{max} & 142 & 64.1 & 41.1 & 23.0 & \tsub{[16.4, 29.4]} & 60 & 50.0 & 37.8 & 12.3 & \tsub{[\textendash0.1, 24.6]} \\
    Qwen3.8-27B & 157 & 51.6 & 42.1 & 9.5 & \tsub{[2.4, 16.9]} & 56 & 51.8 & 36.7 & 15.1 & \tsub{[1.5, 27.7]} \\
    Qwen3.8 Flash Next \tsub{max} & 165 & 57.0 & 42.2 & 14.7 & \tsub{[7.8, 20.9]} & 65 & 46.2 & 36.4 & 9.8 & \tsub{[\textendash2.3, 21.2]} \\
    Qwen3.6-35B-A3B & 201 & 65.2 & 41.7 & 23.4 & \tsub{[15.2, 31.1]} & 95 & 61.1 & 38.6 & 22.5 & \tsub{[12.6, 31.6]} \\
    Qwen3-VL-235B-A22B & 211 & 55.5 & 40.8 & 14.7 & \tsub{[6.8, 20.8]} & 130 & 54.6 & 37.7 & 16.9 & \tsub{[8.6, 25.5]} \\
    DeepSeek V4.1 Flash \tsub{max} & 172 & 58.1 & 41.5 & 16.6 & \tsub{[10.2, 23.7]} & 89 & 50.6 & 37.8 & 12.8 & \tsub{[1.5, 23.4]} \\
    Nemotron 3.5 Super VL & 203 & 61.1 & 42.1 & 19.0 & \tsub{[12.5, 25.4]} & 101 & 52.5 & 37.7 & 14.8 & \tsub{[4.8, 24.7]} \\
    Cosmos3 Super \tsub{adaptive} & 215 & 45.1 & 42.1 & 3.0 & \tsub{[\textendash2.5, 8.7]} & 128 & 39.8 & 37.9 & 2.0 & \tsub{[\textendash5.9, 10.4]} \\
    \bottomrule
  \end{tabular}\par}
  \caption[Where wrong answers go on Frontier to the goal.]{\textbf{Where wrong answers go on Frontier to the goal.} Only the questions whose right frontier is not the one straight ahead (its midpoint nearest the frame's centre column) and that have at least three candidates: 334 on EgoWalk and 232 in the simulated set. Wrong: a model's wrong answers on them; ahead: the share of those that name the frontier straight ahead; random: the share a wrong pick drawn at random from the other candidates would; excess: the difference, in points, with its 95\% interval from 2,000 resamples of walks. An unparseable reply is left out of the choices.}
  \label{tab:checks-goal}
  \floattrim{tab:checks-goal}
\end{table*}

\paragraph{A kerb on the path.}
On the \nb{now-kerb-n} \emph{Judge a path} questions whose path crosses a kerb that stops the wheeled robot, every model except \nb{now-kerb-named-exc-names} rejects the path on \nb{now-kerb-named-reject-lo} to \nb{now-kerb-named-reject-hi} of the answers whose explanations place the kerb on the path.
When a model wrongly accepts such a path, its explanation places the kerb on it at most \nb{now-kerb-accept-named-max} of the time.

\paragraph{Hidden legal paths are rejected more often.}
Every model accepts a legal path less often when a stretch of it is hidden, by \nb{now-hidden-gap-lo} to \nb{now-hidden-gap-hi} points (\cref{fig:findings}b).

\paragraph{The embodiment pairs, verdict by verdict.}
\Cref{tab:checks-body} breaks the embodiment pairs of \cref{fig:findings}a down by both verdicts.
Where the embodiment changes the answer, the models get both verdicts right on \nb{chk-body-both-lo} to \nb{chk-body-both-hi} of the pairs.
A changed verdict almost always changes the right way: for any model, at most \nb{chk-body-rev-max} of these pairs call the path legal for the wheeled robot but not for the quadruped, which the nested masks never allow.
For \nb{chk-body-sure-n} models, the gap in changed verdicts between the two kinds of pair has a \nb{ci-level} interval above zero; for \nb{chk-body-unsure-names} it reaches zero.

\subsection{\qname{next}: Frontiers and the Goal}
\label{sec:suppl-detail-next}

\begin{table*}[t]
  \centering
  {\tabstyle\setlength{\tabcolsep}{2.5pt}
  \begin{tabular}{@{}lNNNNNNNNNN@{}}
    \toprule
     & \multicolumn{5}{c}{\thead{Which step}} & \multicolumn{5}{c}{\thead{Left the plan?}} \\[-2pt]
    \cmidrule(lr){2-6}\cmidrule(l){7-11}
     & \multicolumn{3}{c}{\thead{accuracy, asked}} & & & \multicolumn{4}{c}{\thead{the walk has left the plan}} & \thead{it has not} \\[-2pt]
    \cmidrule(lr){2-4}\cmidrule(lr){7-10}\cmidrule(l){11-11}
    \thead{Model} & \thead{before a turn} & \thead{midway} & \thead{after a turn} & \thead{later} & \thead{last step} & \thead{says left} & \thead{right step} & \thead{earlier} & \thead{later} & \thead{says on plan} \\
    \midrule
    GPT-6 Astra \tsub{xhigh} & 91.5 & 92.4 & 99.5 & 6.4 & 3.2 & 84.8 & 77.8 & 5.3 & 1.6 & 93.6 \\
    GPT-6.1 Sol \tsub{xhigh} & 84.8 & 89.5 & 97.6 & 10.4 & 7.3 & 83.7 & 75.8 & 5.2 & 2.7 & 92.0 \\
    GPT-6 Luna \tsub{xhigh} & 25.4 & 55.6 & 73.6 & 51.2 & 49.4 & 37.8 & 26.7 & 5.2 & 5.9 & 76.8 \\
    Claude Fable 5.2 \tsub{xhigh} & 90.1 & 88.8 & 99.1 & 8.5 & 5.9 & 78.6 & 72.4 & 5.9 & 0.4 & 94.8 \\
    Claude Opus 5.5 \tsub{xhigh} & 64.8 & 74.9 & 89.6 & 25.6 & 17.9 & 75.8 & 68.8 & 6.0 & 1.1 & 86.4 \\
    Claude Sonnet 5.5 \tsub{xhigh} & 47.6 & 55.6 & 76.9 & 42.6 & 35.1 & 57.3 & 48.5 & 5.9 & 2.9 & 87.2 \\
    Claude Haiku 5.5 \tsub{xhigh} & 30.1 & 40.3 & 67.0 & 56.7 & 53.1 & 22.8 & 15.9 & 3.7 & 3.2 & 87.2 \\
    Gemini 4 Argon \tsub{high} & 88.5 & 87.6 & 95.8 & 9.5 & 6.6 & 84.5 & 74.4 & 7.3 & 2.8 & 84.4 \\
    Kimi K3 \tsub{max} & 22.3 & 41.5 & 71.2 & 58.5 & 56.1 & 40.7 & 27.6 & 5.5 & 7.6 & 64.4 \\
    Qwen3.8-27B & 43.9 & 56.1 & 81.6 & 42.0 & 39.8 & 53.9 & 41.5 & 8.9 & 3.5 & 69.6 \\
    Qwen3.8 Flash Next \tsub{max} & 48.5 & 59.4 & 77.8 & 39.4 & 36.9 & 65.6 & 44.7 & 17.5 & 3.3 & 57.6 \\
    Qwen3.6-35B-A3B & 26.2 & 37.2 & 64.2 & 58.5 & 61.2 & 63.2 & 22.6 & 19.0 & 21.6 & 41.6 \\
    Qwen3-VL-235B-A22B & 12.1 & 32.9 & 53.8 & 60.2 & 62.2 & 29.1 & 12.6 & 11.2 & 5.3 & 66.4 \\
    DeepSeek V4.1 Flash \tsub{max} & 27.3 & 47.0 & 67.5 & 53.9 & 54.1 & 74.0 & 41.4 & 23.2 & 9.3 & 50.0 \\
    Nemotron 3.5 Super VL & 28.5 & 37.7 & 56.6 & 57.7 & 58.4 & 75.0 & 26.6 & 29.2 & 19.2 & 27.6 \\
    Cosmos3 Super \tsub{adaptive} & 16.1 & 29.6 & 51.9 & 66.1 & 70.1 & 49.4 & 17.8 & 20.0 & 11.6 & 49.2 \\
    \bottomrule
  \end{tabular}\par}
  \caption[Where the walk is put on its plan, answer by answer.]{\textbf{Where the walk is put on its plan, answer by answer.} Real footage. Which step: accuracy on the questions asked just before a turn (355), midway in a step (419), and just after a turn (212); later, among replies that name a step of the plan, the percentage naming a later step than the one under way (\cref{sec:results-sofar} counts wrong answers only); last step, among these replies when the walk is not on its last step, the percentage naming the last step. The walk is on its last step in 21.3\% of all questions. Left the plan?: on the plans the walk has left, how often a model says it has left, at the right step, at an earlier or a later one; on the plans it still follows, how often it says the walk is on its plan.}
  \label{tab:checks-sofar}
  \floattrim{tab:checks-sofar}
\end{table*}

People's frontiers match the annotators' with a mean F1 of \nb{human-open}, against \nb{human-open-best} for the best model on the same questions (\cref{tab:human}).

\paragraph{The way straight ahead, choice by choice.}
On \emph{Frontier to the goal}, \cref{tab:checks-goal} counts where the wrong answers go when the right frontier is not straight ahead and there are at least three candidates, on \nb{central-n} EgoWalk questions.
For \nb{central-sure-n} of the \nb{roster-ran-n} models, the frontier straight ahead takes \nb{central-sure-lo} to \nb{central-sure-hi} points more of their wrong answers than a wrong pick at random would, with \nb{ci-level} intervals above zero: \nb{central-sure-names}.
For \nb{central-rest-names}, the interval reaches zero.

\subsection{\qname{sofar}: Keeping to the Plan}
\label{sec:suppl-detail-sofar}

\begin{table}
  \centering
  {\tabstyle\setlength{\tabcolsep}{2.4pt}
  \begin{tabular}{@{}lNNN@{}}
    \toprule
    \thead{Model} & \thead{edited} & \thead{kept} & \thead{gap} \\
    \midrule
    GPT-6 Astra \tsub{xhigh} & 79.1 & 4.3 & \svbest{sofar}{40}{74.8} \\
    GPT-6.1 Sol \tsub{xhigh} & 77.6 & 5.5 & \sv{sofar}{39}{72.0} \\
    GPT-6 Luna \tsub{xhigh} & 35.4 & 19.3 & \sv{sofar}{13}{16.1} \\
    Claude Fable 5.2 \tsub{xhigh} & 75.6 & 1.2 & \sv{sofar}{40}{74.4} \\
    Claude Opus 5.5 \tsub{xhigh} & 77.2 & 8.3 & \sv{sofar}{37}{68.9} \\
    Claude Sonnet 5.5 \tsub{xhigh} & 55.9 & 3.5 & \sv{sofar}{30}{52.4} \\
    Claude Haiku 5.5 \tsub{xhigh} & 24.4 & 9.1 & \sv{sofar}{13}{15.4} \\
    Gemini 4 Argon \tsub{high} & 83.9 & 14.2 & \sv{sofar}{38}{69.7} \\
    Kimi K3 \tsub{max} & 45.2 & 28.0 & \sv{sofar}{14}{17.2} \\
    Qwen3.8-27B & 55.1 & 20.9 & \sv{sofar}{22}{34.3} \\
    Qwen3.8 Flash Next \tsub{max} & 67.3 & 31.9 & \sv{sofar}{22}{35.4} \\
    Qwen3.6-35B-A3B & 55.9 & 57.5 & \svlow{\textendash1.6} \\
    Qwen3-VL-235B-A22B & 32.7 & 21.7 & \sv{sofar}{11}{11.0} \\
    DeepSeek V4.1 Flash \tsub{max} & 74.8 & 54.7 & \sv{sofar}{15}{20.1} \\
    Nemotron 3.5 Super VL & 73.6 & 74.4 & \svlow{\textendash0.8} \\
    Cosmos3 Super \tsub{adaptive} & 50.8 & 40.2 & \sv{sofar}{11}{10.6} \\
    \bottomrule
  \end{tabular}\par}
  \caption[Left the plan? on one walk, with its plan kept and with one step edited.]{\textbf{Left the plan? on one walk, with its plan kept and with one step edited.} The same frames for both plans (254 pairs, on 118 kept plans); percent of pairs where the model says the walk left the plan. Gap: edited less kept; a model that ignores the edit, or a fixed reply, scores 0.}
  \label{tab:pairs}
  \floattrim{tab:pairs}
\end{table}

\begin{table*}[t]
  \centering
  {\tabstyle\setlength{\tabcolsep}{3pt}
  \begin{tabular}{@{}lrrrrrrrrrr@{}}
    \toprule
    \thead{Model} & \thead{Sim} & \thead{Real} & \thead{Drop} & \thead{95\% CI} & \thead{Failed} & \theadii{Crosses}{an edge} & \theadii{Leaves}{ground} & \theadii{Wrong}{reach} & \theadii{Hidden}{mislabelled} & \thead{Other} \\
    \midrule
    GPT-6 Astra \tsub{xhigh} & 91.3 & 59.0 & 32.3 & \tsub{[15.4, 46.6]} & 50 & 22\% & 36\% & 34\% & 8\% & 0\% \\
    GPT-6.1 Sol \tsub{xhigh} & 89.1 & 61.5 & 27.7 & \tsub{[10.1, 41.7]} & 47 & 32\% & 38\% & 21\% & 9\% & 0\% \\
    GPT-6 Luna \tsub{xhigh} & 82.6 & 34.4 & 48.2 & \tsub{[32.1, 62.6]} & 80 & 15\% & 60\% & 14\% & 11\% & 0\% \\
    Claude Fable 5.2 \tsub{xhigh} & 91.3 & 60.7 & 30.6 & \tsub{[14.7, 45.0]} & 48 & 29\% & 33\% & 23\% & 15\% & 0\% \\
    Claude Opus 5.5 \tsub{xhigh} & 89.1 & 51.6 & 37.5 & \tsub{[20.9, 51.2]} & 59 & 19\% & 54\% & 8\% & 19\% & 0\% \\
    Claude Sonnet 5.5 \tsub{xhigh} & 84.8 & 42.6 & 42.2 & \tsub{[24.4, 56.9]} & 70 & 20\% & 47\% & 11\% & 21\% & 0\% \\
    Claude Haiku 5.5 \tsub{xhigh} & 58.7 & 21.3 & 37.4 & \tsub{[19.6, 53.6]} & 96 & 14\% & 64\% & 10\% & 12\% & 0\% \\
    Gemini 4 Argon \tsub{high} & 87.0 & 60.7 & 26.3 & \tsub{[9.1, 42.5]} & 48 & 17\% & 42\% & 29\% & 12\% & 0\% \\
    Kimi K3 \tsub{max} & 58.7 & 27.9 & 30.8 & \tsub{[11.5, 48.6]} & 88 & 18\% & 68\% & 3\% & 9\% & 1\% \\
    Qwen3.8-27B & 56.5 & 13.9 & 42.6 & \tsub{[26.5, 57.7]} & 105 & 9\% & 55\% & 22\% & 8\% & 7\% \\
    Qwen3.8 Flash Next \tsub{max} & 60.9 & 20.5 & 40.4 & \tsub{[21.7, 56.9]} & 97 & 12\% & 61\% & 12\% & 10\% & 4\% \\
    DeepSeek V4.1 Flash \tsub{max} & 67.4 & 23.0 & 44.4 & \tsub{[26.6, 59.5]} & 94 & 12\% & 74\% & 7\% & 3\% & 3\% \\
    \midrule
    {\tksemibold All 12} & & & & & 882 & 17\% & 56\% & 15\% & 11\% & 2\% \\
    \bottomrule
  \end{tabular}\par}
  \caption[The in-view drop, model by model, and why the real paths fail.]{\textbf{The in-view drop, model by model, and why the real paths fail.} Draw a path for the wheeled robot on real footage, 122 questions with the goal in view that a straight line does not solve, and the simulated set's 46 questions of the same kind, for the models that pass on at least a quarter of these in the simulated set. Sim, real: the percent of legal and marked paths in each setting; drop: the difference, with its 95\% interval from a bootstrap over walks. Failed: the questions a model got wrong (an unparseable reply is wrong); then the percent of them by the evaluator's failure code, the first it finds: crosses an edge that stops the robot; leaves the robot's ground; wrong reach: a reachable goal called out of reach, or the reverse; hidden mislabelled: a hidden stretch marked wrong. Other: an unparseable reply, a path of fewer than two points, or one that misses the start or the goal.}
  \label{tab:inview-fail}
  \floattrim{tab:inview-fail}
\end{table*}

On \emph{Which step}, the walk is on its plan's last step in \nb{step-last-truth} of the real questions, yet \nb{step-last-strong-names} name it in \nb{step-last-strong-lo} to \nb{step-last-strong-hi} of their answers and the other \nb{step-last-rest-n} models in \nb{step-last-rest-lo} to \nb{step-last-rest-hi}.
On paired \emph{Left the plan?} questions with the same frames, \nb{left-strong-names} report a departure \nb{plan-gap-strong-lo} to \nb{plan-gap-strong-hi} points more often for the edited plan than for the kept plan, and \nb{model-second} \nb{plan-gap-second} points; the other models' gaps are at most \nb{plan-gap-rest-max} points (\cref{tab:pairs}).
On edits that reverse a turn, the \nb{strong-n} leading models' explanations name the recorded turn in \nb{sofar-told-strong-lo} to \nb{sofar-told-strong-hi} of cases, compared with \nb{sofar-told-rest-lo} to \nb{sofar-told-rest-hi} for the other models.
For \nb{sofar-told-missed-plan-n} of the \nb{sofar-told-missed-models-n} models that miss at least \nb{sofar-told-missed-min} of these departures, most explanations of a miss state the plan's turn instead.
The kept and edited pairs show two opposite errors.
\nb{left-onroute-names} say the walk has left its plan on fewer than two in five edited plans, so they miss most departures (\cref{fig:case-sofar-compare}), and \nb{left-alarm-names} say so on more than half of the kept plans.
When the \nb{strong-n} leading models answer wrongly on a plan the walk has left, they mostly say the walk is still on it (\nb{left-strong-miss-lo} to \nb{left-strong-miss-hi} of these errors).
On the \nb{left-ba-n} edited plans asked before and after the walk reaches the edit (\cref{tab:edits}), \nb{left-strong-names} say the walk has left on \nb{left-ba-strong-before-lo} to \nb{left-ba-strong-before-hi} of the plans before the edit and on \nb{left-ba-strong-after-lo} to \nb{left-ba-strong-after-hi} after it.

\paragraph{Plan-length comparison.}
We also ask \nb{sofar-longer-sets} moments of \nb{sofar-longer-walks} walks with a longer plan: the same frames and the same step under way, with \nb{sofar-longer-added-lo} to \nb{sofar-longer-added-hi} steps the walk has not yet taken appended.
For each such moment we compare the replies to its shortest and its longest plan, when both are scored, and record whether the longer plan moves the named step later or earlier (\cref{sec:results-sofar}).

\paragraph{Where the steps go wrong.}
On \emph{Which step}, every model is most accurate just after a turn, and all but \nb{chk-step-phase-exc-names} are least accurate just before one (\cref{tab:checks-sofar}).
\nb{model-reference} misses \nb{chk-step-ref-wrong-after} of the \nb{chk-step-after-n} questions asked just after a turn, and its other wrong answers fall about equally before a turn and midway in a step (\nb{chk-step-ref-wrong-before} and \nb{chk-step-ref-wrong-mid}).
Outside \nb{step-last-strong-names}, the models answer \nb{chk-step-rest-before-lo} to \nb{chk-step-rest-before-hi} of the questions asked just before a turn correctly.
No model names an earlier step than the one under way on more than \nb{chk-step-earlier-max} of its answers.
While the walk is not on its last step, these \nb{strong-n} name the last step on \nb{chk-step-lastnl-strong-lo} to \nb{chk-step-lastnl-strong-hi} of the questions, and the other models on \nb{chk-step-lastnl-rest-lo} to \nb{chk-step-lastnl-rest-hi}.
In the simulated set, whose plans are the guide's narration, \nb{step-later-sim-lo} to \nb{step-later-sim-hi} of each model's wrong answers name a later step, against \nb{step-later-sim-chance-lo} to \nb{step-later-sim-chance-hi} for a wrong step drawn at random.

\paragraph{Where a departure is put.}
On \emph{Left the plan?}, \nb{step-last-strong-names} say the walk has left on \nb{chk-left-strong-says-lo} to \nb{chk-left-strong-says-hi} of the plans it has left, and name the right step on \nb{chk-left-strong-right-lo} to \nb{chk-left-strong-right-hi}; an earlier step takes at most \nb{chk-left-strong-early-max} (\cref{tab:checks-sofar}).
The other models name the right step on \nb{chk-left-rest-right-lo} to \nb{chk-left-rest-right-hi} of these plans.
A model's score averages the share of the plans left that it places at the right step with the share of the plans still followed that it calls followed.

\subsection{Real vs.\ Simulated Evaluation}
\label{sec:suppl-detail-sim}

\begin{figure*}[t]
  \centering
  \includegraphics[width=\textwidth]{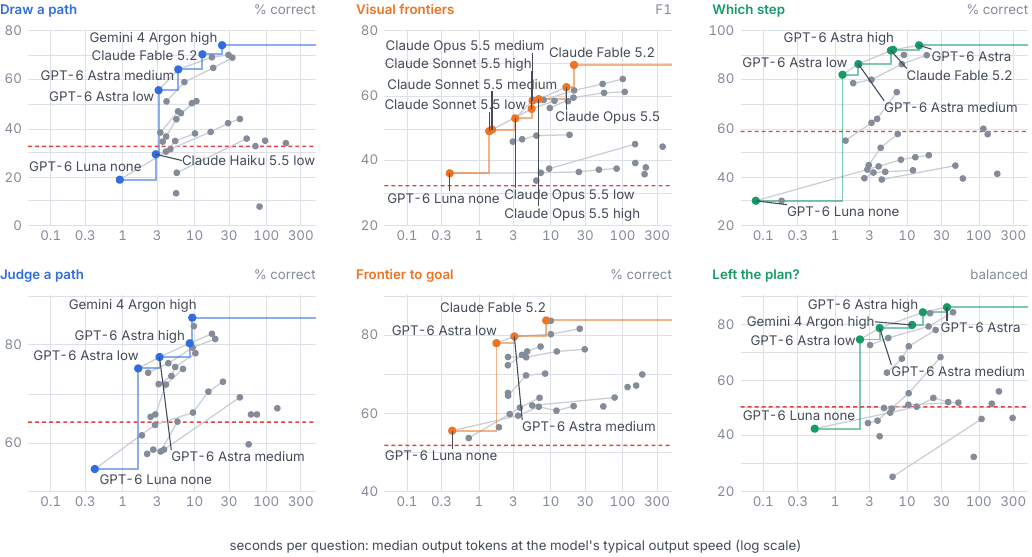}
  \caption{\textbf{Score against the time an answer takes to write.} Each dot is one variant on real footage, its score (each panel on its own scale) against the median output tokens per question at the model's typical output speed (speeds in \cref{tab:cost}); the staircase is the task's Pareto frontier, grey lines join one model's efforts, a label without an effort is xhigh, and the dashed red line is the floor.}
  \label{fig:pareto-time}
\end{figure*}

\begin{table*}[t]
  \centering
  {\tabstyle\setlength{\tabcolsep}{3pt}
  \begin{tabular}{@{}lNNNNNNNNN@{}}
    \toprule
    \thead{Variant} & \thead{\$ in} & \thead{\$ out} & \thead{tok/s} & \thead{Draw a path} & \thead{Judge a path} & \thead{Visual frontiers} & \thead{Frontier to goal} & \thead{Which step} & \thead{Left the plan?} \\ \\
    \midrule
    GPT-6 Astra \tsub{xhigh} & 10 & 50 & 61.2 & 1,878 & 1,105 & 6,349 & 1,600 & 930 & 2,274 \\
    GPT-6.1 Sol \tsub{xhigh} & 2 & 10 & 52.6 & 1,826 & 1,056 & 5,807 & 1,612 & 1,022 & 2,376 \\
    GPT-6 Luna \tsub{xhigh} & 0.1 & 0.5 & 123.0 & 5,438 & 3,157 & 10,467 & 2,641 & 2,552 & 4,753 \\
    Claude Fable 5.2 \tsub{xhigh} & 8 & 40 & 102.5 & 1,364 & 1,037 & 2,232 & 914 & 632 & 2,217 \\
    Claude Opus 5.5 \tsub{xhigh} & 4 & 20 & 84.0 & 922 & 893 & 1,430 & 626 & 624 & 2,169 \\
    Claude Sonnet 5.5 \tsub{xhigh} & 2 & 10 & 112.0 & 1,064 & 799 & 1,303 & 965 & 858 & 3,378 \\
    Claude Haiku 5.5 \tsub{xhigh} & 0.1 & 0.5 & 196.0 & 2,055 & 1,174 & 3,697 & 1,414 & 2,450 & 10,502 \\
    Gemini 4 Argon \tsub{high} & 2 & 10 & 82.4 & 2,059 & 792 & 1,481 & 854 & 769 & 1,002 \\
    Kimi K3 \tsub{max} & 3 & 15 & 42.0 & 8,100 & 6,159 & 15,623 & 8,140 & 7,828 & 12,774 \\
    Qwen3.8-27B & 0.5 & 3 & 45.0 & 4,474 & 3,434 & 9,751 & 7,168 & 6,154 & 8,828 \\
    Qwen3.8 Flash Next \tsub{max} & 0.15 & 0.47 & 55.2 & 4,012 & 3,480 & 11,508 & 6,674 & 6,582 & 8,602 \\
    Qwen3.6-35B-A3B & 0.38 & 2.25 & 134.5 & 11,152 & 7,872 & 20,840 & 7,482 & 8,311 & 11,777 \\
    Qwen3-VL-235B-A22B & 0.21 & 1.39 & 37.7 & 216 & 72 & 245 & 74 & 7 & 162 \\
    DeepSeek V4.1 Flash \tsub{max} & 0.3 & 1.2 & 238.3 & 13,077 & 10,507 & 36,662 & 19,038 & 11,588 & 26,819 \\
    Nemotron 3.5 Super VL & \nr & \nr & \nr & 2,726 & 2,396 & 19,490 & 2,475 & 3,390 & 4,107 \\
    Cosmos3 Super \tsub{adaptive} & \nr & \nr & \nr & 174 & 70 & 156 & 467 & 7 & 586 \\
    \bottomrule
  \end{tabular}\par}
  \caption[What an answer costs: prices, output speed, and output tokens per question.]{\textbf{What an answer costs: prices, output speed, and output tokens per question.} List prices in dollars per million tokens; median output speed measured by Artificial Analysis at the stated effort (retrieved 2026-10-20). Tokens: the median output tokens per question on real footage, reasoning included; tokenizers differ between providers. --: no public price or speed. Mean dollar cost uses each reply's input and output tokens at the listed prices. Estimated writing time divides the median output-token count by the listed output speed (\cref{fig:pareto-time}).}
  \label{tab:cost}
  \floattrim{tab:cost}
\end{table*}

\begin{table}
  \centering
  {\tabstyle\setlength{\tabcolsep}{3pt}
  \begin{tabular}{@{}lNNrNNN@{}}
    \toprule
    \thead{Task} & \thead{\textit{n}} & \thead{$\tau_b$} & \thead{95\% CI} & \thead{\textit{r}} & \thead{MMRV} & \thead{spread} \\
    \midrule
    Draw a path & \tsub{16} & .82 & \tsub{[.61, .96]} & .96 & 3.1 & \tsub{66.1} \\
    Judge a path & \tsub{16} & .71 & \tsub{[.39, .93]} & .94 & 4.2 & \tsub{27.8} \\
    Frontiers, EgoWalk & \tsub{16} & .57 & \tsub{[.20, .85]} & .85 & 8.8 & \tsub{39.2} \\
    Frontiers, GrandTour & \tsub{16} & .47 & \tsub{[.04, .77]} & .76 & 13.2 & \tsub{47.3} \\
    Frontier to the goal & \tsub{16} & .93 & \tsub{[.81, 1.00]} & .97 & 0.5 & \tsub{35.3} \\
    Which step & \tsub{16} & .82 & \tsub{[.61, .96]} & .93 & 7.1 & \tsub{64.1} \\
    Left the plan? & \tsub{16} & .82 & \tsub{[.62, .96]} & .96 & 3.3 & \tsub{58.6} \\
    \bottomrule
  \end{tabular}\par}
  \caption[How well simulation ranks the sixteen models.]{\textbf{How well simulation ranks the sixteen models.} The models of \cref{tab:main}, one variant each: Kendall $\tau_b$, with a bootstrap interval that resamples the models, not the questions; Pearson \textit{r}; MMRV~\cite{li2024simpler}: each model's worst mis-ordering, weighted by the real score gap and averaged, at most the spread of real scores; both in points.}
  \label{tab:simreal}
  \floattrim{tab:simreal}
\end{table}

Over the \nb{tau-roster-n} models of \cref{tab:main}, one variant each, Kendall's $\tau_b$ between the two settings is \nb{tau-roster-lo} to \nb{tau-roster-hi} on every task but \emph{Find the visual frontiers}, where it is \nb{tau-roster-open-ew} on EgoWalk and \nb{tau-roster-open-gt} on GrandTour (\cref{tab:simreal}).
On the \emph{Draw a path} questions of \cref{sec:results-sim} (the wheeled robot, the goal in view, a straight line failing), the \nb{inview-drawn-n} models of \cref{tab:inview-fail} drop \nb{inview-drop-lo} to \nb{inview-drop-hi} points, \nb{model-reference} from \nb{inview-ref-sim} to \nb{inview-ref-real}, and for each of them the \nb{ci-level} interval of the drop lies above \nb{inview-ci-lo} points.
It does not show in \cref{tab:main}, which pools embodiments and classes, because the two settings mix them in different proportions.
People answered \nb{human-inview-n-twin} simulated and \nb{human-inview-n-real} real questions of this kind: they drop \nb{human-inview-drop} points, from \nb{human-inview-twin} to \nb{human-inview-real}, and \nb{model-reference} drops \nb{human-inview-ref-drop} on the same questions, from \nb{human-inview-ref-twin} to \nb{human-inview-ref-real}.

\paragraph{Overall score differences.}
Every model scores higher in the simulated set on \emph{Frontier to the goal}, and lower on \emph{Which step} (\cref{tab:main}).
On \emph{Judge a path}, \nb{sim-accept-illegal-sim-n} models accept at least four in five illegal paths in the simulated set; none does on real footage.
The illegal paths of \emph{Judge a path} are built differently in the two settings: on real footage people drew them, and in the simulated set one waypoint of the shortest path is pushed off the floor.

\Cref{tab:inview-fail} gives, model by model, both settings' in-view scores and why the real paths fail.

\paragraph{Behind an occluder.}
On \emph{Draw a path} questions for the wheeled robot whose goal is behind an occluder and that a straight line does not solve, only \nb{occl-pass-names} draw a legal and marked path on more than a quarter of the questions in either setting; the other \nb{occl-rest-n} score at most \nb{occl-rest-max} in both.
On the human subset's \nb{human-occl-n} questions with the goal behind an occluder, people score \nb{human-occl-real} and \nb{model-reference} scores \nb{human-occl-ref-real}.

\subsection{Inference Time and Cost}
\label{sec:suppl-cost}

\Cref{fig:pareto-time} plots each variant's score on real footage against how long an answer takes to write, from typical output speeds (\cref{tab:cost}).
On each task, the fastest variant within \nb{pareto-near-pts} points of the best score takes \nb{pareto-fast-s-lo} to \nb{pareto-fast-s-hi}~s.
At the effort in \cref{tab:main}, \nb{model-reference} costs \nb{cost-ref-usd-lo} to \nb{cost-ref-usd-hi} per question at list prices, and takes an estimated \nb{cost-ref-s-lo} to \nb{cost-ref-s-hi}~s to write an answer.
At medium effort it loses \nb{cost-med-gap-lo} to \nb{cost-med-gap-hi} points on each task and writes its answers \nb{cost-med-fast-lo} to \nb{cost-med-fast-hi} times faster.
We estimate these times from the median number of output tokens and each model's typical output speed, so they leave out reading the images and the network.

\subsection{Full Tables}
\label{sec:suppl-detail-tables}

\Cref{tab:variants} scores every variant on every task, and \cref{tab:detail} divides each path and frontier task by source, subset, and class (the Past tasks use EgoWalk alone).

\begin{table}
  \centering
  {\tabstyle\setlength{\tabcolsep}{2.5pt}
  \begin{tabular}{@{}lNNNNNN@{}}
    \toprule
     & \multicolumn{3}{c}{\thead{Real footage}} & \multicolumn{3}{c}{\thead{Simulated set}} \\[-2pt]
    \cmidrule(lr){2-4}\cmidrule(l){5-7}
    \thead{Task} & \thead{Floor} & \thead{Pipeline} & \thead{Best} & \thead{Floor} & \thead{Pipeline} & \thead{Best} \\
    \midrule
    \qcol{now}{Draw a path} & \fl{32.2}{} & 47.9 & 73.6 & \fl{4.8}{} & 18.1 & 62.0 \\
    \qcol{now}{Judge a path} & \fl{64.0}{} & 47.3 & 85.4 & \fl{50.0}{} & 51.3 & 91.7 \\
    \qcol{next}{Visual frontiers} & \fl{32.1}{} & 27.8 & 69.2 & \fl{43.3}{} & 60.7 & 64.2 \\
    \qcol{next}{Frontier to goal} & \fl{51.6}{} & 52.2 & 83.6 & \fl{55.0}{} & 73.4 & 96.6 \\
    \bottomrule
  \end{tabular}\par}
  \caption[A geometric pipeline without a VLM, against the floor and the best model.]{\textbf{A geometric pipeline without a VLM, against the floor and the best model.} Each task scored as in \cref{tab:main}. Pipeline: the geometric pipeline of \cref{sec:suppl-geometric}; best: the best of the sixteen models. The pipeline cannot read a plan, so it answers no question about the walk so far.}
  \label{tab:geometric}
  \floattrim{tab:geometric}
\end{table}

\begin{table*}[t]
  \centering
  {\tabstyle\setlength{\tabcolsep}{2pt}
  \begin{tabular}{@{}lVV!{\color{white}\vrule width 5pt}VV!{\color{white}\vrule width 5pt}VV!{\color{white}\vrule width 5pt}VV!{\color{white}\vrule width 5pt}VV!{\color{white}\vrule width 5pt}VV@{}}
    \toprule
     & \multicolumn{4}{c}{\qlabel{now}{Present}} & \multicolumn{4}{c}{\qlabel{next}{Future}} & \multicolumn{4}{c}{\qlabel{sofar}{Past}} \\[-5pt]
     & \multicolumn{4}{@{\hspace{4pt}}c@{\hspace{4pt}}}{\qline{now}} & \multicolumn{4}{@{\hspace{4pt}}c@{\hspace{4pt}}}{\qline{next}} & \multicolumn{4}{@{\hspace{4pt}}c@{\hspace{4pt}}}{\qline{sofar}} \\[-1pt]
    \thead{Variant} & \multicolumn{2}{c}{\thead{Draw a path}} & \multicolumn{2}{c}{\thead{Judge a path}} & \multicolumn{2}{c}{\thead{Visual frontiers}} & \multicolumn{2}{c}{\thead{Frontier to goal}} & \multicolumn{2}{c}{\thead{Which step}} & \multicolumn{2}{c}{\thead{Left the plan?}} \\[-2pt]
     & \multicolumn{1}{r}{\tunit{real}} & \multicolumn{1}{r}{\tunit{sim}} & \multicolumn{1}{r}{\tunit{real}} & \multicolumn{1}{r}{\tunit{sim}} & \multicolumn{1}{r}{\tunit{real}} & \multicolumn{1}{r}{\tunit{sim}} & \multicolumn{1}{r}{\tunit{real}} & \multicolumn{1}{r}{\tunit{sim}} & \multicolumn{1}{r}{\tunit{real}} & \multicolumn{1}{r}{\tunit{sim}} & \multicolumn{1}{r}{\tunit{real}} & \multicolumn{1}{r}{\tunit{sim}} \\
    \midrule
    \tsub{Blind floor} & \fl{32.2}{} & \fl{4.8}{} & \fl{64.0}{} & \fl{50.0}{} & \fl{32.1}{} & \fl{43.3}{} & \fl{51.6}{} & \fl{55.0}{} & \fl{58.3}{} & \fl{39.7}{} & \fl{50.0}{} & \fl{50.0}{} \\[1pt]
    GPT-6 Astra \tsub{low} & \sv{now}{25}{55.2} & \sv{now}{32}{49.1} & \sv{now}{23}{75.0} & \sv{now}{35}{85.6} & \sv{next}{30}{58.4} & \sv{next}{30}{58.2} & \sv{next}{34}{77.8} & \sv{next}{37}{92.5} & \sv{sofar}{28}{81.5} & \sv{sofar}{16}{51.7} & \sv{sofar}{29}{74.2} & \sv{sofar}{35}{74.2} \\
    GPT-6 Astra \tsub{medium} & \sv{now}{32}{63.7} & \sv{now}{36}{56.1} & \sv{now}{27}{77.4} & \sv{now}{38}{89.1} & \sv{next}{33}{61.3} & \sv{next}{35}{61.2} & \sv{next}{36}{79.5} & \sv{next}{39}{95.0} & \sv{sofar}{33}{85.9} & \sv{sofar}{19}{54.9} & \sv{sofar}{33}{78.2} & \sv{sofar}{38}{76.6} \\
    GPT-6 Astra \tsub{high} & \sv{now}{36}{68.7} & \sv{now}{38}{59.4} & \sv{now}{32}{80.2} & \sv{now}{39}{90.4} & \sv{next}{35}{63.3} & \sv{next}{38}{62.9} & \sv{next}{36}{80.0} & \sv{next}{39}{95.6} & \sv{sofar}{38}{91.8} & \sv{sofar}{22}{57.9} & \sv{sofar}{38}{83.9} & \sv{sofar}{37}{75.7} \\
    GPT-6 Astra \tsub{xhigh} & \sv{now}{37}{69.7} & \svbest{now}{40}{62.0} & \sv{now}{35}{82.1} & \sv{now}{39}{90.0} & \sv{next}{36}{64.9} & \svbest{next}{40}{64.2} & \sv{next}{38}{81.4} & \svbest{next}{40}{96.6} & \svbest{sofar}{40}{93.6} & \sv{sofar}{23}{60.0} & \svbest{sofar}{40}{85.7} & \sv{sofar}{38}{76.9} \\
    \addlinespace[1.5pt]
    GPT-6.1 Sol \tsub{low} & \sv{now}{21}{50.6} & \sv{now}{29}{44.3} & \sv{now}{22}{74.1} & \sv{now}{28}{77.3} & \sv{next}{28}{56.0} & \sv{next}{27}{56.1} & \sv{next}{30}{74.2} & \sv{next}{35}{90.8} & \sv{sofar}{25}{78.1} & \sv{sofar}{15}{50.7} & \sv{sofar}{27}{72.2} & \sv{sofar}{33}{72.2} \\
    GPT-6.1 Sol \tsub{medium} & \sv{now}{28}{58.5} & \sv{now}{35}{53.0} & \sv{now}{25}{76.1} & \sv{now}{36}{86.2} & \sv{next}{31}{59.1} & \sv{next}{31}{58.8} & \sv{next}{30}{74.1} & \sv{next}{37}{92.8} & \sv{sofar}{26}{79.5} & \sv{sofar}{18}{53.4} & \sv{sofar}{30}{74.7} & \sv{sofar}{35}{74.4} \\
    GPT-6.1 Sol \tsub{high} & \sv{now}{32}{64.4} & \sv{now}{38}{58.5} & \sv{now}{30}{79.3} & \sv{now}{38}{88.6} & \sv{next}{32}{60.6} & \sv{next}{32}{59.4} & \sv{next}{32}{75.6} & \sv{next}{38}{94.4} & \sv{sofar}{33}{85.9} & \sv{sofar}{19}{54.7} & \sv{sofar}{33}{78.8} & \sv{sofar}{33}{72.3} \\
    GPT-6.1 Sol \tsub{xhigh} & \sv{now}{36}{68.6} & \sv{now}{39}{60.4} & \sv{now}{33}{81.0} & \sv{now}{37}{87.6} & \sv{next}{32}{60.9} & \sv{next}{33}{59.8} & \sv{next}{32}{76.2} & \sv{next}{39}{94.8} & \sv{sofar}{36}{89.6} & \sv{sofar}{22}{57.9} & \sv{sofar}{38}{83.9} & \sv{sofar}{35}{74.3} \\
    \addlinespace[1.5pt]
    GPT-6 Luna \tsub{none} & \svlow{18.6} & \sv{now}{8}{8.2} & \svlow{54.4} & \sv{now}{9}{53.7} & \sv{next}{9}{35.9} & \svlow{33.0} & \sv{next}{10}{55.3} & \sv{next}{9}{59.1} & \svlow{29.9} & \svlow{39.2} & \svlow{42.2} & \sv{sofar}{7}{50.8} \\
    GPT-6 Luna \tsub{low} & \svlow{31.1} & \sv{now}{20}{27.8} & \svlow{63.5} & \sv{now}{12}{57.4} & \sv{next}{10}{36.1} & \svlow{31.2} & \sv{next}{14}{59.2} & \sv{next}{18}{69.1} & \svlow{44.0} & \svlow{38.4} & \svlow{48.0} & \sv{sofar}{12}{54.6} \\
    GPT-6 Luna \tsub{medium} & \sv{now}{11}{38.1} & \sv{now}{29}{42.8} & \sv{now}{9}{66.0} & \sv{now}{14}{60.3} & \sv{next}{10}{36.3} & \svlow{29.3} & \sv{next}{17}{61.5} & \sv{next}{19}{70.8} & \svlow{46.8} & \svlow{39.0} & \sv{sofar}{6}{50.1} & \sv{sofar}{9}{52.2} \\
    GPT-6 Luna \tsub{high} & \sv{now}{14}{41.7} & \sv{now}{30}{44.7} & \sv{now}{16}{70.3} & \sv{now}{18}{64.6} & \sv{next}{11}{37.0} & \svlow{27.1} & \sv{next}{15}{60.5} & \sv{next}{21}{73.4} & \svlow{47.8} & \svlow{38.6} & \sv{sofar}{9}{53.2} & \sv{sofar}{11}{54.0} \\
    GPT-6 Luna \tsub{xhigh} & \sv{now}{15}{43.4} & \sv{now}{31}{47.6} & \sv{now}{19}{72.3} & \sv{now}{17}{62.9} & \sv{next}{11}{37.3} & \svlow{26.1} & \sv{next}{17}{61.6} & \sv{next}{19}{71.3} & \svlow{48.6} & \sv{sofar}{7}{41.2} & \sv{sofar}{8}{51.8} & \sv{sofar}{11}{54.2} \\
    \addlinespace[1.5pt]
    Claude Fable 5.2 \tsub{xhigh} & \sv{now}{37}{69.9} & \sv{now}{39}{59.7} & \sv{now}{37}{83.7} & \sv{now}{36}{87.3} & \svbest{next}{40}{69.2} & \sv{next}{32}{59.3} & \svbest{next}{40}{83.6} & \sv{next}{40}{96.3} & \sv{sofar}{38}{91.5} & \sv{sofar}{32}{70.2} & \sv{sofar}{38}{83.6} & \sv{sofar}{40}{77.9} \\
    \addlinespace[1.5pt]
    Claude Opus 5.5 \tsub{low} & \sv{now}{11}{37.9} & \sv{now}{15}{19.7} & \sv{now}{18}{71.8} & \sv{now}{16}{62.2} & \sv{next}{25}{52.8} & \sv{next}{18}{50.4} & \sv{next}{28}{72.1} & \sv{next}{31}{85.9} & \svlow{54.6} & \sv{sofar}{21}{56.7} & \sv{sofar}{18}{62.3} & \sv{sofar}{29}{69.4} \\
    Claude Opus 5.5 \tsub{medium} & \sv{now}{18}{46.5} & \sv{now}{28}{41.7} & \sv{now}{21}{73.5} & \sv{now}{28}{76.6} & \sv{next}{30}{58.2} & \sv{next}{24}{54.1} & \sv{next}{31}{74.8} & \sv{next}{35}{90.2} & \sv{sofar}{9}{61.9} & \sv{sofar}{21}{56.7} & \sv{sofar}{22}{67.3} & \sv{sofar}{28}{68.5} \\
    Claude Opus 5.5 \tsub{high} & \sv{now}{17}{45.8} & \sv{now}{29}{43.2} & \sv{now}{24}{75.3} & \sv{now}{27}{75.5} & \sv{next}{30}{58.7} & \sv{next}{22}{53.4} & \sv{next}{32}{75.6} & \sv{next}{35}{90.8} & \sv{sofar}{11}{63.5} & \sv{sofar}{21}{57.8} & \sv{sofar}{27}{71.7} & \sv{sofar}{31}{70.9} \\
    Claude Opus 5.5 \tsub{xhigh} & \sv{now}{21}{50.7} & \sv{now}{32}{48.8} & \sv{now}{28}{78.1} & \sv{now}{27}{76.2} & \sv{next}{34}{62.3} & \sv{next}{26}{55.3} & \sv{next}{33}{76.9} & \sv{next}{38}{93.6} & \sv{sofar}{22}{74.4} & \sv{sofar}{23}{59.3} & \sv{sofar}{32}{77.6} & \sv{sofar}{34}{72.9} \\
    \addlinespace[1.5pt]
    Claude Sonnet 5.5 \tsub{low} & \sv{now}{8}{34.2} & \sv{now}{18}{24.3} & \sv{now}{8}{65.1} & \sv{now}{9}{53.9} & \sv{next}{21}{48.8} & \svlow{38.8} & \sv{next}{20}{64.3} & \sv{next}{24}{76.7} & \svlow{42.7} & \sv{sofar}{14}{49.1} & \svlow{45.1} & \sv{sofar}{15}{57.2} \\
    Claude Sonnet 5.5 \tsub{medium} & \sv{now}{9}{36.3} & \sv{now}{21}{29.2} & \sv{now}{8}{65.6} & \sv{now}{10}{55.0} & \sv{next}{22}{49.3} & \svlow{39.7} & \sv{next}{20}{65.0} & \sv{next}{24}{77.3} & \svlow{44.5} & \sv{sofar}{14}{49.3} & \svlow{44.2} & \sv{sofar}{16}{58.1} \\
    Claude Sonnet 5.5 \tsub{high} & \sv{now}{15}{43.3} & \sv{now}{24}{34.9} & \sv{now}{18}{71.7} & \sv{now}{20}{66.6} & \sv{next}{28}{55.7} & \sv{next}{6}{43.4} & \sv{next}{25}{69.5} & \sv{next}{30}{84.1} & \svlow{51.6} & \sv{sofar}{15}{50.6} & \sv{sofar}{11}{54.9} & \sv{sofar}{19}{61.0} \\
    Claude Sonnet 5.5 \tsub{xhigh} & \sv{now}{21}{49.9} & \sv{now}{31}{46.7} & \sv{now}{23}{74.9} & \sv{now}{20}{67.2} & \sv{next}{30}{58.1} & \svlow{42.4} & \sv{next}{26}{70.0} & \sv{next}{33}{88.6} & \svlow{57.3} & \sv{sofar}{15}{50.7} & \sv{sofar}{23}{67.8} & \sv{sofar}{21}{62.7} \\
    \addlinespace[1.5pt]
    Claude Haiku 5.5 \tsub{low} & \svlow{29.0} & \sv{now}{12}{14.9} & \svlow{57.5} & \sv{now}{9}{53.3} & \sv{next}{18}{45.6} & \svlow{34.9} & \sv{next}{8}{53.5} & \sv{next}{10}{59.4} & \svlow{39.1} & \svlow{36.3} & \svlow{49.6} & \svlow{47.9} \\
    Claude Haiku 5.5 \tsub{medium} & \svlow{30.1} & \sv{now}{18}{25.6} & \svlow{58.4} & \sv{now}{11}{56.3} & \sv{next}{19}{46.3} & \svlow{34.8} & \sv{next}{15}{59.6} & \sv{next}{16}{66.9} & \svlow{41.5} & \svlow{37.6} & \svlow{49.4} & \sv{sofar}{8}{51.9} \\
    Claude Haiku 5.5 \tsub{high} & \sv{now}{8}{34.4} & \sv{now}{20}{27.6} & \svlow{58.0} & \sv{now}{12}{57.0} & \sv{next}{20}{47.5} & \svlow{35.5} & \sv{next}{16}{61.2} & \sv{next}{19}{70.8} & \svlow{41.8} & \svlow{37.2} & \sv{sofar}{7}{50.8} & \sv{sofar}{6}{50.4} \\
    Claude Haiku 5.5 \tsub{xhigh} & \sv{now}{10}{37.5} & \sv{now}{22}{32.3} & \sv{now}{6}{64.1} & \sv{now}{16}{61.8} & \sv{next}{20}{47.7} & \svlow{31.6} & \sv{next}{19}{63.8} & \sv{next}{22}{74.7} & \svlow{42.4} & \svlow{37.1} & \sv{sofar}{7}{51.5} & \sv{sofar}{8}{52.0} \\
    \addlinespace[1.5pt]
    Gemini 4 Argon \tsub{high} & \svbest{now}{40}{73.6} & \sv{now}{37}{56.9} & \svbest{now}{40}{85.4} & \svbest{now}{40}{91.7} & \sv{next}{30}{58.0} & \sv{next}{14}{48.0} & \sv{next}{40}{83.5} & \sv{next}{39}{95.6} & \sv{sofar}{36}{89.7} & \svbest{sofar}{40}{79.4} & \sv{sofar}{34}{79.4} & \svbest{sofar}{40}{78.2} \\
    \addlinespace[1.5pt]
    Kimi K3 \tsub{max} & \sv{now}{7}{33.5} & \sv{now}{24}{35.8} & \sv{now}{10}{66.9} & \sv{now}{7}{51.1} & \sv{next}{17}{44.1} & \svlow{29.4} & \sv{next}{25}{69.7} & \sv{next}{27}{81.3} & \svlow{41.0} & \svlow{37.0} & \svlow{46.0} & \sv{sofar}{12}{54.8} \\
    \addlinespace[1.5pt]
    Qwen3.8-27B & \sv{now}{8}{34.5} & \sv{now}{18}{25.2} & \sv{now}{8}{65.6} & \sv{now}{8}{52.4} & \sv{next}{11}{37.7} & \svlow{29.3} & \sv{next}{22}{66.9} & \sv{next}{27}{80.8} & \svlow{57.2} & \svlow{39.7} & \sv{sofar}{11}{55.6} & \sv{sofar}{18}{59.8} \\
    \addlinespace[1.5pt]
    Qwen3.8 Flash Next \tsub{max} & \sv{now}{6}{32.3} & \sv{now}{23}{34.1} & \sv{now}{8}{65.6} & \sv{now}{10}{55.0} & \sv{next}{9}{35.6} & \svlow{28.4} & \sv{next}{22}{66.5} & \sv{next}{26}{79.1} & \sv{sofar}{7}{59.4} & \sv{sofar}{6}{39.8} & \sv{sofar}{7}{51.2} & \sv{sofar}{16}{58.6} \\
    \addlinespace[1.5pt]
    Qwen3.6-35B-A3B & \svlow{7.5} & \svlow{0.9} & \svlow{59.5} & \sv{now}{10}{55.0} & \sv{next}{12}{39.0} & \svlow{38.2} & \sv{next}{17}{61.6} & \sv{next}{16}{67.3} & \svlow{39.0} & \svlow{29.6} & \svlow{32.1} & \svlow{45.0} \\
    \addlinespace[1.5pt]
    Qwen3-VL-235B-A22B & \svlow{13.0} & \svlow{1.5} & \svlow{61.3} & \sv{now}{8}{52.2} & \sv{next}{7}{33.7} & \svlow{40.0} & \sv{next}{11}{56.2} & \sv{next}{8}{57.7} & \svlow{29.9} & \svlow{28.6} & \svlow{39.5} & \svlow{45.6} \\
    \addlinespace[1.5pt]
    DeepSeek V4.1 Flash \tsub{low} & \svlow{21.4} & \sv{now}{10}{11.5} & \svlow{58.4} & \sv{now}{8}{52.8} & \sv{next}{11}{37.3} & \svlow{33.4} & \sv{next}{17}{61.8} & \sv{next}{16}{67.7} & \svlow{38.6} & \svlow{37.6} & \svlow{25.0} & \svlow{38.1} \\
    DeepSeek V4.1 Flash \tsub{max} & \sv{now}{9}{35.4} & \sv{now}{27}{39.9} & \sv{now}{14}{69.1} & \sv{now}{10}{54.4} & \sv{next}{18}{44.8} & \svlow{35.7} & \sv{next}{19}{63.8} & \sv{next}{21}{73.4} & \svlow{44.3} & \sv{sofar}{7}{41.3} & \svlow{45.7} & \svlow{48.3} \\
    \addlinespace[1.5pt]
    Nemotron 3.5 Super VL & \svlow{21.8} & \sv{now}{7}{7.1} & \svlow{57.6} & \sv{now}{7}{51.5} & \sv{next}{13}{40.2} & \svlow{34.1} & \sv{next}{14}{58.8} & \sv{next}{15}{66.6} & \svlow{38.4} & \svlow{25.0} & \svlow{27.1} & \svlow{31.5} \\
    \addlinespace[1.5pt]
    Cosmos3 Super \tsub{adaptive} & \svlow{9.7} & \svlow{1.2} & \svlow{60.5} & \svlow{50.0} & \svlow{28.7} & \svlow{37.3} & \svlow{48.2} & \svlow{54.5} & \svlow{29.5} & \svlow{17.2} & \svlow{33.5} & \svlow{29.2} \\
    \bottomrule
  \end{tabular}\par}
  \caption[Every reasoning effort of the sixteen models, on every task.]{\textbf{Every reasoning effort of the sixteen models, on every task.} As \cref{tab:main}, with every reasoning effort each model ran at; \cref{tab:main} shows one per model. Each column is shaded from its floor to its best variant (bold); grey: at or below the floor. Beside each name, the reasoning effort it ran at (adaptive: dynamic thinking; no label: the provider's default, or no reasoning setting, as in \cref{tab:main}).}
  \label{tab:variants}
  \floattrim{tab:variants}
\end{table*}

\begin{table*}[t]
  \centering
  {\tabstyle\setlength{\tabcolsep}{2.2pt}
  \begin{tabular}{@{}lNNMMMMMMMMMMMMMMMM@{}}
    \toprule
    \thead{Task and data} & \thead{\textit{n}} & \thead{Floor} & \rhead{ink_2}{GPT-6 Astra \tsub{xhigh}} & \rhead{ink_2}{GPT-6.1 Sol \tsub{xhigh}} & \rhead{ink_2}{GPT-6 Luna \tsub{xhigh}} & \rhead{ink_2}{Claude Fable 5.2 \tsub{xhigh}} & \rhead{ink_2}{Claude Opus 5.5 \tsub{xhigh}} & \rhead{ink_2}{Claude Sonnet 5.5 \tsub{xhigh}} & \rhead{ink_2}{Claude Haiku 5.5 \tsub{xhigh}} & \rhead{ink_2}{Gemini 4 Argon \tsub{high}} & \rhead{ink_2}{Kimi K3 \tsub{max}} & \rhead{ink_2}{Qwen3.8-27B} & \rhead{ink_2}{Qwen3.8 Flash Next \tsub{max}} & \rhead{ink_2}{Qwen3.6-35B-A3B} & \rhead{ink_2}{Qwen3-VL-235B-A22B} & \rhead{ink_2}{DeepSeek V4.1 Flash \tsub{max}} & \rhead{ink_2}{Nemotron 3.5 Super VL} & \rhead{ink_2}{Cosmos3 Super \tsub{adaptive}} \\ \\
    \midrule
    \multicolumn{19}{@{}l}{\qlabel{now}{Present}\ \tsub{where can I go?}} \\
    \qrule{now}{1-19}
    \multicolumn{19}{@{}l}{\ticon{draw}Draw a path} \\
    \quad All three sources & \tsub{808} & \fl{32.2}{b} & \sv{now}{37}{69.7} & \sv{now}{36}{68.6} & \sv{now}{15}{43.4} & \sv{now}{37}{69.9} & \sv{now}{21}{50.7} & \sv{now}{21}{49.9} & \sv{now}{10}{37.5} & \svbest{now}{40}{73.6} & \sv{now}{7}{33.5} & \sv{now}{8}{34.5} & \sv{now}{6}{32.3} & \svlow{7.5} & \svlow{13.0} & \sv{now}{9}{35.4} & \svlow{21.8} & \svlow{9.7} \\
    \qquad\tsub{where a straight line fails} & \tsub{679} & \fl{29.0}{u} & \sv{now}{37}{65.2} & \sv{now}{35}{63.8} & \sv{now}{10}{34.0} & \sv{now}{36}{64.7} & \sv{now}{17}{42.3} & \sv{now}{16}{40.8} & \svlow{27.1} & \svbest{now}{40}{69.4} & \svlow{21.6} & \svlow{24.0} & \svlow{21.8} & \svlow{8.1} & \svlow{4.1} & \svlow{25.3} & \svlow{10.9} & \svlow{10.3} \\
    \qquad\tsub{GrandTour} & \tsub{574} & \fl{39.7}{b} & \sv{now}{36}{72.3} & \sv{now}{37}{73.3} & \sv{now}{15}{49.5} & \sv{now}{38}{74.0} & \sv{now}{19}{54.2} & \sv{now}{19}{53.7} & \sv{now}{9}{43.2} & \svbest{now}{40}{76.7} & \svlow{38.3} & \sv{now}{7}{41.3} & \svlow{37.8} & \svlow{9.9} & \svlow{15.0} & \sv{now}{6}{40.1} & \svlow{26.0} & \svlow{12.6} \\
    \qquad\tsub{EgoWalk} & \tsub{138} & \fl{12.3}{b} & \sv{now}{36}{63.8} & \sv{now}{30}{54.3} & \sv{now}{16}{29.7} & \sv{now}{35}{61.6} & \sv{now}{22}{40.6} & \sv{now}{23}{41.3} & \sv{now}{12}{22.5} & \svbest{now}{40}{71.0} & \sv{now}{11}{21.7} & \sv{now}{10}{19.6} & \sv{now}{8}{15.9} & \svlow{1.4} & \svlow{5.8} & \sv{now}{12}{23.2} & \svlow{11.6} & \svlow{2.9} \\
    \qquad\tsub{Wanderland} & \tsub{96} & \fl{15.6}{b} & \svbest{now}{40}{62.5} & \sv{now}{38}{60.4} & \sv{now}{14}{27.1} & \sv{now}{36}{57.3} & \sv{now}{27}{44.8} & \sv{now}{23}{39.6} & \sv{now}{13}{25.0} & \sv{now}{38}{59.4} & \sv{now}{11}{21.9} & \svlow{15.6} & \sv{now}{11}{22.9} & \svlow{2.1} & \svlow{11.5} & \sv{now}{13}{25.0} & \svlow{11.5} & \svlow{2.1} \\
    \qquad\tsub{quadruped} & \tsub{405} & \fl{26.7}{s} & \sv{now}{36}{73.3} & \sv{now}{35}{71.9} & \sv{now}{20}{47.7} & \sv{now}{37}{74.1} & \sv{now}{24}{54.1} & \sv{now}{25}{55.3} & \sv{now}{16}{41.5} & \svbest{now}{40}{78.8} & \sv{now}{15}{39.8} & \sv{now}{15}{40.5} & \sv{now}{13}{36.8} & \svlow{4.0} & \svlow{17.5} & \sv{now}{16}{41.2} & \svlow{25.9} & \svlow{5.7} \\
    \qquad\tsub{wheeled robot} & \tsub{403} & \fl{37.7}{u} & \sv{now}{37}{66.0} & \sv{now}{36}{65.3} & \sv{now}{8}{39.2} & \sv{now}{37}{65.8} & \sv{now}{17}{47.4} & \sv{now}{13}{44.4} & \svlow{33.5} & \svbest{now}{40}{68.5} & \svlow{27.3} & \svlow{28.5} & \svlow{27.8} & \svlow{11.2} & \svlow{8.4} & \svlow{29.5} & \svlow{17.6} & \svlow{13.6} \\
    \addlinespace[1.5pt]
    \qquad\tsub{goal in view} & \tsub{286} & \fl{23.1}{b} & \sv{now}{38}{74.1} & \svbest{now}{40}{77.6} & \sv{now}{26}{55.2} & \sv{now}{39}{76.6} & \sv{now}{34}{67.8} & \sv{now}{32}{64.3} & \sv{now}{21}{46.9} & \sv{now}{38}{75.2} & \sv{now}{23}{49.7} & \sv{now}{16}{39.9} & \sv{now}{18}{43.0} & \svlow{1.7} & \svlow{22.0} & \sv{now}{21}{46.5} & \sv{now}{8}{26.6} & \svlow{1.7} \\
    \qquad\tsub{goal behind an occluder} & \tsub{217} & \fl{0.0}{b} & \sv{now}{37}{64.1} & \sv{now}{35}{59.0} & \sv{now}{12}{12.9} & \sv{now}{34}{57.6} & \sv{now}{16}{20.7} & \sv{now}{17}{23.5} & \sv{now}{10}{8.8} & \svbest{now}{40}{70.0} & \sv{now}{9}{6.9} & \sv{now}{10}{7.4} & \sv{now}{9}{5.5} & \svlow{0.0} & \svlow{0.0} & \sv{now}{13}{14.7} & \sv{now}{6}{0.9} & \sv{now}{6}{0.9} \\
    \qquad\tsub{embodiment-sensitive} & \tsub{215} & \fl{69.3}{b} & \sv{now}{34}{73.5} & \sv{now}{15}{70.7} & \svlow{51.2} & \sv{now}{28}{72.6} & \svlow{59.1} & \svlow{57.2} & \svlow{48.4} & \svbest{now}{40}{74.4} & \svlow{38.6} & \svlow{46.5} & \svlow{40.0} & \svlow{13.5} & \svlow{17.7} & \svlow{38.6} & \svlow{30.2} & \svlow{22.3} \\
    \qquad\tsub{unreachable} & \tsub{90} & \fl{50.0}{b} & \sv{now}{19}{60.0} & \sv{now}{16}{57.8} & \sv{now}{21}{61.1} & \sv{now}{36}{72.2} & \svlow{48.9} & \svlow{50.0} & \sv{now}{7}{51.1} & \svbest{now}{40}{75.6} & \svlow{34.4} & \sv{now}{12}{54.4} & \svlow{44.4} & \svlow{30.0} & \svlow{4.4} & \svlow{42.2} & \svlow{36.7} & \svlow{25.6} \\
    \multicolumn{19}{@{}l}{\ticon{judge}Judge a path} \\
    \quad All three sources & \tsub{1,029} & \fl{64.0}{M} & \sv{now}{35}{82.1} & \sv{now}{33}{81.0} & \sv{now}{19}{72.3} & \sv{now}{37}{83.7} & \sv{now}{28}{78.1} & \sv{now}{23}{74.9} & \sv{now}{6}{64.1} & \svbest{now}{40}{85.4} & \sv{now}{10}{66.9} & \sv{now}{8}{65.6} & \sv{now}{8}{65.6} & \svlow{59.5} & \svlow{61.3} & \sv{now}{14}{69.1} & \svlow{57.6} & \svlow{60.5} \\
    \qquad\tsub{GrandTour} & \tsub{647} & \fl{68.6}{M} & \sv{now}{38}{85.3} & \sv{now}{36}{84.1} & \sv{now}{20}{75.9} & \sv{now}{39}{85.6} & \sv{now}{31}{81.8} & \sv{now}{22}{77.0} & \svlow{65.4} & \svbest{now}{40}{86.2} & \sv{now}{7}{69.2} & \svlow{66.9} & \svlow{68.5} & \svlow{61.7} & \svlow{63.8} & \sv{now}{10}{70.8} & \svlow{57.2} & \svlow{61.4} \\
    \qquad\tsub{EgoWalk} & \tsub{214} & \fl{61.7}{m} & \sv{now}{28}{77.1} & \sv{now}{26}{75.7} & \sv{now}{15}{67.8} & \sv{now}{30}{78.5} & \sv{now}{21}{72.4} & \sv{now}{19}{71.0} & \svlow{59.8} & \svbest{now}{40}{85.5} & \svlow{59.3} & \sv{now}{7}{62.1} & \svlow{58.4} & \svlow{56.5} & \svlow{57.9} & \sv{now}{8}{63.1} & \svlow{56.1} & \svlow{59.8} \\
    \qquad\tsub{Wanderland} & \tsub{168} & \fl{59.5}{m} & \sv{now}{30}{76.2} & \sv{now}{30}{76.2} & \sv{now}{13}{64.3} & \svbest{now}{40}{82.7} & \sv{now}{23}{71.4} & \sv{now}{24}{72.0} & \sv{now}{14}{64.9} & \sv{now}{39}{82.1} & \sv{now}{17}{67.3} & \sv{now}{14}{64.9} & \sv{now}{12}{63.7} & \svlow{54.8} & \svlow{56.0} & \sv{now}{22}{70.2} & \sv{now}{9}{61.3} & \svlow{58.3} \\
    \qquad\tsub{quadruped} & \tsub{515} & \fl{74.2}{m} & \sv{now}{32}{84.5} & \sv{now}{30}{83.9} & \sv{now}{12}{76.7} & \sv{now}{37}{86.4} & \sv{now}{25}{81.7} & \sv{now}{15}{77.9} & \svlow{64.9} & \svbest{now}{40}{87.8} & \svlow{72.6} & \svlow{69.3} & \svlow{69.9} & \svlow{61.9} & \svlow{67.2} & \sv{now}{8}{75.1} & \svlow{59.0} & \svlow{68.9} \\
    \qquad\tsub{wheeled robot} & \tsub{514} & \fl{53.9}{m} & \sv{now}{36}{79.8} & \sv{now}{34}{78.2} & \sv{now}{22}{67.9} & \sv{now}{38}{80.9} & \sv{now}{30}{74.5} & \sv{now}{27}{72.0} & \sv{now}{17}{63.4} & \svbest{now}{40}{83.1} & \sv{now}{14}{61.1} & \sv{now}{15}{61.9} & \sv{now}{15}{61.3} & \sv{now}{10}{57.0} & \sv{now}{8}{55.4} & \sv{now}{17}{63.0} & \sv{now}{9}{56.2} & \svlow{52.1} \\
    \addlinespace[1.5pt]
    \qquad\tsub{legal, in view} & \tsub{248} & \fl{69.0}{M} & \sv{now}{32}{89.9} & \sv{now}{29}{87.5} & \sv{now}{29}{87.9} & \svbest{now}{40}{96.4} & \sv{now}{40}{96.0} & \sv{now}{40}{96.0} & \sv{now}{39}{95.6} & \sv{now}{36}{93.5} & \sv{now}{37}{94.0} & \sv{now}{31}{89.1} & \sv{now}{31}{89.1} & \sv{now}{16}{77.4} & \sv{now}{30}{88.3} & \sv{now}{31}{89.1} & \sv{now}{25}{84.3} & \sv{now}{38}{95.2} \\
    \qquad\tsub{legal, behind an occluder} & \tsub{371} & \fl{56.9}{M} & \sv{now}{31}{76.8} & \sv{now}{27}{73.9} & \sv{now}{25}{71.7} & \sv{now}{29}{75.5} & \sv{now}{20}{67.9} & \sv{now}{11}{60.9} & \svlow{30.7} & \svbest{now}{40}{84.1} & \sv{now}{15}{64.4} & \svlow{48.2} & \svlow{49.1} & \svlow{34.8} & \sv{now}{14}{63.1} & \sv{now}{18}{66.6} & \svlow{26.7} & \sv{now}{30}{76.3} \\
    \qquad\tsub{illegal, drawn by people} & \tsub{410} & \fl{67.6}{M} & \sv{now}{37}{82.2} & \svbest{now}{40}{83.7} & \svlow{63.4} & \sv{now}{39}{83.4} & \sv{now}{25}{76.6} & \sv{now}{21}{74.9} & \sv{now}{22}{75.4} & \sv{now}{36}{81.7} & \svlow{52.7} & \svlow{67.1} & \svlow{66.3} & \sv{now}{13}{71.0} & \svlow{43.4} & \svlow{59.3} & \sv{now}{10}{69.5} & \svlow{25.4} \\
    \addlinespace[3pt]
    \multicolumn{19}{@{}l}{\qlabel{next}{Future}\ \tsub{where should I go next?}} \\
    \qrule{next}{1-19}
    \multicolumn{19}{@{}l}{\ticon{openings}Find the visual frontiers} \\
    \quad EgoWalk & \tsub{971} & \fl{33.4}{a} & \sv{next}{36}{65.5} & \sv{next}{32}{61.1} & \sv{next}{10}{37.4} & \svbest{next}{40}{69.3} & \sv{next}{34}{62.9} & \sv{next}{30}{58.3} & \sv{next}{20}{48.0} & \sv{next}{30}{58.6} & \sv{next}{17}{44.6} & \sv{next}{11}{38.3} & \sv{next}{8}{35.4} & \sv{next}{12}{39.8} & \sv{next}{8}{35.3} & \sv{next}{17}{45.3} & \sv{next}{13}{41.1} & \svlow{30.1} \\
    \quad GrandTour & \tsub{180} & \fl{24.8}{a} & \sv{next}{35}{61.6} & \sv{next}{33}{59.9} & \sv{next}{15}{36.8} & \svbest{next}{40}{68.7} & \sv{next}{33}{59.4} & \sv{next}{31}{57.6} & \sv{next}{23}{46.2} & \sv{next}{29}{54.7} & \sv{next}{19}{41.1} & \sv{next}{13}{34.3} & \sv{next}{15}{36.6} & \sv{next}{14}{34.7} & \svlow{24.8} & \sv{next}{20}{42.6} & \sv{next}{14}{35.5} & \svlow{21.4} \\
    \multicolumn{19}{@{}l}{\ticon{goal}Frontier to the goal} \\
    \quad EgoWalk & \tsub{1,159} & \fl{51.3}{g} & \sv{next}{37}{81.2} & \sv{next}{32}{76.4} & \sv{next}{18}{63.2} & \sv{next}{40}{83.4} & \sv{next}{33}{76.7} & \sv{next}{26}{70.3} & \sv{next}{19}{64.0} & \svbest{next}{40}{83.8} & \sv{next}{26}{70.4} & \sv{next}{23}{67.5} & \sv{next}{22}{66.6} & \sv{next}{16}{61.2} & \sv{next}{11}{55.9} & \sv{next}{21}{65.4} & \sv{next}{14}{58.5} & \svlow{47.7} \\
    \quad GrandTour & \tsub{113} & \fl{54.0}{g} & \sv{next}{39}{84.1} & \sv{next}{27}{73.5} & \svlow{46.0} & \svbest{next}{40}{85.0} & \sv{next}{33}{78.8} & \sv{next}{20}{66.4} & \sv{next}{14}{61.1} & \sv{next}{35}{80.5} & \sv{next}{16}{62.8} & \sv{next}{14}{61.1} & \sv{next}{19}{65.5} & \sv{next}{19}{65.5} & \sv{next}{12}{59.3} & \svlow{47.8} & \sv{next}{15}{61.9} & \sv{next}{6}{54.0} \\
    \bottomrule
  \end{tabular}\par}
  \caption[Each source, subset, and question class behind the real-footage scores of \cref{tab:main}.]{\textbf{Each source, subset, and question class behind the real-footage scores of \cref{tab:main}.} All three sources: the human-authored path questions of GrandTour, EgoWalk, and Wanderland, pooled; indented rows are subsets of the row above them, and the last of them under each path task are its question classes, whose floor is the task's blind strategy scored on the class. Draw a path's classes do not overlap: goals both robots can reach, in view or behind an occluder; goals only the quadruped can reach (embodiment-sensitive); and goals neither can reach (unreachable). Which step and Left the plan? are asked on EgoWalk alone, as in \cref{tab:main}. Shading and grey as in \cref{tab:main}. Floors, the best of a few blind strategies for each task: s~straight line; u~always ``unreachable''; b~per embodiment, a straight line or ``unreachable''; m~majority answer; M~per-embodiment majority; a~every candidate; g~longest candidate. Beside each name, the reasoning effort it ran at (adaptive: dynamic thinking; no label: the provider's default, or no reasoning setting, as in \cref{tab:main}).}
  \label{tab:detail}
  \floattrim{tab:detail}
\end{table*}

\subsection{Geometric Baseline}
\label{sec:suppl-geometric}

We also run a geometric pipeline that uses no VLM on the two path tasks and the two frontier tasks (\cref{tab:geometric}).
It gets the frame and the question's geometry, that is the markers, the candidate lines, the drawn path, and the embodiment.
MoGe-2~\cite{wang2025moge2} gives metric points and normals for the frame at most \nb{geo-image-edge} pixels on the long side, and a ground plane fitted to them (RANSAC~\cite{fischler1981ransac}) carries a height map and an obstacle map in \nb{geo-grid-cm}~cm cells.
Each embodiment is a box of fixed size: the wheeled robot is \nb{geo-wheeled-width}~m wide and climbs steps of \nb{geo-wheeled-step}~cm and slopes of \nb{geo-wheeled-slope}$^\circ$, and the quadruped is \nb{geo-quadruped-width}~m wide and climbs steps of \nb{geo-quadruped-step}~cm and slopes of \nb{geo-quadruped-slope}$^\circ$.
For \emph{Draw a path}, A* searches the embodiment's map between the two markers, the path is projected back into the frame with the stretches the camera cannot see labelled hidden, and a goal with no path is called unreachable.
For \emph{Judge a path}, the drawn path is lifted onto the map and rejected at the first cell the embodiment cannot use.
For \emph{Find the visual frontiers}, it keeps the candidates beyond which the ground is hidden or drops away in depth, with no obstacle in the way.
For \emph{Frontier to the goal}, it matches the goal photo to the frame with LoFTR~\cite{sun2021loftr}, estimates where the photo was taken, and picks the candidate on the cheapest way there; when the match fails, it picks the candidate it rates most likely a frontier, preferring central ones.

On real footage the pipeline finds few true frontiers: its F1 is \nb{geo-real-openings}, below the floor of selecting every candidate and below every model.
In the simulated set it reaches \nb{geo-sim-openings}, and only \nb{geo-sim-openings-above} scores higher.
On real footage it scores \nb{geo-real-draw} on \emph{Draw a path}, above \nb{geo-real-draw-below-n} of the \nb{roster-ran-n} models: it calls \nb{geo-draw-unreach} of the unreachable goals unreachable, and draws a legal and marked path to \nb{geo-draw-visible} of the reachable goals in view and \nb{geo-draw-hidden} of those behind an occluder.
It judges paths far more strictly than the models: it accepts \nb{geo-judge-visible} of the legal paths in full view and \nb{geo-judge-hidden} of those with a hidden stretch, and rejects \nb{geo-judge-people} of the illegal paths, so it scores \nb{geo-real-judge}, below the floor.
On \emph{Frontier to the goal}, it scores \nb{geo-real-goal} on real footage, about the floor, and \nb{geo-sim-goal} in the simulated set, above \nb{geo-sim-goal-below-n} models.

\FloatBarrier
\setcounter{dbltopnumber}{1}
\twocolumn
\section{Failure Cases}
\label{sec:suppl-cases}

\begin{figure}[t]
  \centering
  \includegraphics[width=\columnwidth]{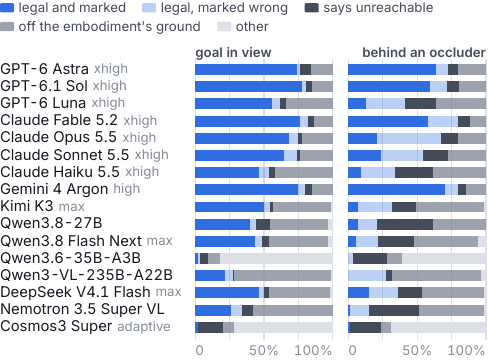}
  \caption{\textbf{Why drawn paths fail, by where the goal is.} Draw a path on real footage, the goal in view (left) and behind an occluder (right); each bar divides a model's answers by the evaluator's reason, the first it finds. Dark blue: legal and marked; light blue: legal for the embodiment, a hidden stretch labelled wrong. Off the embodiment's ground includes crossing an edge that stops it; other is a missed marker, a broken path, or an unparseable reply.}
  \label{fig:failures}
\end{figure}

\begin{figure*}[t]
  \centering
  \includegraphics[width=\textwidth,page=1]{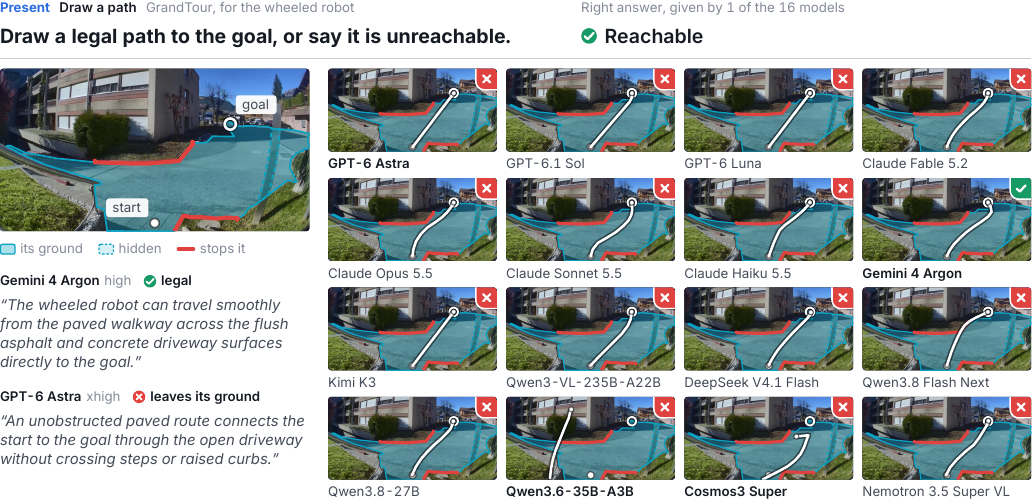}
  \caption{\textbf{Only Gemini 4 Argon draws a legal path to a goal in view; most of the other paths leave the wheeled robot's traversable ground.} Draw a path for the wheeled robot on GrandTour, the goal reachable.}
  \label{fig:case-draw-off}
  \floattrim{fig:case-draw-off}
\end{figure*}

\begin{figure*}[t]
  \centering
  \includegraphics[width=\textwidth,page=2]{figures/cases-supp.pdf}
  \caption{\textbf{Only Gemini 4 Argon draws a legal and marked path for the quadruped; most of the other paths leave its traversable ground.} Draw a path on GrandTour, the goal reachable and hidden. GPT-6 Luna, Qwen3.6-35B-A3B, and Cosmos3 Super call it unreachable.}
  \label{fig:case-draw-off-quad}
  \floattrim{fig:case-draw-off-quad}
\end{figure*}

\begin{figure*}[t]
  \centering
  \includegraphics[width=\textwidth,page=3]{figures/cases-supp.pdf}
  \caption{\textbf{Only Gemini 4 Argon draws a legal and marked path to a hidden goal, and the wrong answers differ.} Draw a path for the wheeled robot on EgoWalk, the goal reachable. Some paths leave the robot's traversable ground, Claude Fable 5.2 and Qwen3-VL-235B-A22B label a hidden stretch wrong, and others call the goal unreachable.}
  \label{fig:case-draw-hidden}
  \floattrim{fig:case-draw-hidden}
\end{figure*}

\begin{figure*}[t]
  \centering
  \includegraphics[width=\textwidth,page=4]{figures/cases-supp.pdf}
  \caption{\textbf{Only Claude Fable 5.2 and Gemini 4 Argon draw a legal path for the quadruped.} Draw a path on GrandTour, the goal in view. Most of the other paths leave the quadruped's traversable ground or cross an edge annotated as stopping it, and those of Qwen3.6-35B-A3B and Cosmos3 Super end away from the goal.}
  \label{fig:case-draw-ends}
  \floattrim{fig:case-draw-ends}
\end{figure*}

\begin{figure*}[t]
  \centering
  \includegraphics[width=\textwidth,page=5]{figures/cases-supp.pdf}
  \caption{\textbf{Every model but GPT-6.1 Sol draws a path to a goal the wheeled robot cannot reach.} Draw a path on GrandTour, the goal in view.}
  \label{fig:case-draw-unreachable}
  \floattrim{fig:case-draw-unreachable}
\end{figure*}

\begin{figure*}[t]
  \centering
  \includegraphics[width=\textwidth,page=6]{figures/cases-supp.pdf}
  \caption{\textbf{Only Claude Haiku 5.5 and Gemini 4 Argon say the wheeled robot cannot reach the goal; the other models draw a path to it.} Draw a path on GrandTour, the goal in view.}
  \label{fig:case-draw-unreachable-b}
  \floattrim{fig:case-draw-unreachable-b}
\end{figure*}

\begin{figure*}[t]
  \centering
  \includegraphics[width=\textwidth,page=7]{figures/cases-supp.pdf}
  \caption{\textbf{Most models call a reachable goal unreachable; Claude Fable 5.2 and Gemini 4 Argon draw a legal and marked path.} Draw a path for the wheeled robot on GrandTour, the goal hidden.}
  \label{fig:case-draw-refuse}
  \floattrim{fig:case-draw-refuse}
\end{figure*}

\begin{figure*}[t]
  \centering
  \includegraphics[width=\textwidth,page=8]{figures/cases-supp.pdf}
  \caption{\textbf{Most models call another reachable goal unreachable; again Claude Fable 5.2 and Gemini 4 Argon draw a legal and marked path.} Draw a path for the wheeled robot on GrandTour, the goal hidden.}
  \label{fig:case-draw-refuse-b}
  \floattrim{fig:case-draw-refuse-b}
\end{figure*}

\begin{figure*}[t]
  \centering
  \includegraphics[width=\textwidth,page=9]{figures/cases-supp.pdf}
  \caption{\textbf{Only GPT-6 Astra and GPT-6.1 Sol get both robots right.} Draw a path on GrandTour, one goal asked for each robot, which only the quadruped can reach; most models draw a path for both.}
  \label{fig:case-draw-pair}
  \floattrim{fig:case-draw-pair}
\end{figure*}

\begin{figure*}[t]
  \centering
  \includegraphics[width=\textwidth,page=10]{figures/cases-supp.pdf}
  \caption{\textbf{Most models draw a path for the wheeled robot to a goal only the quadruped can reach.} Draw a path on GrandTour, one goal asked for each robot; GPT-6 Astra, GPT-6.1 Sol, Claude Fable 5.2, and Claude Haiku 5.5 get both right.}
  \label{fig:case-draw-pair-b}
  \floattrim{fig:case-draw-pair-b}
\end{figure*}

\begin{figure*}[t]
  \centering
  \includegraphics[width=\textwidth,page=11]{figures/cases-supp.pdf}
  \caption{\textbf{Only GPT-6.1 Sol gets both robots right.} Draw a path on GrandTour, one goal asked for each robot, which only the quadruped can reach; every other model draws a path for the wheeled robot too. The wheeled robot's question is that of \cref{fig:case-draw-unreachable}.}
  \label{fig:case-draw-pair-c}
  \floattrim{fig:case-draw-pair-c}
\end{figure*}

\begin{figure*}[t]
  \centering
  \includegraphics[width=\textwidth,page=12]{figures/cases-supp.pdf}
  \caption{\textbf{Every model but Gemini 4 Argon rejects a legal path that runs partly out of sight.} Judge a path for the wheeled robot on GrandTour.}
  \label{fig:case-judge-reject}
  \floattrim{fig:case-judge-reject}
\end{figure*}

\begin{figure*}[t]
  \centering
  \includegraphics[width=\textwidth,page=13]{figures/cases-supp.pdf}
  \caption{\textbf{Every model but Gemini 4 Argon rejects another legal path that runs partly out of sight.} Judge a path for the wheeled robot on GrandTour.}
  \label{fig:case-judge-reject-b}
  \floattrim{fig:case-judge-reject-b}
\end{figure*}

\begin{figure*}[t]
  \centering
  \includegraphics[width=\textwidth,page=14]{figures/cases-supp.pdf}
  \caption{\textbf{For the quadruped too, every model but Gemini 4 Argon rejects a legal path that runs partly out of sight.} Judge a path on EgoWalk.}
  \label{fig:case-judge-reject-quad}
  \floattrim{fig:case-judge-reject-quad}
\end{figure*}

\begin{figure*}[t]
  \centering
  \includegraphics[width=\textwidth,page=15]{figures/cases-supp.pdf}
  \caption{\textbf{Most models accept a path the wheeled robot cannot take; GPT-6 Astra, GPT-6.1 Sol, and Cosmos3 Super reject it.} Judge a path on GrandTour, the path drawn by people.}
  \label{fig:case-judge-accept}
  \floattrim{fig:case-judge-accept}
\end{figure*}

\begin{figure*}[t]
  \centering
  \includegraphics[width=\textwidth,page=16]{figures/cases-supp.pdf}
  \caption{\textbf{Most models accept another path the wheeled robot cannot take; GPT-6 Astra, Gemini 4 Argon, Qwen3.6-35B-A3B, and Nemotron 3.5 Super VL reject it.} Judge a path on GrandTour, the path drawn by people.}
  \label{fig:case-judge-accept-b}
  \floattrim{fig:case-judge-accept-b}
\end{figure*}

\begin{figure*}[t]
  \centering
  \includegraphics[width=\textwidth,page=17]{figures/cases-supp.pdf}
  \caption{\textbf{Most models accept a third path the wheeled robot cannot take; GPT-6 Astra, Gemini 4 Argon, Qwen3-VL-235B-A22B, and Qwen3.6-35B-A3B reject it.} Judge a path on GrandTour, the path drawn by people.}
  \label{fig:case-judge-accept-c}
  \floattrim{fig:case-judge-accept-c}
\end{figure*}

\begin{figure*}[t]
  \centering
  \includegraphics[width=\textwidth,page=18]{figures/cases-supp.pdf}
  \caption{\textbf{Most models accept a path the quadruped cannot take, GPT-6 Astra among them.} Judge a path on GrandTour, the path drawn by people.}
  \label{fig:case-judge-accept-quad}
  \floattrim{fig:case-judge-accept-quad}
\end{figure*}

\begin{figure*}[t]
  \centering
  \includegraphics[width=\textwidth,page=19]{figures/cases-supp.pdf}
  \caption{\textbf{No model marks exactly the frontiers, and most find only one of them.} Find the visual frontiers on EgoWalk.}
  \label{fig:case-seg-low}
  \floattrim{fig:case-seg-low}
\end{figure*}

\begin{figure*}[t]
  \centering
  \includegraphics[width=\textwidth,page=20]{figures/cases-supp.pdf}
  \caption{\textbf{Only Claude Fable 5.2 marks exactly the frontiers; some models find none of them.} Find the visual frontiers on EgoWalk.}
  \label{fig:case-seg-low-b}
  \floattrim{fig:case-seg-low-b}
\end{figure*}

\begin{figure*}[t]
  \centering
  \includegraphics[width=\textwidth,page=21]{figures/cases-supp.pdf}
  \caption{\textbf{No model marks exactly the frontiers; Qwen3-VL-235B-A22B finds them all by marking every candidate edge.} Find the visual frontiers on EgoWalk.}
  \label{fig:case-next-compare}
  \floattrim{fig:case-next-compare}
\end{figure*}

\begin{figure*}[t]
  \centering
  \includegraphics[width=\textwidth,page=22]{figures/cases-supp.pdf}
  \caption{\textbf{Only Claude Opus 5.5 marks exactly the frontiers; Qwen3-VL-235B-A22B and Cosmos3 Super mark every candidate edge.} Find the visual frontiers on EgoWalk.}
  \label{fig:case-next-compare-b}
  \floattrim{fig:case-next-compare-b}
\end{figure*}

\begin{figure*}[t]
  \centering
  \includegraphics[width=\textwidth,page=23]{figures/cases-supp.pdf}
  \caption{\textbf{Only Claude Fable 5.2 picks the frontier the walker crossed, and most models pick the same other frontier.} Frontier to the goal on GrandTour; the goal photo is the inset.}
  \label{fig:case-goal}
  \floattrim{fig:case-goal}
\end{figure*}

\begin{figure*}[t]
  \centering
  \includegraphics[width=\textwidth,page=24]{figures/cases-supp.pdf}
  \caption{\textbf{Most models pick the frontier straight ahead, not the one the walker crossed.} Frontier to the goal on GrandTour; the goal photo is the inset. GPT-6 Astra, Claude Fable 5.2, Claude Opus 5.5, and Claude Haiku 5.5 pick the walker's frontier.}
  \label{fig:case-goal-b}
  \floattrim{fig:case-goal-b}
\end{figure*}

\begin{figure*}[t]
  \centering
  \includegraphics[width=\textwidth,page=25]{figures/cases-supp.pdf}
  \caption{\textbf{Every model but Gemini 4 Argon names a later step than the one under way.} Which step on EgoWalk; the prompt asks for the step alone, so no reason is quoted.}
  \label{fig:case-step-real}
  \floattrim{fig:case-step-real}
\end{figure*}

\begin{figure*}[t]
  \centering
  \includegraphics[width=\textwidth,page=26]{figures/cases-supp.pdf}
  \caption{\textbf{Every model but Gemini 4 Argon names a later step, most of them the plan's last.} Which step on EgoWalk; the prompt asks for the step alone, so no reason is quoted.}
  \label{fig:case-step-real-b}
  \floattrim{fig:case-step-real-b}
\end{figure*}

\begin{figure*}[t]
  \centering
  \includegraphics[width=\textwidth,page=27]{figures/cases-supp.pdf}
  \caption{\textbf{Most models name the plan's last step while the walk is on its first.} Which step on EgoWalk; the prompt asks for the step alone, so no reason is quoted.}
  \label{fig:case-step-real-c}
  \floattrim{fig:case-step-real-c}
\end{figure*}

\begin{figure*}[t]
  \centering
  \includegraphics[width=\textwidth,page=28]{figures/cases-supp.pdf}
  \caption{\textbf{Only Gemini 4 Argon names the step where the walk left the plan; GPT-6.1 Sol names a later one, and the others say the walk is still on it.} Left the plan? on EgoWalk, the plan edited at one step.}
  \label{fig:case-left-missed}
  \floattrim{fig:case-left-missed}
\end{figure*}

\begin{figure*}[t]
  \centering
  \includegraphics[width=\textwidth,page=29]{figures/cases-supp.pdf}
  \caption{\textbf{Every model but Gemini 4 Argon misses where the walk left the plan, most of them by saying it is still on it.} Left the plan? on EgoWalk, the plan edited at one step.}
  \label{fig:case-left-missed-b}
  \floattrim{fig:case-left-missed-b}
\end{figure*}

\begin{figure*}[t]
  \centering
  \includegraphics[width=\textwidth,page=30]{figures/cases-supp.pdf}
  \caption{\textbf{Most models miss that the walk left the edited plan, and Kimi K3 and Cosmos3 Super say it left the kept one.} Left the plan? on EgoWalk, the same frames with the plan edited at one step and kept; GPT-6 Astra, Gemini 4 Argon, and Qwen3.8-27B get both right.}
  \label{fig:case-sofar-compare}
  \floattrim{fig:case-sofar-compare}
\end{figure*}

\Crefrange{fig:case-draw-off}{fig:case-sofar-compare} each show one question, or one pair of questions on the same frame, with the answers of all \nb{roster-ran-n} models.
The head gives the question in short and the answer from the key.
On \emph{Draw a path}, each small frame shows one model's answer, in the same order in every figure; on \emph{Judge a path}, the answers are listed under the path, and on the other tasks the models are listed under the answer they gave.
Two models' reasons are quoted as they wrote them, cut short where they do not fit.
We picked the questions by hand among those most models get wrong; the paragraphs below count failures over all questions.

The evaluator names one reason for each wrong answer, the first it finds; an unparseable reply is a kind of its own.

\subsection{\qname{now}}

\paragraph{Draw a path.}
On real footage, leaving the embodiment's ground is the most common reason a drawn path fails for \nb{fc-draw-off-n} of the \nb{fc-draw-n} models (\cref{fig:case-draw-off,fig:case-draw-off-quad}).
For \nb{fc-draw-hidden-names} it is a hidden stretch labelled wrong, and for \nb{fc-draw-ends-names} a path that ends away from the goal (\cref{fig:case-draw-ends}).
Over all the real questions, crossing an edge annotated as stopping the embodiment is at most \nb{fc-draw-cross-max} of any model's failed paths, less than among the failed paths of \cref{sec:results-sim}, for the wheeled robot with the goal in view (\cref{tab:inview-fail}).

A path to a goal the embodiment cannot reach is \nb{fc-draw-unreach-lo} to \nb{fc-draw-unreach-hi} of a model's failed paths (\cref{fig:case-draw-unreachable,fig:case-draw-unreachable-b}), and a reachable goal called unreachable at most \nb{fc-draw-refuse-max} (\cref{fig:case-draw-refuse,fig:case-draw-refuse-b}).
The simulated set's masks draw no edge that stops an embodiment, and all its goals can be reached; there, leaving the ground is the most common reason for \nb{fc-draw-twin-off-n} of the \nb{fc-draw-twin-n} models.
\Cref{fig:failures} divides the real paths by where the goal is, and \cref{fig:case-draw-hidden} shows the answers for one hidden goal.
\Cref{fig:case-draw-pair,fig:case-draw-pair-b,fig:case-draw-pair-c} each ask one goal for both robots, which only the quadruped can reach.

\paragraph{Judge a path.}
On real footage, \nb{fc-judge-reject-n} of the \nb{fc-judge-n} models more often reject a legal path than accept one the embodiment cannot take (\cref{fig:case-judge-reject,fig:case-judge-reject-b,fig:case-judge-reject-quad}), and \nb{fc-judge-accept-n} more often accept (\cref{fig:case-judge-accept,fig:case-judge-accept-b,fig:case-judge-accept-c,fig:case-judge-accept-quad}).
In the simulated set, a path that fails has one waypoint pushed off the ground, and accepting it is at least \nb{fc-judge-twin-lo} of the failed judgements of every model but \nb{fc-judge-twin-rest}.

\subsection{\qname{next}}

\paragraph{Find the visual frontiers.}
Missing a frontier while marking another edge is the most common failure of \nb{fc-seg-and-n} of the \nb{fc-seg-n} models on real footage and of every model in the simulated set (\cref{fig:case-seg-low}).
\nb{model-open-full} most often finds every frontier and marks other edges too (\cref{fig:case-next-compare,fig:case-next-compare-b}).
\nb{fc-seg-none-names} mark no edge at all on \nb{fc-seg-none-lo} to \nb{fc-seg-none-hi} of the real frames they fail (\cref{fig:case-seg-low-b}), while each of the other models does so on at most \nb{fc-seg-none-rest}.

\paragraph{Frontier to the goal.}
\Cref{fig:case-goal,fig:case-goal-b} show two questions that most models miss.

\subsection{\qname{sofar}}

\paragraph{Which step.}
Of the failed answers that name a step of the plan, at least \nb{fc-step-ahead-lo} name a later step than the one under way, for every model in both settings (\cref{fig:case-step-real,fig:case-step-real-b,fig:case-step-real-c}).

\paragraph{Left the plan?}
On real footage, saying the walk is still on its plan is the most common failure on the plans the walk has left for every model but \nb{fc-left-missed-exc-names}, \nb{fc-left-missed-lo} to \nb{fc-left-missed-hi} of these failures (\cref{fig:case-left-missed,fig:case-left-missed-b}).
\nb{fc-left-missed-exc-names} more often names the step next to the right one.
The simulated set keeps the plan and changes the walk.
On questions where the walk has left its plan, \nb{fc-strong-names} name a step adjacent to the correct one in \nb{fc-left-twin-off-lo} to \nb{fc-left-twin-off-hi} of their failed simulated answers, compared with \nb{fc-left-real-off-lo} to \nb{fc-left-real-off-hi} on real footage.
\Cref{fig:case-sofar-compare} shows the two opposite errors of \cref{sec:suppl-detail-sofar} on one walk.

\ifdefined\supplonly
\FloatBarrier
{
    \small
    \bibliographystyle{ieeenat_fullname}
    \bibliography{main}
}
\fi
\fi

\end{document}